\documentclass{article}

\usepackage{arxiv}
\usepackage{adjustbox}

\makeatletter
\def\input@path{{paper-content/}}
\makeatother
\graphicspath{{paper-content/}}
\usepackage[utf8]{inputenc}
\usepackage[dvipsnames]{xcolor}
\usepackage{amssymb}
\usepackage{microtype}
\usepackage[shortlabels,inline]{enumitem}
\usepackage[numbers,sort&compress]{natbib}

\usepackage{booktabs}
\usepackage{multirow}
\usepackage{graphicx}
\usepackage{amsmath}
\usepackage[T1]{fontenc}
\usepackage{tikz}
\usetikzlibrary{patterns}
\DeclareRobustCommand{\hatchswatch}{\tikz[baseline=0pt]{\fill[black!4] (0,0) rectangle (3mm,1.3ex); \fill[pattern=north east lines, pattern color=black!75] (0,0) rectangle (3mm,1.3ex);}}
\usepackage{array}
\usepackage{colortbl}   %
\usepackage{arydshln}   %
\usepackage{placeins}   %
\usepackage[labelformat=parens,font=footnotesize]{subcaption}   %
\usepackage[hyphens]{url}
\usepackage[colorlinks=true,allcolors=blue]{hyperref}
\usepackage[capitalize]{cleveref}
\crefname{section}{Sec.}{Secs.}
\crefname{table}{Tab.}{Tabs.}

\makeatletter
\DeclareRobustCommand\onedot{\futurelet\@let@token\@onedot}
\def\@onedot{\ifx\@let@token.\else.\null\fi\xspace}

\def\eg{\emph{e.g}\onedot} 
\def\ie{\emph{i.e}\onedot} 
\def\vs{\emph{vs}\onedot}
\makeatother

\newcommand{\cogvideoheader}[1]{\adjustbox{max width=\figcw}{CogVideoX-#1}\\(canny)}

\newlength{\figcw}   %

\usepackage{xspace}
\newcommand{\ours}{\textbf{ArchaeoRestore}\xspace}
\newcommand{\oursplain}{ArchaeoRestore\xspace}   %
\newcommand{\Md}{M_{\mathrm{dmg}}}     %
\newcommand{\Mgt}{M_{\mathrm{gt}}}      %
\newcommand{\Mhat}{\hat{M}}
\newcommand{\cprompt}{c_{\mathrm{prompt}}}  %
\newcommand{\Cam}{\mathcal{C}}  %
\newcommand{\Oint}{\Omega_{\mathrm{int}}}    %
\newcommand{\Odmg}{\Omega_{\mathrm{dmg}}}    %
\newcommand{\Omiss}{\Omega_{\mathrm{miss}}}  %
\newcommand{\Oseam}{\Omega_{\mathrm{seam}}}  %
\newcommand{\Oinv}{\Omega_{\mathrm{inv}}}    %
\newcommand{\Region}{\mathcal{E}}  %
\newcommand{\Pres}{\mathcal{P}}   %
\newcommand{\Vd}{V_{\mathrm{dmg}}}     %
\newcommand{\Vg}{V_{\mathrm{gen}}}     %
\newcommand{\Vgt}{V_{\mathrm{gt}}}      %

\newcommand{\liftname}{EA-Lift}
\newcommand{\liftlong}{Evidence-Anchored Lifting}  %

\newcommand{\liftfamily}{Generated-Video-to-3D Lifting\xspace}

\newcommand{\dmgref}{damaged-video reference\xspace}   %
\newcommand{\gtref}{GT-video reference\xspace}        %
\newcommand{\dataset}{ArchaeoPairs Dataset\xspace}
\newcommand{\quimbaya}{Quimbaya-Treasure\xspace}

\newcommand{\stageone}{Stage 1: Text-Guided Damaged-to-Restored Video Generation}
\newcommand{\stagetwo}{Stage 2: \liftfamily with \liftname{}}
\newcommand{\stageonetitle}{Stage 1: Restored Video Generation}
\newcommand{\stagetwotitle}{Stage 2: 3D Lifting with \liftname{}}
\newcommand{\comproutes}{Comparison with Existing Methods across Restoration Pipeline}
\newcommand{\complift}{Comparison with \liftfamily Methods on Our Restoration Framework}
\newcommand{\ablationours}{Ablation of \ours{}}
\newcommand{\Zd}[1]{D_{\mathrm{dmg},#1}}   %
\newcommand{\Dmono}[1]{D_{\mathrm{mono},#1}} %
\newcommand{\Dal}[1]{D_{\mathrm{align},#1}}  %

\definecolor{rankfirstcol}{RGB}{255,153,153}
\definecolor{ranksecondcol}{RGB}{255,204,153}
\definecolor{rankthirdcol}{RGB}{255,255,153}
\newcommand{\rankfirst}[1]{\cellcolor{rankfirstcol}#1}
\newcommand{\ranksecond}[1]{\cellcolor{ranksecondcol}#1}
\newcommand{\rankthird}[1]{\cellcolor{rankthirdcol}#1}

\title{ArchaeoRestore: 3D Archaeological Restoration via Text-Guided Video Generation}
\renewcommand{\shorttitle}{ArchaeoRestore}
\newcommand{\authorprofile}[3]{%
  \href{https://openreview.net/profile?id=#1}{\textcolor{black}{#2}}%
  \textsuperscript{#3}%
}
\author{%
  \authorprofile{~Yiming_Du10}{Yiming Du}{1,3},
  \authorprofile{~Xuqin_Wang1}{Xuqin Wang}{2,3},
  \authorprofile{~Yang_Bai21}{Yang Bai}{1,3},
  \authorprofile{~Tao_Wu1}{Tao Wu}{2},
  \authorprofile{~Zihao_Zhu13}{Zihao Zhu}{2}\\[3pt]
  \bfseries \authorprofile{~Jianfei_LI1}{Jianfei LI}{4},
  \authorprofile{~Riccardo_Marin1}{Riccardo Marin}{2,3},
  \authorprofile{~Gitta_Kutyniok2}{Gitta Kutyniok}{1,3},
  \authorprofile{~David_R\%C3\%BCgamer1}{David R\"ugamer}{1,3}\\[8pt]
  {\normalfont\small
    \textsuperscript{1}LMU Munich\quad
    \textsuperscript{2}Technical University of Munich}\\[1pt]
  {\normalfont\small
    \textsuperscript{3}Munich Center for Machine Learning (MCML)\quad
    \textsuperscript{4}Hong Kong Baptist University}%
}
\date{}

\begin{document}
\raggedbottom
\maketitle
\begin{abstract}

Digital restoration of archaeological artifacts is important for cultural heritage preservation. However, under multi-type degradation, reconstructing fine texture and complete 3D geometry while preserving the intact surface remains challenging. 2D inpainting often introduces cross-view 3D inconsistencies, while 3D generative models rarely restore geometry and texture jointly under text guidance. We introduce \ours{}, a text-guided framework that repairs damaged scans using video restoration and \liftlong{}, preserving the intact surface and adding fill only where the input mesh is incomplete. Since paired data are scarce, we build \dataset{} with damaged--intact pairs, rendered videos, text descriptions, and damage masks for domain adaptation and evaluation. Benchmarking image-to-3D, direct 3D, and video-based methods across intact, damaged, and missing regions in 2D and 3D shows that \oursplain{} preserves the intact surface while restoring damaged regions and the missing shape with minimal invented surface.

\end{abstract}
\section{Introduction}
\label{sec:intro}

Archaeological artifacts are primary material evidence of past societies, social organization, technology, and cultural exchange, as seen in their form, craftsmanship, and surface ornament~\cite{renfrew1991archaeology}. Burial and circulation cause structural loss and surface degradation, such as weathering, abrasion, and corrosion~\cite{cronyn2003elements}. Physical restoration can alter or obscure an artifact's current state and is hard to reverse~\cite{munoz2012contemporary}. Hypothetical digital restoration avoids this: from a 3D scan of the damaged artifact, it produces a model of its probable original appearance without touching the object. Keeping surviving evidence separate from the hypothetical completion removes the trade-off of physical restoration between preserving traces of decay and showing the possible original appearance~\cite{pietroni2021virtual,lopez2011principles}, and gives archaeologists a basis to compare, classify, and reason about artifacts~\cite{karasik20083d,grosman2008application}.

\begin{figure}[t]
\centering
\includegraphics[width=\linewidth]{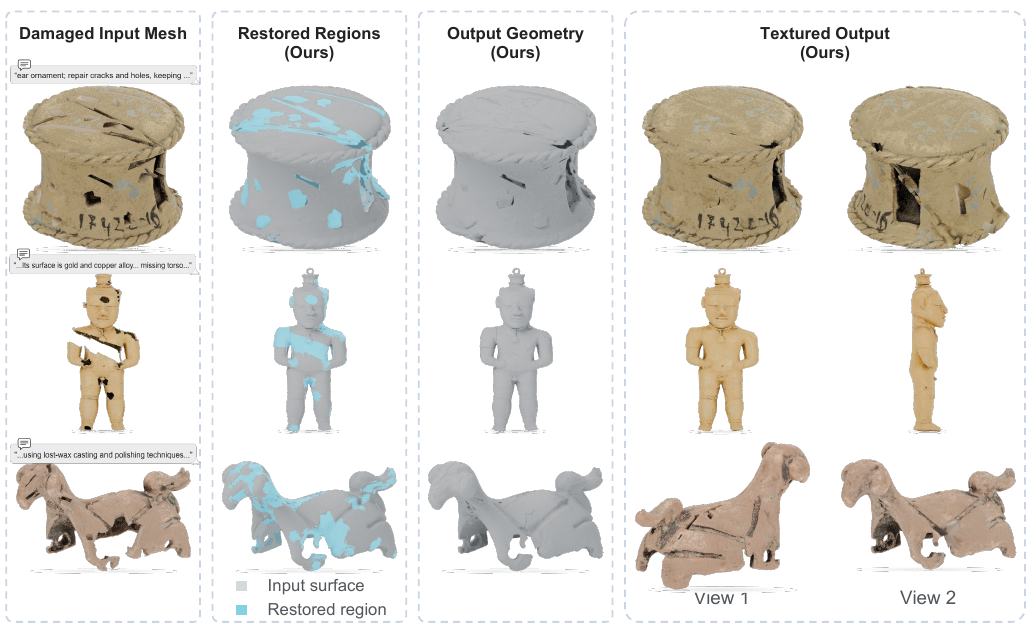}
\caption{\textbf{\ours{} restores damaged heritage scans in 3D.} From a damaged textured scan and a text description, it completes the surface and texture damage (blue: fill; grey: intact) and outputs a closed, textured mesh, shown here from two views.}
\label{fig:teaser}
\end{figure}

Unlike generic 3D generation or completion, credible digital restoration of artifacts should meet four requirements. {\bf R1: Fidelity.} Intact regions are surviving evidence and must be kept as scanned~\cite{denard2009london}. {\bf R2: Joint Completion.} Damage affects both surfaces and structure, so geometry and ornament should be recovered together in 3D. Completions should stay faithful to the artifact's form and style~\cite{international1964venice}: restored ornament should match surviving motifs at boundaries in orientation and spacing, while existing decoration informs the shape of missing parts. {\bf R3: Minimal Intervention.} Restoration adds material only where it is missing and does not alter or extend the artifact elsewhere~\cite{international1964venice}. {\bf R4: Controllability.} Archaeological knowledge and reconstruction hypotheses should guide the completion of specific structural and decorative details~\cite{bentkowska2012paradata}. These requirements evaluate generative restoration on conservation grounds rather than on visual plausibility alone.

Existing approaches each meet part of these requirements. 2D image restoration and editing provide rich appearance priors~\cite{rombach2022high}, but independently generated views disagree in geometry, hindering coherent 3D reconstruction~\cite{pan2025diga3d}. 3D-native completion recovers geometry and provides an explicit spatial representation~\cite{chu2023diffcomplete,sipiran2022data}, but leaves joint restoration of geometry and surface ornament open. Text carries expert knowledge, and expert input already guides 2D heritage reconstruction, \eg fragment reassembly~\cite{safaei2025solving} and generative image reconstruction~\cite{arzomand2026harf}. However, text-guided completion of 3D geometry and ornament together has not been studied so far. This raises our question: to what extent do existing generative methods meet conservation-grounded requirements, and can their strengths be combined to overcome these limitations?

Rendering the scanned artifact along a known camera trajectory produces an ordered sequence of spatially related views, combining geometrically constrained 3D reconstruction with generative appearance models. Pretrained video diffusion models provide strong appearance priors and model frames jointly, keeping completions more consistent across views than independent image generation~\cite{liu2024syncdreamer}. Conditioned on this video of the damaged scan and a text description, video-to-video restoration repairs damaged regions without requiring damage masks. However, consistency across frames does not guarantee metric 3D consistency, and reconstructing the entire mesh from generated views would overwrite the intact original surface.

We therefore propose \oursplain{}, a two-stage approach to restore damaged heritage scans while meeting the four requirements. Given a damaged scan and a text description, Stage 1 restores the artifact in a video rendered along known camera views. In Stage 2, our \liftlong{} (\textbf{\liftname{}}) module lifts the restored video to 3D while preserving the intact surface, producing a complete, textured mesh (Fig.~\ref{fig:teaser}).

However, realizing this restoration pipeline requires paired damaged--intact artifacts, which are scarce in reality since each excavated find undergoes unique deterioration shaped by its material and burial environment~\cite{dwivedi2019archaeometallurgical, carvalho2023metallic}. Archaeological 3D datasets rarely include intact counterparts, while generic 3D datasets lack the heterogeneous~\cite{sellan2022breaking}, overlapping degradation of archaeological finds, limiting domain adaptation and controlled evaluation. To address this scarcity, we build \dataset{} with a procedural damage synthesis pipeline that turns intact 3D artifacts into damaged--intact pairs with three damage families, and renders each pair along shared camera trajectories with known cameras. The damage masks are kept for evaluation only. \dataset{} supports both training and evaluation against the intact reference.

\noindent Our key contributions are:
\begin{enumerate}
{\item \bf A 3D artifact restoration framework.} 
\oursplain{} restores a damaged artifact in a video rendered along a known camera trajectory, guided by text and without requiring damage masks at inference, then lifts it to 3D via {\liftname{}}, which aligns generated frame depths across views and to the scan, keeping the intact surface while filling only missing geometry and texture.

{\item \bf A paired damaged--intact 3D dataset.} We construct \dataset{} by simulating four types of archaeological damage on intact 3D scans, providing pixel- and vertex-aligned damaged--intact pairs with text descriptions for training and controlled evaluation.

\item {\bf Region-wise evaluation and benchmark of 3D restoration.} We measure fidelity, joint completion, minimal intervention, and controllability on intact and missing regions in 2D and 3D, isolating video-generation and 3D-lifting errors. Benchmarking image-to-3D, direct 3D completion, and video-based restoration shows that \oursplain{} preserves the intact surface and completes missing shape with minimal invented surface.

\end{enumerate}

\begin{figure}[!t]
\centering
\includegraphics[width=1\textwidth]{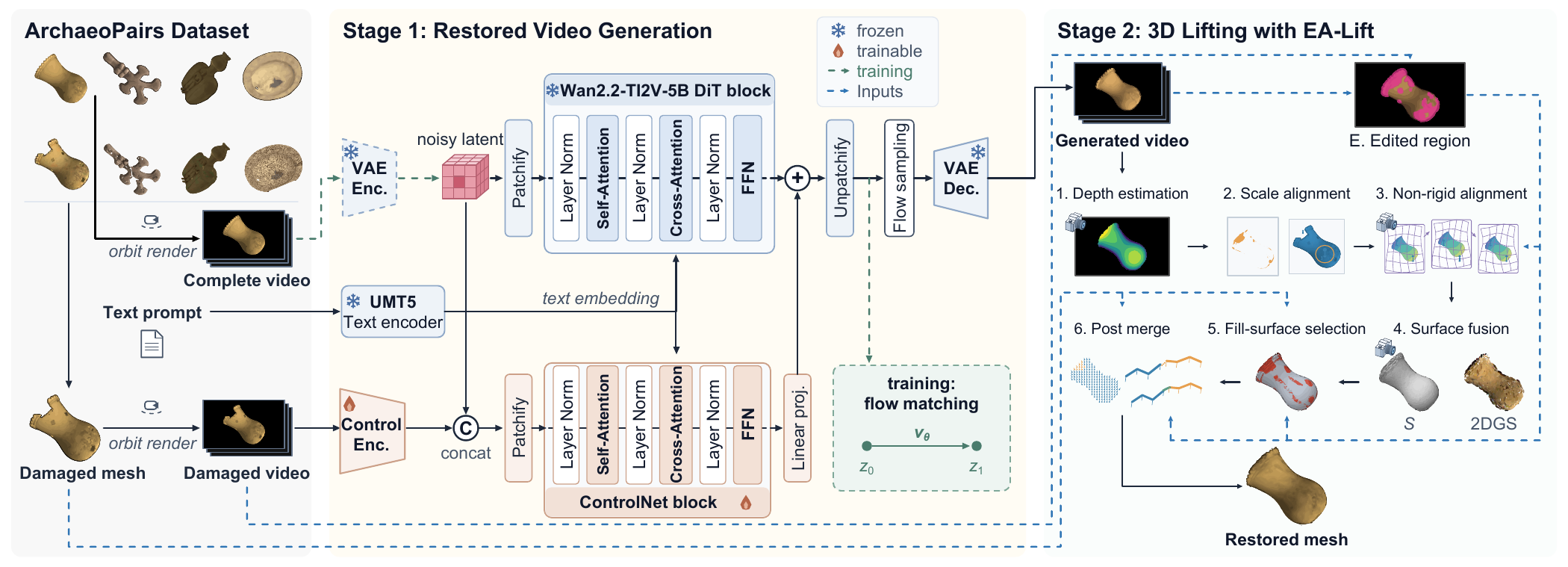}
\caption{\textbf{Method: overview of \ours{}.} (a) \dataset{}: damaged and complete meshes rendered along the same camera trajectory, with a text description. (b) \stageonetitle{}: a trainable ControlNet branch conditions a frozen Wan2.2-TI2V-5B on the damaged video and the prompt, trained with flow matching. (c) \stagetwotitle{}, with our proposed \textbf{\liftname{}}: the edited region (E), obtained from the generated and damaged videos, guides the non-rigid depth alignment (3), fill-surface selection (5), and post-merge texture (6). The depth of each generated frame is estimated (1), aligned in scale to $\Md$ (2) and aligned across frames (3), then fused into a surface (4; 2DGS shown, Poisson is the default). The post-merge selects the fill surface (5), without the GT mesh or damage masks, and joins it with $\Md$ into the restored mesh (6).}
\label{fig:pipeline}
\end{figure}

\section{Related Work}
\label{sec:related_work}

\subsection{Digital Restoration of Cultural Heritage}
Computational heritage restoration has addressed fragment reassembly and image-based appearance recovery. For reassembly, simulated fracture data~\cite{sellan2022breaking}  and real excavated fresco fragments with archaeological ground truth~\cite{tsesmelis2024re} have enabled learning-based assemblers~\cite{lu2023jigsaw} and human-in-the-loop solvers~\cite{safaei2025solving}. For recovery, neural inpainting has been applied to murals~\cite{han2025diffumural,hu2025guidepaint} and Greek pottery~\cite{tsavaliasathena}, and expert archaeological knowledge has been used in generative image reconstruction~\cite{arzomand2026harf}. All of these work on 2D images. Generative AI is still rarely used for 3D heritage reconstruction and tends to favor visual plausibility over transparency~\cite{lombardi2026generative}, whereas conservation guidelines require surviving evidence to stay distinguishable from hypothesis~\cite{Denard2012LondonCharter}. \oursplain{} treats restoration in this sense: a hypothesis on a 3D scan that keeps the surviving surface (R1) and adds material only where it is missing (R3).

\subsection{Image and Video Generative Inpainting}
Diffusion models enable text-guided inpainting of images~\cite{huang2025mtadiffusion} and videos~\cite{jiang2025vace}, with edits propagated over time~\cite{guo2025keyframe,zhangtrajectory}. As temporal smoothness in 2D does not fix a surface across viewpoints, recent work therefore injects 3D priors into video generation through depth-based view warping~\cite{huang2025vivid4d}, latent reprojection~\cite{zhang2026larp}, or joint geometry estimation~\cite{hu2026geometry}. These methods make generated views more consistent with each other. \oursplain{} restores the damaged artifact by damage-conditioned video-to-video generation without masks and then lifts the video to 3D anchored on the scan with \liftname{}. %

\subsection{Generative 3D Completion and Reconstruction}
Native 3D methods complete missing geometry from learned shape priors, through latent SDF diffusion~\cite{cheng2023sdfusion}, structured primitives~\cite{unico}, or zero-shot completion that preserves the observed geometry~\cite{lascomp}. Multi-view generative approaches extend 2D inpainting to textured 3D editing, reconstructing edited objects from masked multi-view images~\cite{barda2025instant3dit} or adapting video diffusion to 3D completion~\cite{feng2025objfiller3d}. Their use for damaged archaeological artifacts remains largely unexplored. We compare these routes directly with \oursplain{} under the same requirements. %

\subsection{Synthetic Damage Modeling and Restoration Benchmarks}
Synthetic degradation is the standard way to build paired restoration data in 2D~\cite{wang2021real}. In 3D, simulated cuts and fractures serve reassembly~\cite{chen2022neural,sellan2022breaking}, and synthesized incomplete--complete pairs serve joint shape and texture restoration~\cite{shen2025restore3d}. Heritage datasets provide real fragments for reassembly~\cite{tsesmelis2024re}, damage annotations for analog media~\cite{ivanova2025artefact}, and deterioration annotation for textured 3D artifacts~\cite{hu2026automatic}. None models the coupled surface degradation and structural loss of archaeological finds, and excavated objects rarely have a verified pre-damage reference for quantitative evaluation. 
The \dataset{} fills this gap with aligned damaged--intact pairs, videos and text descriptions, and our evaluation scores each requirement on its own region, in 2D and 3D.
\section{Methodology}
\label{sec:methodology}

\begin{figure}[th]
\centering
\includegraphics[width=0.85\textwidth]{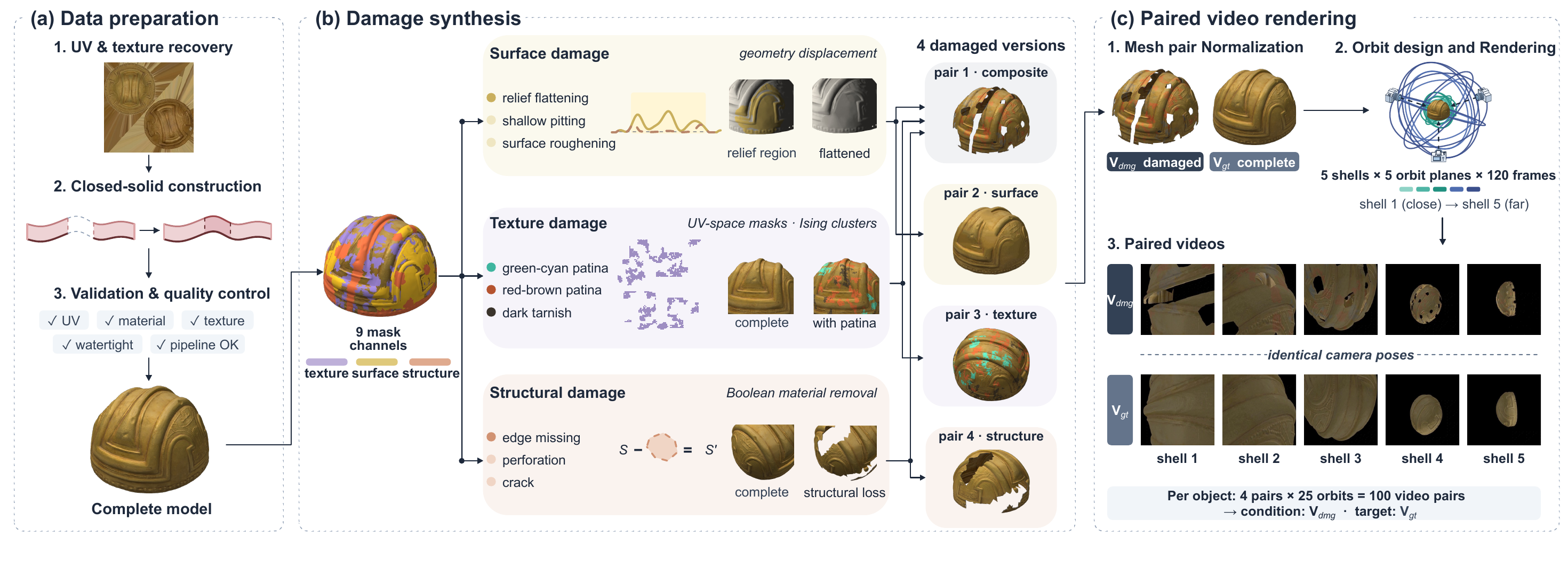}
\caption{\textbf{\dataset{} Creation.} (a) Data preparation: each collected scan becomes a complete model. (b) Damage synthesis: surface, texture and structural damage yield three single-damage versions and one compositional version per object. (c) Paired video rendering: each (damaged, complete) mesh pair is rendered along the same camera trajectories, so both videos share the camera poses.}
\label{fig:data_pipeline}
\end{figure}

Given a textured 3D scan of a damaged artifact and a text description, \oursplain{} recovers a completed textured mesh in the coordinate frame of the scan (Fig.~\ref{fig:pipeline}). Sec.~\ref{sec:formulation} defines the task and formalizes this factorization, Sec.~\ref{sec:dataset} presents the paired data built for it, and Sec.~\ref{sec:pipeline} details the two stages of \oursplain{}. Tab.~\ref{tab:notation} lists the notation.

\subsection{Problem Formulation and Task Definition}
\label{sec:formulation}

We normalize $\Md$ to the origin and a unit bounding-box diagonal. On the complete reference mesh $\Mgt$, we define the intact region $\Oint$, where $\Md$ matches $\Mgt$ in geometry and texture, and the damaged region $\Odmg$, which contains the missing region $\Omiss \subset \Odmg$, the surface of $\Mgt$ absent from $\Md$. In archaeological finds, $\Odmg$ combines three levels of deterioration~\cite{cronyn2003elements,scott2002copper}: \emph{texture damage} alters surface color (\eg patina, tarnish) without changing geometry, \emph{surface damage} (\eg pitting, worn relief) displaces the surface slightly along the normal, and \emph{structural loss} (\eg cracks, perforations, missing edges) removes material. Their combination is \emph{compositional damage} (Fig.~\ref{fig:data_pipeline}b). At test time, the location and type of $\Odmg$ are unknown.

\medskip
\noindent{\bf Task requirements.}
The four requirements of Sec.~\ref{sec:intro} are each stated on a region of the output $\Mhat$ (Tab.~\ref{tab:metrics}):
{\bf R1: Fidelity.} On $\Oint$, $\Mhat$ keeps $\Md$.
{\bf R2: Joint Completion.} On $\Odmg$, the missing shape on $\Omiss$ is completed together with the surface and texture damage, and joins the surrounding surface without a seam across the seam band $\Oseam$.
{\bf R3: Minimal Intervention.} $\Mhat$ adds surface only where material is missing, so no invented surface $\Oinv$, \ie, output surface off $\Mgt$, is created.
{\bf R4: Controllability.} The completion follows the text description $\cprompt$.

\subsection{\texorpdfstring{\dataset{}}{ArchaeoPairs Dataset}}
\label{sec:dataset}

Studying this problem requires paired damaged and complete meshes in a shared frame, which real excavated artifacts rarely provide and no existing dataset offers. We therefore build the \dataset{}: we collect intact scans, synthesize damaged counterparts and render both along the same camera trajectories (Fig.~\ref{fig:data_pipeline}, Sec.~\ref{sec:suppl_dataset}).

\noindent{\bf 3D Cultural-Heritage Object Collection.}
\label{sec:data_collection}
We collect $319$ textured scans in two tiers. The \emph{open-access} tier holds $171$ public meshes from heritage repositories: the Pre-Columbian artifacts of the Quimbaya Treasure (\quimbaya{})~\cite{gdh_quimbaya}, medieval coins~\cite{dunker2024medieval}, the Cleveland Museum of Art~\cite{cma_openaccess} and other museum collections. The \emph{authorized} tier holds $148$ non-public scans from our partner museums. We will release the open-access tier.

\noindent{\bf Paired Objects: Mesh Synthesis}
\label{sec:data_damage}
A procedural pipeline turns each intact scan $\Mgt$ into damaged counterparts $\Md$ with per-face and per-texel damage masks: texture damage recolors texels, surface damage displaces vertices, and structural damage removes material, each with three types (Sec.~\ref{sec:suppl_dataset}). Each object yields three \emph{single-damage} pairs, one per damage family, and one \emph{compositional-damage} pair that combines all three families.

\noindent{\bf Paired videos and text descriptions.}
\label{sec:data_render}
\label{sec:orbit_render}
Each pair is rendered along the same $15$ closed camera trajectories, which gives the damaged video $\Vd$ and the complete video $\Vgt$ of $N = 49$ frames with identical, known poses, so the intact region appears unchanged in $\Vd$. A domain expert wrote one text description $\cprompt$ of about $115$ words per object, following~\cite{li2023comprehensive,ma2025corrosion}, which describes the object, the parts to repair and the features to preserve. The triplets $(\Vd, \Vgt, \cprompt)$ train Stage 1 (Sec.~\ref{sec:video_restoration}). In total, $1,276$ mesh pairs give $19,140$ video pairs. Sec.~\ref{sec:suppl_rendering} gives the rendering settings and the data split.

\subsection{\texorpdfstring{\ours{}}{ArchaeoRestore}}
\label{sec:pipeline}

\noindent{\bf Restoring the mesh through a video along known cameras.}
To combine 2D generative priors with 3D geometric exactness, we factorize the mapping $\Md \mapsto \Mhat$ through a video of $N$ frames rendered along a closed camera trajectory $\Cam = (K, \{T_i\}_{i=1}^{N})$, with intrinsics $K$ shared by all frames and one pose $T_i$ per frame:
\begin{equation}
\begin{aligned}
\Vd &= \mathcal{R}(\Md; \Cam), \quad \Vg = G_\theta(\Vd, \cprompt), \\
\Mhat &= \Phi\big(\Vg, \Vd, \Cam, \Md\big),
\end{aligned}
\label{eq:factorization}
\end{equation}
where the mesh renderer $\mathcal{R}$ returns one frame per pose. \oursplain{} thus follows the video generation $\rightarrow$ 3D restoration framework with two stages. In \stageone{}, $G_\theta$ uses the damaged video $\Vd$ and the text description $\cprompt$ to generate the video $\Vg$ along the same camera trajectory. It sees all sides of the artifact in an ordered sequence and uses its pretrained prior to complete the missing shape and damaged texture across views ({\bf R2, R4}). In \stagetwo{}, $\Phi$ lifts $\Vg$ to 3D with the algorithm we propose, \liftlong{} (\liftname{}), followed by the post-merge. \liftname{} anchors the lifting on the scan $\Md$: a scale alignment and a non-rigid ICP~\cite{besl1992method,amberg2007optimal} fit the per-frame depths of $\Vg$ to the scan depth of $\Md$, and screened Poisson reconstruction fits one surface. The post-merge then copies $\Md$ unchanged on $\Oint$ and adds only its estimate of the surface to restore, without the GT mesh or a damage mask ({\bf R1, R3}). Secs.~\ref{sec:suppl_method} and~\ref{sec:suppl_impl} give details and configurations.

\subsubsection{\stageonetitle{}}
\label{sec:video_restoration}
Starting from the damaged video $\Vd$ and the text description $\cprompt$, we aim to obtain a video $\Vg$ that depicts the restored artifact from the same cameras $\Cam$. We use the pretrained latent diffusion transformer Wan2.2-TI2V-5B~\cite{wan2025}. Its video autoencoder (VAE) compresses the $49$ frames into a latent video $x$, and the transformer generates in this latent space. We keep the generator frozen and add a trainable ControlNet branch~\cite{zhang2023adding}, which encodes $\Vd$ and injects it into the transformer blocks, so that the generated frames stay tied to the scan. No damage masks are given. The generator itself decides where to restore, and $\cprompt$ steers what is restored (R2, R4).

\medskip
\noindent{\bf Training.}
\label{sec:training}
We train only the ControlNet branch, on the triplets $(\Vd, \Vgt, \cprompt)$ of the \dataset{}, with the flow-matching objective of the generator~\cite{wan2025}. The latent $x$ of $\Vgt$ is mixed with Gaussian noise $\epsilon \sim \mathcal{N}(0, I)$ at a noise level $\sigma$, and the network $v_\theta$, the transformer with its ControlNet branch, predicts the velocity $\epsilon - x$:
\begin{equation}
\begin{aligned}
\mathcal{L}_{\text{FM}} &= \mathbb{E}_{x, \epsilon, t}\,\Big\| v_\theta\big(x_\sigma, \sigma, \Vd, \cprompt\big) - (\epsilon - x) \Big\|_2^2, \\
x_\sigma &= (1 - \sigma)x + \sigma\epsilon, \qquad \sigma = \frac{5t}{1 + 4t}, \qquad t \sim \mathcal{U}(0, 1),
\end{aligned}
\label{eq:flow_matching}
\end{equation}
where the noise schedule of the generator maps the training time $t$ to $\sigma$. The prompt $\cprompt$ is randomly dropped during training to enable classifier-free guidance. At inference, $G_\theta$ samples from noise with $v_\theta$.

\subsubsection{\stagetwotitle{}}
\label{sec:ealift}
Lifting a video to 3D estimates a depth map per frame and fuses the maps into one surface~\cite{curless1996volumetric,kazhdan2013screened}. On a generated video, this meets two problems. First, a monocular depth map is known only up to a per-frame scale and offset~\cite{da3}, and the generated frames are slightly inconsistent with each other, so naively fused depths form layered surfaces or holes~\cite{kopf2021robust}. Second, the generator re-synthesizes every pixel, so a surface lifted from $\Vg$ alone would replace the intact surface of $\Md$ with a lower-fidelity copy and violate R1. \liftname{} solves the first problem by anchoring each depth map to $\Md$ where the generator preserved the scan geometry and by making neighboring frames consistent in 3D, and the second by keeping $\Md$ and adding only the surface that the restored video adds beyond it.

\medskip
\noindent{\bf Depth estimation and scale alignment.}
\label{sec:depth_refinement}
For every frame of $\Vg$, we need a depth map that gives the true distance from the camera in the frame of $\Md$, including on the restored parts. Two depth maps are available, and each has only half of what we need. The depth $\Dmono{i}$ predicted by Depth Anything 3 (DA3)~\cite{da3} for frame $i$ covers the whole object, but only up to an unknown scale and offset. The scan depth $\Zd{i}$, i.e., the depth of the input scan $\Md$ seen from camera $i$, has the true distances, but it is missing where material is missing. We combine them by fitting a scale $\alpha_i$ and an offset $\beta_i$ that map $\Dmono{i}$ onto $\Zd{i}$:
\begin{equation}
\begin{aligned}
(\alpha_i, \beta_i) &= \arg\min_{\alpha, \beta} \sum_{u \in \mathcal{V}_i} \big( \alpha \Dmono{i}(u) + \beta - \Zd{i}(u) \big)^2, \\
D_i &= \alpha_i \Dmono{i} + \beta_i,
\end{aligned}
\label{eq:scale_fit}
\end{equation}
where $\mathcal{V}_i = \{u \mid \Zd{i}(u) > 0\}$ is the set of pixels where the scan is visible and requires no damage mask. The aligned depth $D_i$ covers the whole object and has the same scale as $\Md$. Restored structures do not match $\Md$, so we repeat the fit without the pixels of largest residual, and they do not bias the scale.

\medskip
\noindent{\bf Non-rigid depth alignment.}
After the scale fit, neighboring depth maps still disagree locally, because the generated frames are not perfectly consistent. We therefore correct each depth map with smooth per-pixel scale and offset maps $s_i$ and $o_i$ (non-rigid ICP~\cite{amberg2007optimal}), guided by two constraints: the depth should equal the scan depth $\Zd{i}$ wherever the generator preserves, and neighboring frames should be consistent in 3D, i.e., a surface point seen in two neighboring frames should be placed at the same 3D position by both depth maps. We denote the set of preserved pixels of frame $i$, where the generator kept the geometry of the scan, as $\Pres_i$. A pixel $u$ is regarded as preserved if the scan is visible there and the pixel either lies outside the edited region $\Region_i$, i.e., the pixels where the generated frame looks different from the damaged frame, or keeps the scan depth up to $\delta$:
\begin{equation}
\begin{aligned}
\Pres_i = \big\{ u \;\big|\;& \Zd{i}(u) > 0 \,\wedge\, \\
& \big( u \notin \Region_i \,\vee\, |D_i(u) - \Zd{i}(u)| \le \delta \big) \big\}.
\end{aligned}
\label{eq:unchanged}
\end{equation}
$\Region_i$ collects the pixels whose color or silhouette differs between $\Vg^{i}$ and $\Vd^{i}$ (Eq.~\eqref{eq:restoration_region}).

The depth test keeps pixels where only the color changed (\eg, removed patina). Both constraints then enter one objective over all frames:
\begin{equation}
\begin{aligned}
&\min_{\{s_i, o_i\}_{i=1}^{N}} \; \lambda_{\text{scan}} E_{\text{scan}} + E_{\text{nbr}} + \lambda_s E_{\text{smooth}} + \lambda_p E_{\text{prior}}, \\
&\text{with } \Dal{i} = s_i \odot D_i + o_i,
\end{aligned}
\label{eq:nonrigid_loss}
\end{equation}
where $\odot$ is the per-pixel product and the scalars $\lambda$ weight the terms. The first constraint is $E_{\text{scan}}$, which penalizes the difference between $\Dal{i}$ and $\Zd{i}$ on $\Pres_i$. The second is $E_{\text{nbr}}$, which back-projects the pixels of frame $i$ to 3D with $\Dal{i}$, projects these points into each neighboring frame $j$, and penalizes the difference between their depth and $\Dal{j}$. The last two terms regularize the maps, keeping them smooth and close to $(s_i, o_i) = (1, 0)$. The aligned depths $\{\Dal{i}\}$ thus equal the scan depth $\Zd{i}$ on the preserved pixels $\Pres_i$ (R1) and place the surface points seen by neighboring frames consistently in 3D R2). Sec.~\ref{sec:suppl_method_stage2} details the edited region, $\Pres_i$ and each term.

\medskip
\noindent{\bf Surface: Poisson or 2DGS.}
\label{sec:global_recon}
Finally, the aligned depths are fused into one surface $S$ in one of two ways. \liftname{} (Poisson), our default, back-projects $\{\Dal{i}\}$ to oriented points and runs screened Poisson reconstruction~\cite{kazhdan2013screened}. \liftname{} (2DGS) instead fits 2D Gaussian Splatting~\cite{huang20242d} to the frames of $\Vg$, supervised by the RGB images and the aligned depths, and fuses its rendered depths into a TSDF (Sec.~\ref{sec:suppl_method_stage2}). Either way, $S$ covers the whole object.

\medskip
\noindent{\bf Post-merge.}
\label{sec:merge_texture}
The lifted surface $S$ comes from generated frames, whereas $\Md$ holds the intact surface at scan resolution. We therefore keep $\Md$ and take from $S$ only the fill surface $A \subset S$ (Eq.~\eqref{eq:added_surface}), our estimate of the surface to add (missing shape and removed relief): the faces that lie off $\Md$ inside the edited region or close an open boundary of $\Md$. This selection needs neither the GT mesh nor a damage mask. The output geometry is
\begin{equation}
\Mhat = \mathrm{Poisson}(\Md \cup A),
\label{eq:post_merge}
\end{equation}
where screened Poisson reconstruction~\cite{kazhdan2013screened} joins the two into one closed mesh, and the texture comes from $\Vg$ inside the edited region and from $\Vd$ elsewhere. $\Mhat$ thus keeps the scan on $\Oint$ (R1) and adds surface only where the restored video adds it (R3). Sec.~\ref{sec:suppl_method_stage2} gives the selection rule and its assumptions.

\section{Experiment}
\label{sec:experiment}

We compare \oursplain{} across three frameworks that apply generative priors to 3D restoration.
(i) \emph{2D image editing $\rightarrow$ image-to-3D} offers strong appearance priors but infers the whole object from one view.
(ii) \emph{3D-native completion} completes shape directly but may alter intact surfaces and does not restore texture.
(iii) \emph{Video generation $\rightarrow$ 3D} covers all sides along a known camera trajectory and restores shape and texture under text guidance, but depends on video consistency and lifting onto the scan.
As \oursplain{} follows this framework, we also compare \liftfamily methods on the same generated video. A good restoration preserves intact surfaces (R1), completes missing shape and texture (R2), adds nothing where nothing is missing (R3), and follows the text (R4).
These requirements compete across regions, so whole-object scores cannot distinguish scan preservation from replacement.
We evaluate each requirement in its relevant region in both video and 3D, with diagnostics that trace losses between stages (Tab.~\ref{tab:metrics}).
The experiments address three questions:
\begin{itemize}
\item[{\bf Q1}] Across frameworks and damage families, which methods best balance R1--R3? (Sec.~\ref{sec:main_comparison})
\item[{\bf Q2}] Within the video generation $\rightarrow$ 3D framework, how do the video, lifting and post-merge affect this balance? (Secs.~\ref{sec:video_to_3d_loss} and~\ref{sec:ablation_integration})
\item[{\bf Q3}] Does the text description change how much damage is restored (R4)? (Sec.~\ref{sec:ablation_integration})
\end{itemize}

\subsection{Experimental Setup}
\label{sec:exp_setup}

\noindent{\bf Implementation.}
\label{sec:exp_impl}
Stage 1 trains only the ControlNet layers on the \dataset{} train split and keeps the Wan2.2-TI2V-5B backbone~\cite{wan2025} frozen. Stage 2 needs no training. Unless stated otherwise, \oursplain{} lifts with \liftname{} (Poisson). Sec.~\ref{sec:suppl_impl_ours} lists all settings.

\noindent{\bf Evaluation set.}
\label{sec:exp_eval_setup}
We evaluate $120$ paired samples from the \dataset{} validation split, $30$ per damage family (Sec.~\ref{sec:suppl_eval_set}). Each provides $\Md$, $\Mgt$, $\cprompt$, $\Vd$, and $\Vgt$ with known cameras; damage masks are used only by metrics. Sec.~\ref{sec:held_out} additionally evaluates the held-out test split.

\noindent{\bf Metrics.}
\label{sec:exp_metrics}
Each requirement is scored on its region: R1 by Copy on the \emph{intact region} $\Oint$, R2 by Fill (strict $1\%$, lenient $5\%$) on the \emph{missing region} $\Omiss$ and by Seam on the \emph{seam band} $\Oseam$, and R3 by the invented-material precision, the share of the result surface assigned to $\Omiss$ that lies on $\Mgt$. The rest of that surface is the \emph{invented surface} $\Oinv$. In the generated video, \emph{filled} and \emph{overfill} measure completion and added object, and the diagnostics warp error and \emph{fill survival} measure cross-frame consistency and how much of the video's fill survives lifting. Sec.~\ref{sec:suppl_eval} gives the exact definitions.

\noindent{\bf Reading the tables.}
Results are means over $120$ samples, and / marks a metric that does not apply. The best three results per column are shaded \colorbox{rankfirstcol}{red}, \colorbox{ranksecondcol}{orange} and \colorbox{rankthirdcol}{yellow}, and reference rows are unranked. Every \liftfamily method runs its default setup with its post-merge (Tab.~\ref{tab:variants}), and a failed run scores $0$ on the 3D shape metrics.

\subsection{\comproutes{}}
\label{sec:main_comparison}
\begin{table}[t]
\centering
\scriptsize
\setlength{\tabcolsep}{3.2pt}
\caption{\textbf{\comproutes{}: 3D results.} }
\label{tab:main}
{%
\begin{adjustbox}{max width=\linewidth}
\begin{tabular}{lccccccccc}
\toprule
 Method & \multicolumn{5}{c}{B. 3D vs.\ GT mesh} & \multicolumn{4}{c}{C. Re-render of the 3D result} \\
\cmidrule(lr){2-6}\cmidrule(lr){7-10}
 & \multicolumn{1}{c}{\textit{copy}} & \multicolumn{2}{c}{\textit{fill}} & \multicolumn{1}{c}{\textit{invented}} & \multicolumn{1}{c}{\textit{seam}} & \multicolumn{1}{c}{\textit{copy}} & \multicolumn{2}{c}{\textit{fill fidelity}} & \multicolumn{1}{c}{\textit{2D$\rightarrow$3D}} \\
\cmidrule(lr){2-2}\cmidrule(lr){3-4}\cmidrule(lr){5-5}\cmidrule(lr){6-6}\cmidrule(lr){7-7}\cmidrule(lr){8-9}\cmidrule(lr){10-10}
 & F@1\%$_\text{int}$\,$\uparrow$ & R@1\%\,$\uparrow$ & R@5\%\,$\uparrow$ & P@1\%\,$\uparrow$ & NC$_\text{seam}$\,$\uparrow$ & PSNR$_\text{int}$\,$\uparrow$ & PSNR$_\text{shape}$\,$\uparrow$ & LPIPS$_\text{shape}$\,$\downarrow$ & survival\,$\uparrow$ \\
\hline\hline
\multicolumn{10}{l}{\textit{Video generation $\rightarrow$ 3D: our generated video}} \\
\quad \ours{}: Wan2.2-ControlNet + \liftname{} (Poisson) & \rankfirst{96.37} & 58.14 & 94.99 & \ranksecond{74.93} & \ranksecond{0.827} & \rankfirst{28.31} & \ranksecond{22.90} & \rankfirst{0.221} & \rankfirst{43.27} \\
\quad Wan2.2-ControlNet + NeuS2 & 87.96 & \rankthird{58.62} & \rankthird{98.16} & 58.44 & 0.786 & \ranksecond{27.38} & \rankfirst{23.27} & \ranksecond{0.259} & \rankthird{9.74} \\
\midrule
\multicolumn{10}{l}{\textit{Video generation $\rightarrow$ 3D: other video generators}} \\
\quad CogVideoX-2B (canny) + \liftname{} (Poisson) & 63.76 & 40.10 & 90.26 & 38.76 & 0.712 & 23.64 & \rankthird{20.60} & 0.376 & -2.40 \\
\quad CogVideoX-2B (canny) + NeuS2 & 89.93 & 10.83 & 86.58 & 14.76 & 0.499 & 24.97 & 20.20 & 0.277 & -31.10 \\
\quad CogVideoX-5B (canny) + \liftname{} (Poisson) & 33.59 & 34.11 & 89.41 & 16.06 & 0.594 & 23.39 & 20.56 & 0.496 & \ranksecond{12.70} \\
\quad CogVideoX-5B (canny) + NeuS2 & \rankthird{94.86} & 5.32 & 82.73 & 5.73 & 0.479 & 24.95 & 19.95 & \rankthird{0.263} & -39.45 \\
\quad MiniMax-H3 (depth) + \liftname{} (Poisson) & \ranksecond{95.58} & 17.45 & 78.39 & \rankthird{70.07} & 0.715 & 23.70 & 18.42 & 0.291 & -176.09 \\
\quad MiniMax-H3 (depth) + NeuS2 & 91.44 & 16.65 & 87.84 & 50.44 & 0.497 & \rankthird{25.70} & 18.82 & 0.277 & -138.22 \\
\hline\hline
\multicolumn{10}{l}{\textit{Image editing $\rightarrow$ image-to-3D}} \\
\quad Qwen-Edit $\rightarrow$ TRELLIS, front image & 38.41 & 21.78 & 67.25 & 32.16 & 0.712 & 15.61 & 14.41 & 0.408 & / \\
\quad Qwen-Edit $\rightarrow$ TRELLIS, back image & 41.51 & 24.37 & 75.29 & 28.46 & 0.722 & 15.64 & 14.58 & 0.402 & / \\
\hline\hline
\multicolumn{10}{l}{\textit{3D completion}} \\
\quad UniCo $\rightarrow$ PrimFit & 45.56 & 43.24 & 80.60 & 52.45 & 0.768 & / & / & / & / \\
\quad SDFusion (damage region given) & 34.40 & 9.37 & 56.91 & 11.64 & 0.687 & / & / & / & / \\
\quad LaS-Comp (text) & 73.70 & \rankfirst{78.09} & \rankfirst{99.54} & 58.88 & \rankfirst{0.835} & / & / & / & / \\
\quad LaS-Comp (image, middle frame) & 88.86 & \ranksecond{74.08} & \ranksecond{98.24} & \rankfirst{79.94} & \rankthird{0.820} & / & / & / & / \\
\bottomrule
\end{tabular}
\end{adjustbox}}
\end{table}

\begin{table}[t]
\centering
\footnotesize
\setlength{\tabcolsep}{3.5pt}
\caption{\textbf{\comproutes{}, video generation $\rightarrow$ 3D: generated videos.} }
\label{tab:video}
\resizebox{\linewidth}{!}{%
\begin{tabular}{lccccc}
\toprule
 Method & \multicolumn{5}{c}{A. Generated video} \\
\cmidrule(lr){2-6}
 & \multicolumn{1}{c}{\textit{copy}} & \multicolumn{2}{c}{\textit{fill}} & \multicolumn{1}{c}{\textit{fill fidelity}} & \multicolumn{1}{c}{\textit{consist.}} \\
\cmidrule(lr){2-2}\cmidrule(lr){3-4}\cmidrule(lr){5-5}\cmidrule(lr){6-6}
 & PSNR$_\text{int}$\,$\uparrow$ & filled\,$\uparrow$ & overfill\,$\downarrow$ & PSNR$_\text{dmg}$\,$\uparrow$ & warp err.\,$\downarrow$ \\
\midrule
\multicolumn{6}{l}{\textit{Input and target}} \\
\quad GT video & / & / & / & / & 2.22 \\
\quad Damaged video (input) & 40.64 & 0.00 & 0.33 & 25.69 & 2.29 \\
\midrule
\multicolumn{6}{l}{\textit{Video generation $\rightarrow$ 3D: our generated video}} \\
\quad \ours{} Stage 1: Wan2.2-ControlNet & \rankfirst{24.73} & \rankthird{70.81} & \rankfirst{4.41} & \rankfirst{20.69} & \rankfirst{5.07} \\
\midrule
\multicolumn{6}{l}{\textit{Video generation $\rightarrow$ 3D: other video generators}} \\
\quad CogVideoX-2B (canny) & 11.55 & \rankfirst{99.67} & 91.52 & 12.00 & \rankthird{13.50} \\
\quad CogVideoX-5B (canny) & \rankthird{13.74} & \ranksecond{99.05} & \rankthird{91.15} & \rankthird{13.97} & \ranksecond{11.35} \\
\quad MiniMax-H3 (depth) & \ranksecond{18.02} & 34.63 & \ranksecond{5.37} & \ranksecond{15.19} & 13.61 \\
\bottomrule
\end{tabular}}
\end{table}
\begin{figure}
\centering
\setlength{\tabcolsep}{0.5pt}
\renewcommand{\arraystretch}{0.4}
\setlength{\figcw}{\dimexpr(\linewidth-18pt)/6-1pt\relax}
\begin{tabular}{ccccccc}
 & \multicolumn{2}{c}{\scriptsize Input / target} & \multicolumn{1}{c}{\scriptsize Ours} & \multicolumn{2}{c}{\scriptsize Other video generators} & \multicolumn{1}{c}{\scriptsize Image$\rightarrow$3D} \\[-1pt]
\cmidrule(lr){2-3}\cmidrule(lr){4-4}\cmidrule(lr){5-6}\cmidrule(lr){7-7}
 & \parbox[b]{\figcw}{\centering\tiny Damaged\\input} & \parbox[b]{\figcw}{\centering\tiny GT\\complete} & \parbox[b]{\figcw}{\centering\tiny \liftname{} (Poisson)} & \parbox[b]{\figcw}{\centering\tiny CogVideoX-2B (canny)\\+ \liftname{}} & \parbox[b]{\figcw}{\centering\tiny MiniMax-H3 (depth)\\+ \liftname{}} & \parbox[b]{\figcw}{\centering\tiny TRELLIS\\front} \\[1pt]
\raisebox{0.5\figcw}{\rotatebox[origin=c]{90}{\tiny\shortstack{17403-1\\front}}} & \includegraphics[width=\figcw,page=8]{assets/image-packs/heritage/recon_main_small.pdf} & \includegraphics[width=\figcw,page=9]{assets/image-packs/heritage/recon_main_small.pdf} & \includegraphics[width=\figcw,page=12]{assets/image-packs/heritage/recon_main_small.pdf} & \includegraphics[width=\figcw,page=7]{assets/image-packs/heritage/recon_main_small.pdf} & \includegraphics[width=\figcw,page=10]{assets/image-packs/heritage/recon_main_small.pdf} & \includegraphics[width=\figcw,page=11]{assets/image-packs/heritage/recon_main_small.pdf} \\
\raisebox{0.5\figcw}{\rotatebox[origin=c]{90}{\tiny\shortstack{17403-1\\back}}} & \includegraphics[width=\figcw,page=2]{assets/image-packs/heritage/recon_main_small.pdf} & \includegraphics[width=\figcw,page=3]{assets/image-packs/heritage/recon_main_small.pdf} & \includegraphics[width=\figcw,page=6]{assets/image-packs/heritage/recon_main_small.pdf} & \includegraphics[width=\figcw,page=1]{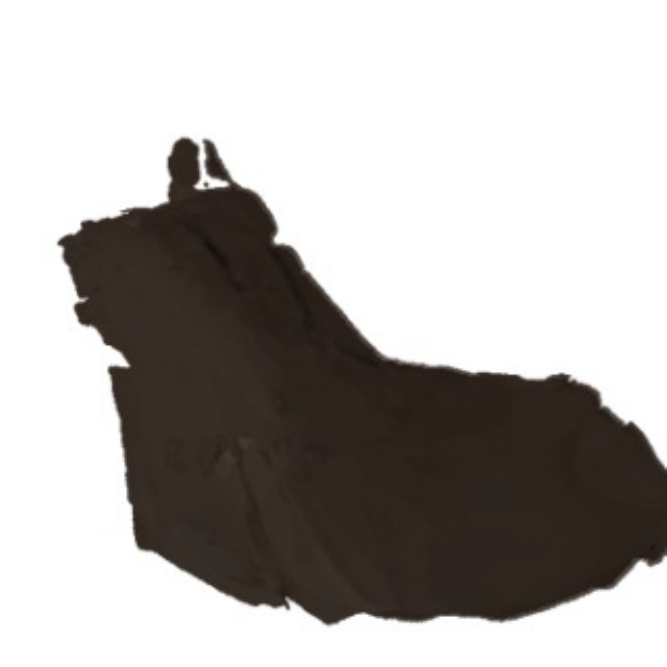} & \includegraphics[width=\figcw,page=4]{assets/image-packs/heritage/recon_main_small.pdf} & \includegraphics[width=\figcw,page=5]{assets/image-packs/heritage/recon_main_small.pdf} \\
\raisebox{0.5\figcw}{\rotatebox[origin=c]{90}{\tiny\shortstack{17455\\front}}} & \includegraphics[width=\figcw,page=20]{assets/image-packs/heritage/recon_main_small.pdf} & \includegraphics[width=\figcw,page=21]{assets/image-packs/heritage/recon_main_small.pdf} & \includegraphics[width=\figcw,page=24]{assets/image-packs/heritage/recon_main_small.pdf} & \includegraphics[width=\figcw,page=19]{assets/image-packs/heritage/recon_main_small.pdf} & \includegraphics[width=\figcw,page=22]{assets/image-packs/heritage/recon_main_small.pdf} & \includegraphics[width=\figcw,page=23]{assets/image-packs/heritage/recon_main_small.pdf} \\
\raisebox{0.5\figcw}{\rotatebox[origin=c]{90}{\tiny\shortstack{17455\\back}}} & \includegraphics[width=\figcw,page=14]{assets/image-packs/heritage/recon_main_small.pdf} & \includegraphics[width=\figcw,page=15]{assets/image-packs/heritage/recon_main_small.pdf} & \includegraphics[width=\figcw,page=18]{assets/image-packs/heritage/recon_main_small.pdf} & \includegraphics[width=\figcw,page=13]{assets/image-packs/heritage/recon_main_small.pdf} & \includegraphics[width=\figcw,page=16]{assets/image-packs/heritage/recon_main_small.pdf} & \includegraphics[width=\figcw,page=17]{assets/image-packs/heritage/recon_main_small.pdf} \\
\end{tabular}
\caption{\textbf{\comproutes{}: 3D results.} Front and back view, one object per row pair; first columns: input and GT.}
\label{fig:recon-main-small}
\end{figure}
\begin{figure}[t]
\centering
\setlength{\tabcolsep}{0.5pt}
\renewcommand{\arraystretch}{0.4}
\setlength{\figcw}{\dimexpr(\linewidth-18pt)/15-1pt\relax}
\begin{tabular}{cccccccccccccccc}
 & \multicolumn{2}{c}{\scriptsize Input / target} & \multicolumn{2}{c}{\scriptsize \ours{}} & \multicolumn{6}{c}{\scriptsize Other video generators} & \multicolumn{2}{c}{\scriptsize Image $\rightarrow$ 3D} & \multicolumn{3}{c}{\scriptsize 3D completion} \\[-1pt]
\cmidrule(lr){2-3}\cmidrule(lr){4-5}\cmidrule(lr){6-11}\cmidrule(lr){12-13}\cmidrule(lr){14-16}
 & \parbox[b]{\figcw}{\centering\tiny Damaged\\input} & \parbox[b]{\figcw}{\centering\tiny GT\\complete} & \parbox[b]{\figcw}{\centering\tiny \liftname{} (Poisson)} & \parbox[b]{\figcw}{\centering\tiny \liftname{} (2DGS)} & \parbox[b]{\figcw}{\centering\tiny \cogvideoheader{2B}\\+ \liftname{}} & \parbox[b]{\figcw}{\centering\tiny \cogvideoheader{2B}\\NeuS2} & \parbox[b]{\figcw}{\centering\tiny \cogvideoheader{5B}\\+ \liftname{}} & \parbox[b]{\figcw}{\centering\tiny \cogvideoheader{5B}\\NeuS2} & \parbox[b]{\figcw}{\centering\tiny MiniMax-H3 (depth)\\+ \liftname{}} & \parbox[b]{\figcw}{\centering\tiny MiniMax-H3 (depth)\\NeuS2} & \parbox[b]{\figcw}{\centering\tiny TRELLIS\\front} & \parbox[b]{\figcw}{\centering\tiny TRELLIS\\back} & \parbox[b]{\figcw}{\centering\tiny UniCo} & \parbox[b]{\figcw}{\centering\tiny SDFusion\\+ region} & \parbox[b]{\figcw}{\centering\tiny LaS-Comp\\image} \\[1pt]
\raisebox{0.540625\figcw}{\rotatebox[origin=c]{90}{\tiny\shortstack{17403-1\\front}}} & \includegraphics[width=\figcw,page=20]{assets/image-packs/heritage/recon_zones.pdf} & \includegraphics[width=\figcw,page=21]{assets/image-packs/heritage/recon_zones.pdf} & \includegraphics[width=\figcw,page=30]{assets/image-packs/heritage/recon_zones.pdf} & \includegraphics[width=\figcw,page=29]{assets/image-packs/heritage/recon_zones.pdf} & \includegraphics[width=\figcw,page=17]{assets/image-packs/heritage/recon_zones.pdf} & \includegraphics[width=\figcw,page=16]{assets/image-packs/heritage/recon_zones.pdf} & \includegraphics[width=\figcw,page=19]{assets/image-packs/heritage/recon_zones.pdf} & \includegraphics[width=\figcw,page=18]{assets/image-packs/heritage/recon_zones.pdf} & \includegraphics[width=\figcw,page=24]{assets/image-packs/heritage/recon_zones.pdf} & \includegraphics[width=\figcw,page=23]{assets/image-packs/heritage/recon_zones.pdf} & \includegraphics[width=\figcw,page=27]{assets/image-packs/heritage/recon_zones.pdf} & \includegraphics[width=\figcw,page=26]{assets/image-packs/heritage/recon_zones.pdf} & \includegraphics[width=\figcw,page=28]{assets/image-packs/heritage/recon_zones.pdf} & \includegraphics[width=\figcw,page=25]{assets/image-packs/heritage/recon_zones.pdf} & \includegraphics[width=\figcw,page=22]{assets/image-packs/heritage/recon_zones.pdf} \\
\raisebox{0.540625\figcw}{\rotatebox[origin=c]{90}{\tiny\shortstack{17455\\back}}} & \includegraphics[width=\figcw,page=50]{assets/image-packs/heritage/recon_zones.pdf} & \includegraphics[width=\figcw,page=51]{assets/image-packs/heritage/recon_zones.pdf} & \includegraphics[width=\figcw,page=60]{assets/image-packs/heritage/recon_zones.pdf} & \includegraphics[width=\figcw,page=59]{assets/image-packs/heritage/recon_zones.pdf} & \includegraphics[width=\figcw,page=47]{assets/image-packs/heritage/recon_zones.pdf} & \includegraphics[width=\figcw,page=46]{assets/image-packs/heritage/recon_zones.pdf} & \includegraphics[width=\figcw,page=49]{assets/image-packs/heritage/recon_zones.pdf} & \includegraphics[width=\figcw,page=48]{assets/image-packs/heritage/recon_zones.pdf} & \includegraphics[width=\figcw,page=54]{assets/image-packs/heritage/recon_zones.pdf} & \includegraphics[width=\figcw,page=53]{assets/image-packs/heritage/recon_zones.pdf} & \includegraphics[width=\figcw,page=57]{assets/image-packs/heritage/recon_zones.pdf} & \includegraphics[width=\figcw,page=56]{assets/image-packs/heritage/recon_zones.pdf} & \includegraphics[width=\figcw,page=58]{assets/image-packs/heritage/recon_zones.pdf} & \includegraphics[width=\figcw,page=55]{assets/image-packs/heritage/recon_zones.pdf} & \includegraphics[width=\figcw,page=52]{assets/image-packs/heritage/recon_zones.pdf} \\
\raisebox{0.540625\figcw}{\rotatebox[origin=c]{90}{\tiny\shortstack{17422\\front}}} & \includegraphics[width=\figcw,page=35]{assets/image-packs/heritage/recon_zones.pdf} & \includegraphics[width=\figcw,page=36]{assets/image-packs/heritage/recon_zones.pdf} & \includegraphics[width=\figcw,page=45]{assets/image-packs/heritage/recon_zones.pdf} & \includegraphics[width=\figcw,page=44]{assets/image-packs/heritage/recon_zones.pdf} & \includegraphics[width=\figcw,page=32]{assets/image-packs/heritage/recon_zones.pdf} & \includegraphics[width=\figcw,page=31]{assets/image-packs/heritage/recon_zones.pdf} & \includegraphics[width=\figcw,page=34]{assets/image-packs/heritage/recon_zones.pdf} & \includegraphics[width=\figcw,page=33]{assets/image-packs/heritage/recon_zones.pdf} & \includegraphics[width=\figcw,page=39]{assets/image-packs/heritage/recon_zones.pdf} & \includegraphics[width=\figcw,page=38]{assets/image-packs/heritage/recon_zones.pdf} & \includegraphics[width=\figcw,page=42]{assets/image-packs/heritage/recon_zones.pdf} & \includegraphics[width=\figcw,page=41]{assets/image-packs/heritage/recon_zones.pdf} & \includegraphics[width=\figcw,page=43]{assets/image-packs/heritage/recon_zones.pdf} & \includegraphics[width=\figcw,page=40]{assets/image-packs/heritage/recon_zones.pdf} & \includegraphics[width=\figcw,page=37]{assets/image-packs/heritage/recon_zones.pdf} \\
\raisebox{0.540625\figcw}{\rotatebox[origin=c]{90}{\tiny\shortstack{17400\\back}}} & \includegraphics[width=\figcw,page=5]{assets/image-packs/heritage/recon_zones.pdf} & \includegraphics[width=\figcw,page=6]{assets/image-packs/heritage/recon_zones.pdf} & \includegraphics[width=\figcw,page=15]{assets/image-packs/heritage/recon_zones.pdf} & \includegraphics[width=\figcw,page=14]{assets/image-packs/heritage/recon_zones.pdf} & \includegraphics[width=\figcw,page=2]{assets/image-packs/heritage/recon_zones.pdf} & \includegraphics[width=\figcw,page=1]{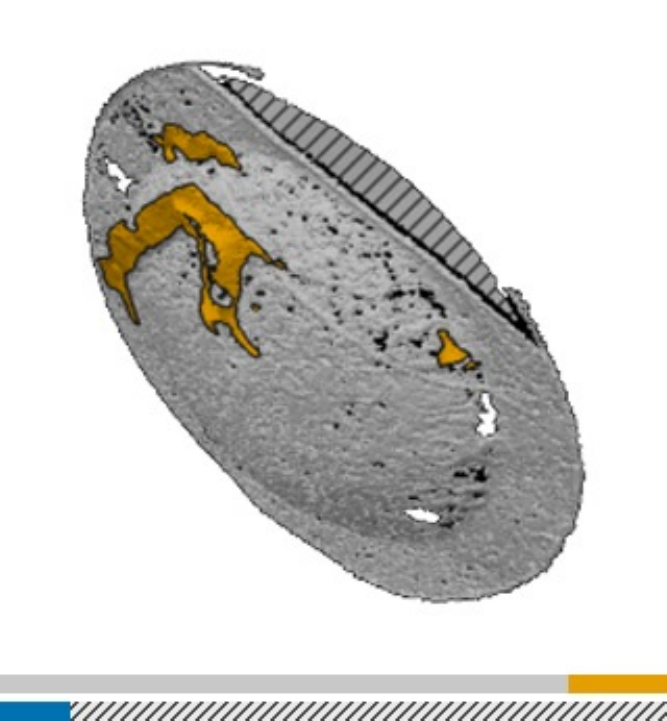} & \includegraphics[width=\figcw,page=4]{assets/image-packs/heritage/recon_zones.pdf} & \includegraphics[width=\figcw,page=3]{assets/image-packs/heritage/recon_zones.pdf} & \includegraphics[width=\figcw,page=9]{assets/image-packs/heritage/recon_zones.pdf} & \includegraphics[width=\figcw,page=8]{assets/image-packs/heritage/recon_zones.pdf} & \includegraphics[width=\figcw,page=12]{assets/image-packs/heritage/recon_zones.pdf} & \includegraphics[width=\figcw,page=11]{assets/image-packs/heritage/recon_zones.pdf} & \includegraphics[width=\figcw,page=13]{assets/image-packs/heritage/recon_zones.pdf} & \includegraphics[width=\figcw,page=10]{assets/image-packs/heritage/recon_zones.pdf} & \includegraphics[width=\figcw,page=7]{assets/image-packs/heritage/recon_zones.pdf} \\
\end{tabular}
\caption{\textbf{\comproutes{}: result surface by region.} Shapes only, one view per object; colours from the GT-defined evaluation regions at 1\% of the diagonal (not available to any method). \textcolor[HTML]{C8C8C8}{\rule{3mm}{1.3ex}}~intact region $\Oint$ kept (copy, R1); \textcolor[HTML]{0072B2}{\rule{3mm}{1.3ex}}~missing region $\Omiss$ filled (fill, R2); \textcolor[HTML]{E69F00}{\rule{3mm}{1.3ex}}~invented surface $\Oinv$, off the true shape (R3); \hatchswatch~missing region $\Omiss$ left open. Bars: share of the method surface in each colour, and share of $\Omiss$ filled (solid) or left open (hatched).}
\label{fig:recon-zones}
\end{figure}

\noindent{\bf Setup.}
\label{sec:main_baselines}
For \emph{2D image editing $\rightarrow$ image-to-3D}, Qwen-Image-Edit~\cite{qwen_image_edit} repairs a front or back frame, which TRELLIS~\cite{xiang2024structured} converts into a textured mesh.
For \emph{3D-native completion}, we use UniCo~\cite{unico} $\rightarrow$ PrimFit~\cite{primfit}, SDFusion~\cite{cheng2023sdfusion} with the dataset damage mask, and LaS-Comp~\cite{lascomp} conditioned on text or a frame.
For \emph{video generation $\rightarrow$ 3D}, CogVideoX-2B/5B (canny)~\cite{yang2024cogvideox} and MiniMax-H3 (depth)~\cite{minimax_h3,videox_fun} restore the same $\Vd$ zero-shot, conditioned on its canny edges or depth (tags omitted below).
Their videos are lifted by \liftname{} (Poisson) and NeuS2.
Two references bound the results: \dmgref{} lifts $\Vd$ without restoration, while \gtref{} lifts $\Vgt$ to isolate lifting loss.
See Sec.~\ref{sec:suppl_baselines} for all configurations.

\noindent{\bf Results.}
\label{sec:main_results}
Tab.~\ref{tab:main} and Figs.~\ref{fig:recon-main-small} and~\ref{fig:recon-zones} compare 3D results (all methods: Fig.~\ref{fig:recon-main}); Tab.~\ref{tab:video} and Fig.~\ref{fig:video-main} compare generated videos.
{\bf Image-to-3D replaces the artifact (Q1).}
Inferring unseen geometry and proportions from one repaired view, Qwen-Edit $\rightarrow$ TRELLIS preserves less than half of $\Oint$ and replaces its texture (R1), achieves no more Fill than the \dmgref{} (R2), and adds mostly invented surface (R3; orange in Fig.~\ref{fig:recon-zones}).
{\bf 3D-native completion trades preservation for completion (Q1).}
UniCo $\rightarrow$ PrimFit and the coarse SDFusion grid lose fine relief, thin walls and most of $\Oint$.
LaS-Comp has the highest strict Fill, best seam and, when conditioned on a frame, highest invented-material precision (R2, R3).
However, it rebuilds intact regions (lower Copy than \oursplain{}, R1) and restores no texture.
{\bf Video restoration with \liftname{} balances R1--R3 (Q1).}
Against the \dmgref{}, \oursplain{} more than doubles strict Fill (R2) while keeping most added surface on the true shape (R3), with a small Copy loss from re-synthesizing every pixel (R1).
Our videos fill most of the missing silhouette with low overfill and warp error.
CogVideoX-2B/5B redraw the artifact (high overfill), MiniMax-H3 barely completes it, and all three are less consistent.
Architecture, training and control also differ, so these are associations rather than controlled effects.
With \liftname{}, CogVideoX still preserves far less of $\Oint$ and invents more surface, while MiniMax-H3 completes about as little as the \dmgref{}.
On our video, NeuS2 achieves similar strict Fill but preserves less of $\Oint$, invents more surface and has lower fill survival.
The generator and lifting must therefore match.
{\bf Restoration pays off where material is lost (Q1).}\label{sec:damage_type_analysis}
On \emph{structural} and \emph{compositional} damage (Tab.~\ref{tab:damage_states}), \oursplain{} more than doubles strict Fill over the \dmgref{} and improves re-rendered texture in damaged regions.
For \emph{surface} and \emph{texture} damage, no shape is missing, and the generator's slight color shift outweighs the mild degradation.
Texture-only repair is therefore not yet achieved (Sec.~\ref{sec:limitations}).

\subsection{\complift{}}
\label{sec:video_to_3d_loss}
\begin{table}[t]
\centering
\footnotesize
\setlength{\tabcolsep}{3.5pt}
\caption{\textbf{\complift{}: 3D results.} }
\label{tab:recon_baselines}
\resizebox{\linewidth}{!}{%
\begin{tabular}{lccccccccc}
\toprule
 Method & \multicolumn{5}{c}{B. 3D vs.\ GT mesh} & \multicolumn{4}{c}{C. Re-render of the 3D result} \\
\cmidrule(lr){2-6}\cmidrule(lr){7-10}
 & \multicolumn{1}{c}{\textit{copy}} & \multicolumn{2}{c}{\textit{fill}} & \multicolumn{1}{c}{\textit{invented}} & \multicolumn{1}{c}{\textit{seam}} & \multicolumn{1}{c}{\textit{copy}} & \multicolumn{2}{c}{\textit{fill fidelity}} & \multicolumn{1}{c}{\textit{2D$\rightarrow$3D}} \\
\cmidrule(lr){2-2}\cmidrule(lr){3-4}\cmidrule(lr){5-5}\cmidrule(lr){6-6}\cmidrule(lr){7-7}\cmidrule(lr){8-9}\cmidrule(lr){10-10}
 & F@1\%$_\text{int}$\,$\uparrow$ & R@1\%\,$\uparrow$ & R@5\%\,$\uparrow$ & P@1\%\,$\uparrow$ & NC$_\text{seam}$\,$\uparrow$ & PSNR$_\text{int}$\,$\uparrow$ & PSNR$_\text{shape}$\,$\uparrow$ & LPIPS$_\text{shape}$\,$\downarrow$ & survival\,$\uparrow$ \\
\midrule
GT video + \liftname{} (Poisson) & 98.56 & 84.43 & 98.59 & 96.00 & 0.908 & 31.84 & 26.71 & 0.144 & -- \\
Damaged video + \liftname{} (Poisson) & 98.53 & 21.81 & 79.84 & 68.46 & 0.655 & 31.73 & 21.64 & 0.187 & -- \\
\midrule
NeuS2 & \rankthird{87.96} & \rankfirst{58.62} & \rankfirst{98.16} & 58.44 & 0.786 & \rankthird{27.38} & \rankfirst{23.27} & \rankthird{0.259} & 9.74 \\
DepthFusion (anchored) & 87.79 & 42.62 & 90.54 & \ranksecond{74.71} & \ranksecond{0.813} & 22.51 & 19.73 & 0.292 & \ranksecond{35.57} \\
MonoSDF-NeuS2 (anchored) & 83.32 & \rankthird{57.70} & \ranksecond{96.07} & 64.73 & 0.740 & 25.55 & 22.54 & 0.293 & \rankthird{31.81} \\
\ours{} (Poisson) & \rankfirst{96.37} & \ranksecond{58.14} & 94.99 & \rankfirst{74.93} & \rankfirst{0.827} & \ranksecond{28.31} & \rankthird{22.90} & \rankfirst{0.221} & \rankfirst{43.27} \\
\ours{} (2DGS) & \ranksecond{96.15} & 57.20 & \rankthird{95.32} & \rankthird{74.67} & \rankthird{0.812} & \rankfirst{28.51} & \ranksecond{22.94} & \ranksecond{0.225} & -21.92 \\
\bottomrule
\end{tabular}}
\end{table}

\noindent{\bf Setup.}
\label{sec:lift_baselines}
All methods lift the same generated video $\Vg$, by fitting a neural surface to the colors or by fusing per-frame depths. NeuS2 fits an SDF to the composite video ($\Vg$ inside the edited region $\Region$, $\Vd$ outside), as SyncDreamer~\cite{liu2024syncdreamer} and Wonder3D~\cite{long2024wonder3d} do for generated views. DepthFusion fuses DA3 depth with COLMAP~\cite{schoenberger2016mvs}, and MonoSDF-NeuS2 supervises NeuS2 with it, as in MonoSDF~\cite{yu2022monosdf}. For a fair comparison, we apply the same scale alignment and scan depth to both depth-based methods as in \liftname{} (Tab.~\ref{tab:variants}).

\noindent{\bf Results.}
\label{sec:lift_results}
Tab.~\ref{tab:recon_baselines} and Figs.~\ref{fig:recon-ablation} and~\ref{fig:lift-zones} compare the lifting methods. 
{\bf A better video would substantially raise the result, and the lifting still loses some accuracy (Q2).} On $\Vgt$, the same \liftname{} reaches clearly higher Copy, Fill and invented-material precision than on $\Vg$, so a better generated video would raise all three requirements. Even on $\Vgt$, strict Fill stays below full recovery, so the lifting also contributes error. 
{\bf Scale alignment alone trades R1 against R2 (Q2).} The scan depth enters each frame, but the generated frames still disagree with each other. MonoSDF-NeuS2 fits one surface through them, so it completes much of $\Omiss$ (R2) but keeps the least of $\Oint$ (R1). DepthFusion rejects what they disagree on, so it keeps more of $\Oint$ but completes the least. These opposite trade-offs also reflect their different surface representations. 
{\bf \liftname{} meets R1--R3 together (Q2).} \liftname{} adds the non-rigid depth alignment, which makes the frames agree with each other and with the scan depth on the preserved pixels, and the post-merge takes the intact surface from $\Md$. It therefore has the highest Copy of all lifting methods, a strict Fill on par with the best, the best seam and intact re-render, and, tied with DepthFusion, the highest invented-material precision. NeuS2 has the most invented surface.

\subsection{Ablation of \texorpdfstring{\oursplain{}}{ArchaeoRestore}}
\label{sec:ablation_integration}
\noindent{\bf Setup.} We change one factor at a time and compare each variant with the full method (Sec.~\ref{sec:suppl_ablation}).

\noindent{\bf Results.} Tab.~\ref{tab:ablation} and Figs.~\ref{fig:prompt-videos} and~\ref{fig:ablation-zones} report the variants. {\bf The text description sets how much is restored (Q3).}\label{sec:text_guidance} With the generic prompt \emph{``A restored artifact.''} instead of $\cprompt$, the generator fills less of the missing silhouette with similarly low overfill, and \liftname{} completes less of $\Omiss$ while keeping $\Oint$ equally well. The description therefore controls how much is restored (R4), at a small cost in intact PSNR, because more pixels change. Whether it also controls what is restored, \eg which of two plausible completions, is not tested here (Sec.~\ref{sec:limitations}). {\bf Aligned depths protect R1 and R3, whatever the surface (Q2).} Without the scale or the non-rigid alignment, the depths of neighboring frames disagree (Sec.~\ref{sec:ealift}), so the result keeps less of $\Oint$ (R1), invents more surface (R3) and has a rougher seam, while Fill barely changes. On the same aligned depths, Poisson and 2DGS give nearly the same geometry, whereas NeuS2, which also re-fits the generated colors, keeps less of $\Oint$ and invents more. The alignment, not the surface representation, therefore drives R1 and R3. {\bf The post-merge secures R1 without costing R2 (Q2).} Without the post-merge, the lifted surface itself must reproduce $\Oint$, so Copy, seam and intact re-render drop while Fill is unchanged. The fusion post-merge keeps even more of the scan but completes less and leaves a visible step at the seam, which the closed post-merge avoids.
\section{Conclusion}
\label{sec:conclusion}

We presented \oursplain{}, which restores a damaged 3D artifact as a video along a known camera trajectory and lifts the video back onto the scan with \liftname{}. Because \liftname{} preserves the intact surface and adds fill only where the input mesh is incomplete, completion no longer competes with preserving the evidence. Evaluated region by region, \oursplain{} keeps the intact surface, completes most of the missing shape, and adds little invented surface, whereas image-to-3D replaces the artifact and 3D-native completion rebuilds part of its intact surface. The main limitation of our work lies in the synthetic setup, which captures only a small part of real-world heritage damage, and we hope this work inspires further efforts in data acquisition. Analyzing more specialized degradations (\eg, underwater erosion) would also be an interesting follow-up.
\FloatBarrier
\newpage

\bibliographystyle{paper-content/ieeenat_fullname}
\bibliography{paper-content/main}

\clearpage
\section*{Supplementary Material}
\raggedbottom

\FloatBarrier
\section{Dataset Creation Details}
\label{sec:suppl_dataset}
This section follows the structure of Sec.~\ref{sec:dataset}.

\subsection{3D Cultural-Heritage Object Collection}
\label{sec:suppl_collection}
\noindent{\bf Tiers.}
The $319$ scans are organized into two tiers based on licensing and release permissions: an open-access subset ($171$ scans) and an authorized non-public subset ($148$ scans).

\medskip
\noindent{\bf Open-access subset.}
We curate intact 3D scans from open digital heritage repositories, preserving their documented provenance, licenses, and attributions:
(i) $83$ Pre-Columbian gold and gold--copper alloy artifacts from the \emph{Quimbaya Treasure} collection at the Museum of America (Madrid), digitized by Global Digital Heritage (covering vessels, helmets, crown, urns, pendants, ear ornaments, nose rings, pins, rattles, and whistle)~\cite{gdh_quimbaya};%
(ii) $60$ medieval coin scans from the Bahrfeldt-19-a collection published via Fraunhofer Fordatis and cataloged in KENOM~\cite{dunker2024medieval, tauschensky2023fordatis};
(iii) $12$ artifacts from the Cleveland Museum of Art (CMA)~\cite{cma_openaccess}; and
(iv) a multi-institutional batch of $16$ artifacts curated from museum repositories on Sketchfab, including the Natural History Museum Vienna ($4$ bronze fittings)~\cite{nhmw_3d}, the Korea Heritage Service($3$ ornaments)~\cite{khs_3d}, the Osaka Museum of History ($2$ mirrors)~\cite{osaka_museum_3d}, the Fukuoka City Archaeological Center ($1$ mirror)~\cite{fukuoka_archaeology_3d}, Global Digital Heritage / GDH-Afrika ($2$ bronze plaques)~\cite{gdh_quimbaya}, the Princeton University Art Museum ($1$ mirror)~\cite{princeton_art_3d}, Bryn Mawr College ($1$ Han mirror)~\cite{brynmawr_3d}, St.\ Cloud State University Archives ($1$ bronze mirror)~\cite{stcloud_3d}, the Museum of Archaeology at the University of Stavanger ($1$ Viking brooch)~\cite{stavanger_3d}.

\medskip
\noindent{\bf Authorized subset.}
Under research authorization, we collected $148$ non-public scans from our partner museums. We use them strictly for model training and quantitative evaluation. In compliance with institutional data-governance agreements, their raw 3D geometries and renders cannot be publicly released or displayed. All objects shown in our figures come from the open-access subset.

\medskip
\noindent{\bf Data preparation.}
We convert each scan into a self-contained GLB file, baking scene-node transforms and embedding base-color textures; for meshes without UVs, we project planar UVs along their PCA axes. We then weld vertices and fill small holes in the closed meshes, preserving the original scan coordinates.

\subsection{Paired Objects: Mesh Synthesis}
\label{sec:suppl_damage_synthesis}

The four damage settings: three single damage and one compositional damage.

\medskip
\noindent{\bf Single damage.}
We generate the three damage families as detailed below, with each \emph{single-damage} pair affecting $10\text{--}15\%$ of the object. Each pair randomly samples one or more subtypes within its family.

\begin{itemize}
    \item \emph{Texture damage} (\emph{green-cyan patina}, \emph{red-brown patina}, \emph{dark tarnish}) is generated in UV space with 12--20 events per type. For each event, we sample a binary mask from an Ising model on a $96 \times 96$ lattice and keep the largest connected clusters to match the target texel coverage. Inside each mask, texels are blended in linear RGB toward a sampled tint with an opacity in $[0.25, 0.60]$ modulated by a low-frequency multi-sine pattern. We preserve the source luminance to retain relief shading (scaling it by $0.90$ for \emph{dark tarnish}) and add Gaussian noise ($\sigma \in [6, 14]$). %

    \item \emph{Surface damage} (\emph{relief flattening}, \emph{shallow pitting}, \emph{surface roughening}) displaces vertices along their normals within geodesic patches, tapering off toward the boundary with a cosine falloff. We compute a smooth reference surface via 96 steps of graph diffusion: 
    \emph{relief flattening} pushes raised vertices $85\text{--}99\%$ toward the local base height while keeping recessed grooves fixed; \emph{shallow pitting} indents patches by $0.25\text{--}1.25\%$ of the bounding-box diagonal; and \emph{surface roughening} adds a three-octave sinusoidal displacement. %

    \item \emph{Structural damage} (\emph{edge missing}, \emph{perforation}, \emph{crack}) removes material via manifold Boolean subtraction of procedural cutters.
    We assign a uniform fracture-surface color to the cut faces, as a fresh break exposes the core material. \emph{Edge missing} removes an exterior piece along a silhouette arc on thin objects, along sharp ridges with dihedral angle $> 42^\circ$ on volumetric objects, or along a random-view silhouette on smooth objects. \emph{Perforation}punches holes along local normals 
    . \emph{Crack} cuts a narrow band along either a meandering graph path from top to bottom %
or a random plane intersection. %
For the 9 open-surface objects, we use a local cutter that preserves their original openings.

\end{itemize}
\noindent{\bf Compositional damage.}
For the \emph{compositional-damage} pair, we apply texture damage in UV space ($5\text{--}15\%$ per type; $15\text{--}30\%$ total), surface damage on the mesh ($1\text{--}5\%$ per type; $10\text{--}15\%$ total), and structural damage on the worn mesh ($5\text{--}15\%$ per type; $15\text{--}30\%$ total, averaging $21.0\text{--}23.4\%$ on our benchmark). Removed faces carry only the structural label, while surface and texture masks may overlap on the surviving geometry.

\subsection{Paired Videos: Rendering along Camera Trajectories with Text Descriptions}
\label{sec:suppl_rendering}
\noindent{\bf Camera trajectories and rendering.} $\Md$ is normalized as in Sec.~\ref{sec:formulation} and the same transform is applied to $\Mgt$, so the pair shares one frame and the same camera trajectories. The $15$ trajectories from the three farthest radii, which keep most or all of the object in view, form the dataset (Sec.~\ref{sec:dataset}). The $10$ trajectories from the two closest radii show only local patches; they serve as training-time augmentation for Stage~1 (Fig.~\ref{fig:data_pipeline}c), so that the model sees fine relief and texture at a larger scale.

We place a pinhole camera ($50^\circ$ vertical FoV, OpenCV convention) looking at the origin along a closed planar trajectory, and render a 120-frame sequence at $1024 \times 768$ using PyTorch3D with Lambertian shading over a black background. The cameras $\Cam$ of the $49$ sampled frames are cached and reused across all subsequent steps. We compute five camera radii from target spans $s \in \{0.28, 0.34, 0.50, 1.10, 1.35\}$ via $r = s / (2\tan 25^\circ)$, and place the five orbit plane normals on the upper hemisphere using a Fibonacci spiral.

\medskip
\noindent{\bf Video-model frames.} From each 120-frame sequence, we uniformly sample $N = 49$ frames, resize them to $640 \times 480$, and letterbox them to $832 \times 480$ with black padding. Both $\Vd$ and $\Vgt$ undergo identical transforms to preserve pixel alignment, resulting in camera intrinsics $f_x = f_y = 514.68$ and $(c_x, c_y) = (416, 240)$.

\medskip
\noindent{\bf Text descriptions.} An archaeological expert wrote a $98\text{--}121$-word description $\cprompt$ for each object, following the structure of object descriptions in~\cite{li2023comprehensive,ma2025corrosion}. Each prompt follows a seven-part structure: object type and shape; dominant color and sheen; instructions to infer missing parts and proportions; repair cracks, pitting, and corrosion; motif reconstruction from intact details; retention of original openings; and preservation constraints (unchanged proportions). The prompt for each object is written based on the object itself, with different granularity versions.

\medskip
\noindent{\bf Splits.}
Of the $319$ scans, we split them by object into $296 / 15 / 8$ objects for training, validation, and testing, and we run the main evaluation in Sec.~\ref{sec:exp_eval_setup} on samples from the validation split.
Stage~1 parameters are optimized on the training split, while the validation split is used for checkpoint selection and the main evaluation in Sec.~\ref{sec:exp_eval_setup}.
The test split is held out solely for final evaluation.

\medskip
\noindent{\bf Evaluation set.}
\label{sec:suppl_eval_set}
The $120$ evaluation samples of Sec.~\ref{sec:exp_setup} come from $15$ objects of validation split. Each object contributes its $4$ damage pairs, one per damage family (\emph{texture}, \emph{surface}, \emph{structural}, \emph{compositional}), each rendered along $2$ camera trajectories at mid and far distance ($15 \times 4 \times 2 = 120$; $30$ samples per damage family). The held-out test split ($8$ objects, Sec.~\ref{sec:held_out}) checks unseen objects. The other $296$ scans are used only for training. 

\FloatBarrier 
\section{\texorpdfstring{\oursplain{}}{ArchaeoRestore} Methodology Details}
\label{sec:suppl_method}
This section follows Sec.~\ref{sec:pipeline} and gives the parts of the method left out there; numerical settings are in Sec.~\ref{sec:suppl_impl_ours}. Tab.~\ref{tab:notation} lists the notation.

\begin{table}[t]   %
\centering
\footnotesize
\caption{\textbf{Notation.} Symbols used in the paper and the supplementary material.}
\label{tab:notation}
\begin{tabular}{@{}l>{\raggedright\arraybackslash}p{0.65\linewidth}@{}}
\toprule
Symbol & Meaning \\
\midrule
$\Mgt$, $\Md$, $\Mhat$ & complete reference mesh, damaged mesh (input), restored mesh (output) \\
$i \in \{1, \dots, N\}$, $N$ & frame index along the camera trajectory, number of frames ($N = 49$, sampled from the $120$ rendered frames) \\
$u$ & pixel position in a frame, $u \in \{1, \dots, 832\} \times \{1, \dots, 480\}$ (each $640 \times 480$ render letterboxed to $832 \times 480$) \\
$\Oint$, $\Odmg$ & intact and damaged regions on the surface of $\Mgt$ \\
$\Omiss$, $\Oseam$, $\Oinv$ & missing region ($\subset \Odmg$), seam band, invented surface of $\Mhat$; metric subscripts int, dmg, seam follow the regions \\
$\cprompt$ & text description (detailed or generic prompt) \\
$\Cam = (K, \{T_i\}_{i=1}^{N})$ & camera trajectory: shared intrinsics $K$, pose $T_i$ of frame $i$ \\
$\mathcal{R}$ & mesh renderer \\
$\Vd$, $\Vgt$ & videos rendered from $\Md$ and $\Mgt$ along the camera trajectory \\
$G_\theta$, $\Vg$ & Stage 1 video generator and its generated video \\
$\Phi$ & Stage 2: \liftname{} \\
$\Region_i$ & edited region of frame $i$ (a set of pixels $u$), estimated from $\Vd$ and $\Vg$ \\
$\Vg^{i}$, $\Vd^{i}$ & $i$-th frame of $\Vg$ and $\Vd$ \\
$\mathrm{align}$, $|\cdot|_k$, $\triangle$, $\odot$ & per-frame color alignment, absolute difference in color channel $k$, symmetric difference, per-pixel product \\
$H$ & composite video: $\Vg$ inside $\Region_i$, $\Vd$ outside, blended at the border (Eq.~\ref{eq:composite}) \\
$\Dmono{i}$, $\Zd{i}$ & DA3 depth of frame $i$ (unknown scale and offset), scan depth: depth of $\Md$ seen from camera $i$ \\
$\mathcal{V}_i$, $\alpha_i$, $\beta_i$, $D_i$ & pixels with both depths, per-frame scale and offset, depth in the scale of $\Md$ (Eq.~\eqref{eq:scale_fit}) \\
$s_i$, $o_i$, $\Dal{i}$ & per-pixel scale and offset maps, aligned depth $\Dal{i} = s_i \odot D_i + o_i$ \\
$\mathcal{B}$, $\tau$, $M_{\text{fg}}$ & Gaussian blur, color-difference threshold, foreground mask (Eq.~\eqref{eq:restoration_region}) \\
$E_{\text{nbr}}$, $E_{\text{scan}}$, $E_{\text{smooth}}$, $E_{\text{prior}}$ & alignment energies: neighbor agreement, scan depth, smoothness, prior (Eq.~\eqref{eq:nonrigid_loss}) \\
$\lambda_{\text{scan}}$, $\lambda_s$, $\lambda_p$ & weights of the alignment energies \\
$x$, $\epsilon$, $t$, $\sigma$, $v_\theta$ & VAE latent of $\Vgt$, Gaussian noise, training time, noise level, velocity network (Eq.~\eqref{eq:flow_matching}) \\
$\mathcal{L}_{\text{FM}}$, $x_\sigma$ & flow-matching loss of Stage 1, noised latent (Eq.~\eqref{eq:flow_matching}) \\
$\Pres_i$, $\delta$ & preserved pixels of frame $i$ (Eq.~\eqref{eq:unchanged}), distance threshold ($1\%$ of the diagonal) \\
$S$, $A$ & lifted surface, fill surface: estimate of the surface to add, selected without GT ($A \subset S$, Eq.~\eqref{eq:added_surface}) \\
$f$, $d(f, \Md)$, $\partial \Md$ & face of $S$, unsigned distance from its centroid to $\Md$, open boundary of $\Md$ (Eq.~\eqref{eq:added_surface}) \\
$\mathcal{L}_{\text{2DGS}}$, $\lambda_D$, $\lambda_n$, $\lambda_{\text{dist}}$, $\lambda_m$ & loss of \liftname{} (2DGS) and its weights: depth, normal, distortion, mask (Eq.~\eqref{eq:2dgs}) \\
\bottomrule
\end{tabular}
\end{table}

\subsection{\stageonetitle{}}
\label{sec:suppl_method_stage1}
\noindent{\bf ControlNet branch.}
We initialize this branch from a tile ControlNet prior. 3D convolutions downsample the RGB control video $\Vd$ to the latent grid, where it is concatenated channel-wise with the noisy latent and fed into transformer blocks conditioned on the same timestep and text embeddings as the backbone. We then pass each block's output through a zero-initialized linear projection and add it to the corresponding backbone hidden state, so training starts from the unmodified backbone.

\medskip
\noindent{\bf Training and sampling.}
We encode $\Vgt$ with the video VAE into the latent $x$ of Eq.~\eqref{eq:flow_matching}, while $\Vd$ enters the ControlNet in pixel space. Both videos undergo identical sampling, resizing, and letterboxing to stay pixel-aligned. During training, to support classifier-free guidance, we drop the prompt $\cprompt$ with probability $0.05$. At inference, we sample $\Vg$ using the UniPC scheduler~\cite{zhao2023unipc}. All steps in Stage~2 are training-free and optimized per video from scratch.

\subsection{\stagetwotitle{}}
\label{sec:suppl_method_stage2}
\noindent{\bf Scale alignment.}
DA3 predicts a depth map $\Dmono{i}$ for each of the 49 frames of $\Vg$. To solve Eq.~\eqref{eq:scale_fit}, we run iterative least squares over the visible scan pixels $\mathcal{V}_i$, dropping the largest residuals at each iteration. Because restored structures do not match $\Md$, their pixels leave the fit as outliers instead of biasing $\alpha_i$ and $\beta_i$.

\medskip
\noindent{\bf Edited region.}

The edited region $\Region_i$ marks where the generator modifies frame $i$ and is estimated from $\Vd$ and $\Vg$ alone, without requiring a damage mask. We segment the foreground in both videos via intensity thresholding. For foreground pixels in both videos, we fit a per-frame, per-channel affine color map $\mathrm{align}(\Vg) \to \Vd$ using robust least squares, preventing restored areas from biasing the color calibration. We then smooth the residual $|\mathrm{align}(\Vg) - \Vd|$ with a Gaussian blur $\mathcal{B}$, take the maximum across RGB channels, and threshold at $\tau$. Finally, we add pixels that appear in the foreground of only one video to capture silhouette changes. In frame $i$,

\begin{equation}
\begin{aligned}
\Region_i = \big\{ u \;\big|\;& \max_{k \in \{R,G,B\}} \big( \mathcal{B} * |\mathrm{align}(\Vg^{i}) - \Vd^{i}|_k \big)(u) > \tau \big\} \\
& \cup \big( M_{\text{fg}}(\Vg^{i}) \,\triangle\, M_{\text{fg}}(\Vd^{i}) \big),
\end{aligned}
\label{eq:restoration_region}
\end{equation}
where $\Vg^{i}$ and $\Vd^{i}$ are the $i$-th frames, $|\cdot|_k$ is the absolute difference in color channel $k$, $M_{\text{fg}}$ is the foreground mask of a frame and $\triangle$ is the symmetric difference. $\Region_i$ thus contains both shape changes and color-only changes such as removed patina.

\medskip
\noindent{\bf Preserved pixels.}
The preserved pixel set $\Pres_i$ (Eq.~\eqref{eq:unchanged}) defines where the aligned depth is anchored to the scan depth: a pixel belongs to $\Pres_i$ if the scan is visible ($\Zd{i}(u) > 0$) and it either lies outside $\Region_i$ or stays within $\delta$ of the scan depth. This tolerance retains pixels inside $\Region_i$ whose color changed without altering their geometry.

\medskip
\noindent{\bf Non-rigid alignment energies.}
The maps $(s_i, o_i)$ of Eq.~\eqref{eq:nonrigid_loss} are coarse grids, bilinearly upsampled to the image, and the frames are optimized jointly in a non-rigid ICP manner. In Eq.~\eqref{eq:nonrigid_loss}, $E_{\text{scan}}$ applies a Huber loss to $\Dal{i} - \Zd{i}$ on $\Pres_i$. $E_{\text{nbr}}$ reprojects sampled pixels of frame $i$ with $\Dal{i}$ and $\Cam$ into neighboring frames $j$ and applies a Huber loss to the difference between the reprojected depth and $\Dal{j}$, excluding occluded pairs. $E_{\text{smooth}}$ penalizes first-order grid differences of $(s_i, o_i)$, and $E_{\text{prior}}$ pulls them weakly toward $(1, 0)$.

\medskip
\noindent{\bf Poisson surface.}
\liftname{} (Poisson), the default, converts the aligned depths $\{\Dal{i}\}$ directly into oriented 3D points. For each frame $i$, we back-project every second foreground pixel $u$ using $\Dal{i}(u)$ and the camera $T_i$. We compute each point's normal from the depth gradient of $\Dal{i}$ and orient it toward the camera. We aggregate points across all frames for screened Poisson reconstruction~\cite{kazhdan2013screened} to fit a watertight surface, and trim vertices with the lowest sample density, where Poisson extrapolates without support. Since the points come from the aligned depths, $S$ inherits their two properties: it lies on $\Md$ where the pixels are preserved and is consistent across neighboring views elsewhere.

\medskip
\noindent{\bf 2DGS surface.}
\liftname{} (2DGS) replaces the direct point fusion with an optimized scene of oriented planar Gaussian disks. Because the disks are also fitted to the RGB frames, they can absorb residual inconsistencies between the aligned depths. The loss is
\begin{equation}
\mathcal{L}_{\text{2DGS}} = \mathcal{L}_{\text{rgb}} + \lambda_D \mathcal{L}_{\text{depth}} + \lambda_n \mathcal{L}_{\text{normal}} + \lambda_{\text{dist}} \mathcal{L}_{\text{dist}} + \lambda_m \mathcal{L}_{\text{mask}}.
\label{eq:2dgs}
\end{equation}
In Eq.~\eqref{eq:2dgs}, $\mathcal{L}_{\text{rgb}}$ combines L1 and SSIM, $\mathcal{L}_{\text{depth}}$ is the foreground L1 difference between the rendered median depth and $\Dal{i}$. $\mathcal{L}_{\text{normal}}$ enforces consistency between rendered normals and depth gradients, $\mathcal{L}_{\text{dist}}$ is the depth-distortion regularizer, and $\mathcal{L}_{\text{mask}}$ is the opacity loss against the foreground mask. The median depths rendered at the 49 cameras are integrated into a TSDF volume and extracted by Marching Cubes. In both variants, a visual-hull filter then removes faces that project outside the foreground masks, and the largest connected component is kept as $S$.

\medskip
\noindent{\bf Post-merge.}
The post-merge is the last step of our Stage~2. The fill surface of Eq.~\eqref{eq:post_merge} is
\begin{equation}
\begin{aligned}
A = \big\{ f \in S \;\big|\;& \big( d(f, \Md) > \delta \,\wedge\, f \in \Region \big) \\
& \vee\, f \in \partial \Md \big\},
\end{aligned}
\label{eq:added_surface}
\end{equation}
where $f$ is a face of the lifted surface $S$. The first condition selects surface that the restored video adds beyond the scan: $d(f, \Md)$, the unsigned distance from the centroid of $f$ to $\Md$, exceeds the same threshold $\delta$ as in Eq.~\eqref{eq:unchanged}, and $f \in \Region$ means that $f$ projects into the edited region $\Region_i$ in at least half of the frames $i$ that see it. The second condition, $f \in \partial \Md$, adds the faces of $S$ at the open boundaries $\partial \Md$ of the scan (cracks, broken rims), where $\Md$ has no surface to keep. 

To build $\Mhat$, oriented points are sampled on $\Md$ and on $A$; the samples of $\Md$ are dropped only where the fill surface $A$ covers them; 
every other sample of $\Md$ is kept. Screened Poisson reconstruction joins the points into one closed mesh. Screened Poisson interpolates the samples of $\Md$, so $\Mhat$ keeps the scan on $\Oint$ up to the reconstruction resolution. The texture is baked from the composite video $H$ (Tab.~\ref{tab:notation}), \ie from $\Vg$ inside the edited region and from $\Vd$ elsewhere, by the common post-processing of Sec.~\ref{sec:suppl_variants}. The damaged-video reference (Tab.~\ref{tab:recon_baselines}) checks this: it passes an unrestored video through the same lifting and post-merge and keeps $98.53\%$ of $\Oint$ within $1\%$ of the diagonal (Copy).

\medskip
\noindent{\bf Assumptions of the post-merge.}
Because $A$ is selected from $\Vd$, $\Vg$ and $\Md$ alone, the post-merge needs no damage mask, but it relies on two assumptions. First, restoration adds material. Material removed by more than $\delta$, such as missing shape or deep relief loss, is therefore restored, because the fill surface lies off $\Md$; shallower changes are kept as scanned. Damage that added material, such as incrustation, is kept, because the scan surface there is retained. Second, texture damage changes color, not shape. It is restored through $H$, while the geometry of $\Md$ is kept.

\section{Experimental Implementation Details}
\label{sec:suppl_impl}
This section presents the implementation of \oursplain{} (mirroring Sec.~\ref{sec:pipeline}), the baselines from the other restoration frameworks (Sec.~\ref{sec:main_comparison}), and the \liftfamily methods (Sec.~\ref{sec:video_to_3d_loss}).

\subsection{\texorpdfstring{\oursplain{}}{ArchaeoRestore} Implementation Details}
\label{sec:suppl_impl_ours}

\subsubsection{\stageonetitle{}}
\label{sec:suppl_impl_stage1}
\noindent{\bf Backbone.}
Wan2.2-TI2V-5B consists of a 48-channel video VAE ($16\times$ spatial and $4\times$ temporal compression, mapping a $49 \times 480 \times 832$ video to a $13 \times 30 \times 52$ latent), a UMT5 text encoder, and 30 transformer blocks (24 attention heads of dimension 128, hidden size 3072).

\medskip
\noindent{\bf ControlNet branch.} We downsample the RGB control video $\Vd$ through three 3D convolution stages ($16\times$ in space, $4\times$ in time via two temporal strides of 2) to match the latent grid, concatenate it with the noisy latent along the channel axis, and patchify with patch size $(1, 2, 2)$. The branch contains 6 transformer blocks (12 heads of dimension 128, hidden size 1536, feed-forward size 8960). We project each block output to 3072 channels via a zero-initialized linear layer and add it to the backbone hidden states after blocks $\{0, 3, 6, 9, 12, 15\}$. The prompt $\cprompt$ is encoded by UMT5 up to 226 tokens.

\medskip
\noindent{\bf Sampling.}
We sample $\Vg$ in 20 steps using the UniPC scheduler (flow shift $5.0$, guidance scale $5.0$, negative prompt \emph{``bad quality, worst quality''}, ControlNet weight $1.0$, seed $42$).

\medskip
\noindent{\bf Training.}
$\Vgt$ is encoded into a $13 \times 30 \times 52$ VAE latent. We use flow shift $5.0$ in Eq.~\eqref{eq:flow_matching} and optimize the ControlNet parameters using AdamW ($\text{lr} = 5 \times 10^{-6}$, $\beta = (0.9, 0.95)$, weight decay $10^{-4}$, 100 warm-up steps, gradient clipping at $1.0$) in \texttt{bfloat16} with DeepSpeed ZeRO-2 across two RTX A6000 GPUs (effective batch size 8) for $5,000$ steps.

\subsubsection{\stagetwotitle{}}
\label{sec:suppl_impl_stage2}
\noindent{\bf Edited region.} We segment foreground object pixels for $\Vd$ and $\Vg$. We fit the affine color map by least squares with two refits that discard the $30\%$ largest residuals. We smooth the residual $|\mathrm{align}(\Vg) - \Vd|$ with a Gaussian kernel ($\sigma = 3\text{ px}$), take the maximum across RGB channels Eq.~\eqref{eq:restoration_region}.

\medskip
\noindent{\bf Depth estimation and non-rigid depth alignment.}
We use DA3-GIANT-1.1 on the $640 \times 480$ content area of each frame. Scale alignment runs three least-squares iterations, dropping the $20\%$ largest residuals each time. The scale-and-shift grid has $48 \times 72$ cells. $E_{\text{nbr}}$ samples $20,000$ pixels in frame $i$, reprojects them into frames $j \in \{i \pm 1, \pm 2, \pm 4\}$, and uses a Huber loss with $\delta_H = 0.002$, excluding occluded pairs that differ by more than $2\delta$. The weights are $\lambda_{\text{scan}} = 1$, $\lambda_s = 0.1$, and $\lambda_p = 0.01$.

\medskip
\noindent{\bf Surface: Poisson or 2DGS.}
For \liftname{} (Poisson), we back-project every second foreground pixel of $\{\Dal{i}\}$, run screened Poisson at octree depth 9, and trim the $10\%$ lowest-density vertices. For \liftname{} (2DGS), we initialize Gaussians from every fourth foreground pixel and optimize for $30,000$ steps. In Eq.~\eqref{eq:2dgs}, $\mathcal{L}_{\text{rgb}}$ weights SSIM by $0.2$, $\lambda_D = 1$, $\lambda_n = 0.05$ (enabled after $7,000$ steps), $\lambda_{\text{dist}} = 1000$ (after $3,000$ steps), and $\lambda_m = 0.1$. The TSDF volume has voxel size $0.002$ and truncation $4$ voxels. The visual-hull filter projects each face centroid into all views and removes faces that fall outside the $4\text{ px}$-dilated foreground mask in more than 2 views or inside the content area in fewer than 5 views.

\medskip
\noindent{\bf Post-merge.}
We test visibility for the fill-surface selection by ray casting (tolerance $0.002$), and faces of $S$ within $2\delta$ of the midpoint of any open boundary edge of $\Md$ join $A$.

\subsection{Existing Methods across Restoration Frameworks}
\label{sec:suppl_baselines}
\noindent{\bf Reference rows.}
The GT video $\Vgt$ and the damaged video $\Vd$ are each reconstructed by NeuS2~\cite{wang2023neus2} and by \liftname{} (Poisson), giving the reconstruction-only reference and the do-nothing reference.

\medskip
\noindent{\bf Video generation $\rightarrow$ 3D.}
All generators run with their released weights on the same damaged video $\Vd$ and prompt $\cprompt$ as ours and output 49 frames.

\medskip
\noindent{\bf CogVideoX-2B (canny), CogVideoX-5B (canny).}
We use the 2B and 5B CogVideoX~\cite{yang2024cogvideox} ControlNets with canny-edge control computed from $\Vd$. CogVideoX-2B (canny) and CogVideoX-5B (canny) draw the object on a lit backdrop, so we obtain the foreground masks with Grounding DINO~\cite{liu2023grounding} + SAM~\cite{kirillov2023segment} to ensure the baseline obtains the cleanest possible foreground. The generated videos are then lifted to 3D with the same lifting methods as ours.

\medskip
\noindent{\bf MiniMax-H3 (depth).}
MiniMax-H3 (depth) runs MiniMax-H3~\cite{minimax_h3} with the Fun ControlNet-Union~\cite{videox_fun} under depth control, where the depth is estimated on $\Vd$ by Depth Anything 3 Mono-Large~\cite{da3}. We use 20 steps and seed 42. We evaluate the generated video (group A) and reconstruct it using EA-Lift (Poisson) and NeuS2.

\medskip
\noindent{\bf 2D image editing $\rightarrow$ image-to-3D.}
Qwen-Image-Edit-2511~\cite{qwen_image_edit} repairs one front and one back frame of $\Vd$ per sample, and TRELLIS~\cite{xiang2024structured} (TRELLIS-image-large) generates a textured mesh from each repaired image. These meshes have no pose and no scale, so each is registered into the frame of $\Md$ by a similarity transform: centering and scaling, a search over the 24 axis-aligned rotations, trimmed similarity ICP, and a color tie-break between near-equal fits. The registration uses only $\Md$, an input of the pipeline, and never $\Mgt$. Without a video, only groups B and C are evaluated.

\medskip
\noindent{\bf 3D-native completion.}
These methods take the damaged mesh $\Md$ and output a mesh without color, so only group B is evaluated.

\medskip
\noindent{\bf UniCo $\rightarrow$ PrimFit.}
UniCo~\cite{unico} segments $\Md$ into primitives, and PrimFit~\cite{primfit} assembles a closed surface from them (SCIP time limit 300\,s). The result is moved into the evaluation frame by the exact similarity transform between the raw damaged mesh and its normalized copy (same vertex order), so neither ICP nor $\Mgt$ is involved.

\medskip
\noindent{\bf SDFusion.} We use the official \texttt{mm2shape} weights of SDFusion~\cite{cheng2023sdfusion} for shape completion on a $64^3$ signed distance field, the native resolution of these weights, with a short object description as text, 50 DDIM steps. Unlike every other baseline, SDFusion \emph{is given the dataset damage mask}, an evaluation-only input; the input SDF is kept outside this region, and the generated SDF is kept inside it. The result is registered into the frame of $\Md$ as for UniCo.

\medskip
\noindent{\bf LaS-Comp.}
LaS-Comp~\cite{lascomp} completes the points of $\Md$ using TRELLIS~\cite{xiang2024structured} priors (seed 1), conditioned on either the sample's text prompt (the same annotation as for our generator) or frame 24 of $\Vd$. Its outputs are produced in the normalized frame, requiring no registration.

\subsection{\liftfamily Methods on Our Restoration Framework}
\label{sec:suppl_variants}
\label{sec:recon_variants}
Lifting a generated video to 3D is not a solved step: $\Vg$ is plausible frame by frame but only approximately multi-view consistent, and outside $\Region$ it should reproduce $\Md$ exactly. We compare four \liftfamily methods on the same generated video and cameras (Tab.~\ref{tab:recon_baselines}, Fig.~\ref{fig:recon-ablation}); Tab.~\ref{tab:variants} lists the evaluated variants.
All of them start from the same generated video $\Vg$ (or its composite $H$), the known cameras of the camera trajectory and foreground masks from the input video, in the frame of $\Md$; the dataset damage masks are never used.

\medskip
\noindent{\bf NeuS2.} To construct the composite input $H$, we compute a blend weight $\alpha \in [0, 1]$ from $\Region$ (Eq.~\eqref{eq:restoration_region}) by a $2\text{ px}$ morphological opening, $5\text{ px}$ dilation, and $4\text{ px}$ feathering, and define
\begin{equation}
H = (1 - \alpha) \odot \Vd + \alpha \odot \mathrm{align}(\Vg),
\label{eq:composite}
\end{equation}
which preserves the original scan render outside $\Region$ and supplies the color-aligned restoration inside it, with a smooth transition at the border. Following SyncDreamer~\cite{liu2024syncdreamer} and Wonder3D~\cite{long2024wonder3d}, we fit a signed distance field to $H$ using NeuS2~\cite{wang2023neus2} (14-level hash grid; color, eikonal $0.01$, and mask $0.1$ losses; 15k steps) and extract the mesh by Marching Cubes on a $512^3$ grid.

\medskip
\noindent{\bf DepthFusion (anchored).} Per-view DA3 depth~\cite{da3} $\Dmono{i}$, filtered for multi-view consistency by COLMAP fusion~\cite{schoenberger2016mvs} and meshed by screened Poisson~\cite{kazhdan2013screened}. The depth is first scale-aligned by three robust least-squares fits of $\Zd{i} \approx a_i p_i + b_i$ on the pixels where $\Md$ is visible, dropping the 20\% largest residuals each time (\ie $\tilde D_i$), and then anchored: $\Zd{i}$ outside $\Region$ and the aligned prediction inside. The depth and normal maps are written into a COLMAP workspace and fused (a point is kept when at least 5 pixels agree within 2\, px reprojection, 1\% depth and $10^\circ$ normal error), and the fused points are meshed by screened Poisson.

\medskip
\noindent{\bf MonoSDF-NeuS2 (anchored).} NeuS2 on $\Vg$ supervised with the anchored DA3 depth, in the spirit of MonoSDF~\cite{yu2022monosdf}: an added depth loss $\lambda(\hat d/W - d^*)^2$ between the normalised rendered depth and the DA3 depth $d^*$ ($\lambda=1$).

\medskip
\noindent{\bf \liftname{} (Poisson / 2DGS)} (ours, Sec.~\ref{sec:ealift}): DA3 depth aligned to $\Md$ and made consistent across frames by the non-rigid depth alignment (Eq.~\eqref{eq:nonrigid_loss}), related to robust consistent video depth~\cite{kopf2021robust} but anchored to the scan. \liftname{} (Poisson) back-projects $\Dal{i}$ to oriented points and runs screened Poisson; \liftname{} (2DGS) fits 2DGS to $\Vg$ with a depth loss to $\Dal{i}$ (Eq.~\eqref{eq:2dgs}) and fuses its rendered median depth by TSDF.

\medskip
\noindent{\bf Post-merge.} The post-merge is part of \oursplain{}. \emph{Closed} (Sec.~\ref{sec:merge_texture}): only the fill surface $A$ is kept and joined to $\Md$ by screened Poisson, which closes the cracks of $\Md$; it is the default post-merge, used by \oursplain{}. \emph{Fusion}: the depths of $\Md$ and $A$ rendered at the 49 cameras are fused by TSDF; it is used as an ablation of \liftname{} (Tab.~\ref{tab:ablation}).

\medskip
\noindent{\bf Common post-processing: clean-up and texture baking.} Every mesh of every method, including \liftname{}, is cut by the visual hull of the input masks, reduced to its largest connected component, and textured from its input video ($H$ after a post-merge), so that the re-render metrics (C) compare all methods alike. All methods are textured from their input video by the same baking procedure

\medskip
\noindent\begin{minipage}{\linewidth}   %
\centering
\small
\begin{adjustbox}{max width=\linewidth}
\begin{tabular}{@{}ll@{}}
\toprule
Method & Variant \\
\midrule
GT video + \liftname{} (reference) & Poisson  \\ %
Damaged video + \liftname{} (reference) & Poisson  \\ %
\midrule
NeuS2 & composited video $H$  \\ %
DepthFusion & anchored  \\ %
MonoSDF-NeuS2 & anchored  \\ %
\liftname{} & Poisson  \\ %
\liftname{} & 2DGS  \\ %
\bottomrule
\end{tabular}
\end{adjustbox}
\captionof{table}{\textbf{Lifting comparison -- Setup of each method.} Every method is evaluated with the setup listed here (Tab.~\ref{tab:recon_baselines}).}
\label{tab:variants}
\end{minipage}

\subsection{Ablation of \texorpdfstring{\oursplain{}}{ArchaeoRestore}}
\label{sec:suppl_ablation}
Each ablation changes one factor of the full method, \liftname{} (Poisson), on the Wan2.2-ControlNet video with the detailed prompt, and keeps everything else the same (Sec.~\ref{sec:ablation_integration}).

\noindent{\bf Stage 1: text prompt.} The $\sim$115-word object-level prompt is replaced by the generic prompt \emph{``A restored artifact.''}. The video is generated by the same model and lifted by the full \liftname{} (Poisson). Whether and how the prompt also controls \emph{what} is restored is discussed in detail in Sec.~\ref{sec:textcontrols}, where we test different types of prompts, including generic descriptions as well as edits that alter the artifact's color, material, structure, or state.

\noindent{\bf Stage 2: w/o scale alignment.} We remove the per-frame fit of Eq.~\eqref{eq:scale_fit}: the depth $\Dmono{i}$ predicted by DA3 enters the scan-anchored non-rigid alignment directly, with pixels outside $\Region_i$ preserved, followed by screened Poisson and the post-merge (closed). $\Dmono{i}$ then keeps its per-frame scale and offset with respect to $\Md$.

\noindent{\bf Stage 2: w/o non-rigid alignment.} We remove the non-rigid depth alignment (Eq.~\eqref{eq:nonrigid_loss}): the per-frame anchored DA3 depth (depth of $\Md$ outside $\Region$, scale-aligned DA3 inside) is meshed by screened Poisson and post-merged (closed).

\noindent{\bf Stage 2: surface.} On the same aligned depths $\Dal{i}$, the screened-Poisson surface is replaced by 2DGS $\rightarrow$ TSDF (= \liftname{} (2DGS)), or by NeuS2 supervised with the aligned depths, each followed by post-merge (closed).

\noindent{\bf Stage 2: post-merge.} The lifted surface $S$ of \liftname{} (Poisson) is evaluated without post-merge (\emph{none}), or its fill surface $A$ is merged with $\Md$ by TSDF fusion of the depths of $\Md$ and $A$ rendered at the 49 cameras, instead of the closed screened-Poisson merge (\emph{fusion}, Sec.~\ref{sec:suppl_variants}).

\FloatBarrier   %
\section{Evaluation Details}
\label{sec:suppl_eval}
Tab.~\ref{tab:metrics} maps each requirement to the region it is measured on and to its metrics in the three groups A (generated video), B (3D vs.\ GT mesh) and C (re-rendered reconstruction); the paragraphs below define the regions and metrics.

\begin{table}[t]   %
\centering
\setcounter{table}{6}
\caption{{\bf Evaluation protocol: requirements, regions and metrics.} Evaluation of R1--R3 on their own regions across 2D generated videos (Group A), 3D meshes vs.\ $\Mgt$ (Group B), and re-rendered textured meshes (Group C), and of R4 (controllability) by varying the text prompt.}
\label{tab:metrics}
\scriptsize
\setlength{\tabcolsep}{2.5pt}
\renewcommand{\arraystretch}{1.0}
\newcolumntype{L}[1]{>{\raggedright\arraybackslash}p{#1}}
\begin{tabular}{@{}L{1.3cm}L{1.1cm}L{1.45cm}L{2.2cm}L{1.55cm}@{}}
\toprule
Requirement & Region & 2D shape \& texture (A) & 3D shape (B) & 3D texture (C) \\
\midrule
{\bf R1} Fidelity & intact $\Oint$ & PSNR$_\text{int}$\,$\uparrow$ & Copy: F@1\%$_\text{int}$\,$\uparrow$, NC$_\text{int}$\,$\uparrow$ & PSNR$_\text{int}$\,$\uparrow$ \\
\noalign{\vskip 1.5pt}\cdashline{1-5}\noalign{\vskip 2pt}
{\bf R2} Joint completion & damaged $\Odmg$, missing $\Omiss$ & filled\,$\uparrow$, PSNR$_\text{dmg}$\,$\uparrow$ & Fill: R@1\% (strict)\,$\uparrow$, R@5\% (lenient)\,$\uparrow$ & PSNR$_\text{dmg}$\,$\uparrow$ PSNR$_\text{shape}$\,$\uparrow$
\,LPIPS$_\text{shape}$\,$\downarrow$  \\
\noalign{\vskip 1.5pt}\cdashline{1-5}\noalign{\vskip 2pt}
{\bf R2} Joint completion (seam) & seam band $\Oseam$ & -- & NC$_\text{seam}$\,$\uparrow$ & -- \\
\noalign{\vskip 1.5pt}\cdashline{1-5}\noalign{\vskip 2pt}
{\bf R3} Minimal intervention & surface over $\Omiss$, off-shape part $\Oinv$ & overfill\,$\downarrow$ & Invented: P@1\%\,$\uparrow$ & -- \\
\midrule
Diagnostic: consistency & $\Oint$ & warp error\,$\downarrow$ & -- & -- \\
\noalign{\vskip 1.5pt}\cdashline{1-5}\noalign{\vskip 2pt}
Diagnostic: 2D $\rightarrow$ 3D & $\Omiss$ & -- & generation error: F@1\%$_\text{seen}$, R@5\%\,$\uparrow$ & fill survival\,$\uparrow$ \\
\bottomrule
\end{tabular}
\end{table}

\noindent{\bf Conventions.}
All quantities are computed in the normalized frame of Sec.~\ref{sec:formulation}. Surfaces are compared through $200\text{k}$ area-uniform samples. We evaluate only GT surface points visible in at least one of the 49 frames (ray casting with $\Mgt$ as occluder).

\medskip
\noindent{\bf 3D regions.}
On the seen surface of $\Mgt$, the \emph{intact region} contains points within $0.2\%$ of $\Md$ and outside all damage masks; the \emph{missing region} contains points farther than $1\%$ from $\Md$, \ie, material removed by the damage; and the \emph{seam band} contains seen points outside the missing region and within $1\%$ of it. The \emph{damaged region} contains the seen points of $\Mgt$ under any damage mask, so the missing region lies inside it.

\medskip
\noindent{\bf 2D regions.}
Per frame, the \emph{2D damaged region} contains object pixels where the damaged and GT renders differ by more than $12/255$ in some channel; the \emph{2D intact region} contains the remaining GT object pixels, where $\Vd$ equals $\Vgt$ by construction. The 2D damaged region is split into shape and color damage according to the dataset damage mask of the GT face seen at each pixel.

\medskip
\noindent{\bf A. Generator video.}
The generated video $\Vg$ is compared with $\Vgt$ over the 49 frames without any reconstruction. \emph{PSNR intact} measures how much the generator corrupts content it only has to copy. \emph{Filled share} is the share of the missing silhouette area (pixels that are objects in $\Vgt$ but background in $\Vd$) that $\Vg$ shows as objects; \emph{overfill} measures object pixels that $\Vg$ adds. \emph{PSNR on the damaged region} measures fill fidelity. The \emph{warp error} projects each pixel on the GT surface (depth from $\Mgt$) into frames $\pm1$ and $\pm2$ and, where it is still visible, takes the mean absolute RGB difference ($0\text{--}255$); it is computed on the 2D intact region only. Lighting keeps the warp error of $\Vgt$ above zero.

\medskip
\noindent{\bf B. 3D vs.\ GT mesh.}
\emph{Copy} is the F-score at $1\%$ on the intact region. \emph{Fill} is the recall on the missing region at $1\%$ (strict) and $5\%$ (lenient); a gap between the two indicates a plausible completion offset by $1\text{--}5\%$ from the original surface. \emph{Precision@1\%} (``invented material'') is the share of the reconstructed surface assigned to the missing region (by its nearest GT point) that lies within $1\%$ of $\Mgt$. \emph{Seam} is the normal consistency on the seam band.

\medskip
\noindent{\bf C. Re-rendered reconstruction.}
The textured reconstruction $\Mhat$ is re-rendered without lighting and compared with $\Vgt$: PSNR on the 2D intact region, and PSNR (strict) and LPIPS (lenient) on the 2D damaged region. 

Fill survival measures how much of the generated video's 2D fill
remains after lifting: $(f_{\text{result}} - f_{\text{ref}})/f_{\text{video}}$, where $f$ denotes the filled share of the missing silhouette on the re-rendered result. The \dmgref{} is lifted by EA-Lift (Poisson) for all methods, so for other liftings the value also reflects how each one closes the silhouette. The measure is unbounded in both directions: it is negative when a result fills less than the reference, and its magnitude grows when the generator fills little (small $f_{\text{video}}$).

\FloatBarrier   %
\section{More Experiment Results}
\label{sec:suppl_results}
We run and evaluate every method in this section across all $120$ samples of the Sec.~\ref{sec:exp_eval_setup} evaluation set.

\subsection{Additional Results: \ablationours{}}
\label{sec:suppl_ablation_results}

Tab.~\ref{tab:ablation} reports the ablation of Sec.~\ref{sec:ablation_integration}. We vary one component at a time and compare each variant against our full method.

{\bf Text description.} Replacing $\cprompt$ with the generic prompt causes the filled share of the missing silhouette to drop by $12.81$ percentage points ($70.81\%$ to $58.00\%$) and strict Fill to fall from $58.14\%$ to $52.43\%$, while Copy remains essentially unchanged. Thus, a detailed object-level prompt is key to driving completion (R2) without compromising intact-surface preservation.

{\bf Aligned depths.} Removing scale alignment or non-rigid alignment degrades Copy by $1.54$ ($96.37\%$ to $94.83\%$) and $2.01$ ($96.37\%$ to $94.36\%$) points and lowers precision on invented material by $2.07$ ($74.93\%$ to $72.86\%$) and $5.02$($74.93\%$ to $69.91\%$) points, respectively; omitting non-rigid alignment also drops the seam score from $0.827$ to $0.760$, while Fill remains comparable. Both alignments are therefore essential for enforcing cross-frame depth consistency to protect R1 and R3.

{\bf Surface representation.} Given the same aligned depths, our pipeline is robust across representations: Poisson and 2DGS perform within $0.3$ points, with Poisson achieving slightly better seam quality at lower complexity. In contrast, NeuS2, which also re-fits the generated colors, loses substantial intact geometry, introduces more spurious geometry, and worsens LPIPS$_\text{shape}$ ($0.262$ \vs $0.221$). This confirms that depth alignment, rather than color re-fitting, governs R1 and R3.

{\bf Post-merge.} Removing post-merge forces the lifted surface to reconstruct the original scan alone, dropping Copy by $2.45$ points and intact re-render quality by $2.98$\,dB PSNR while leaving essentially unchanged. Post-merge thus secures R1 at no cost to R2. Although the fusion variant retains more of the scan (Copy $98.16\%$), it does so at the expense of lower strict completion (R@1\% drops to $52.44\%$) and a pronounced seam step ($0.520$ \vs $0.827$); our closed post-merge avoids both failures.

Overall, each component addresses a distinct requirement, and combining them achieves the best overall balance across intact-surface preservation (R1), completion (R2), and seam and artifact control (R3).

\begin{figure}[!htbp]
\centering
\renewcommand{\thefigure}{10}
\setlength{\tabcolsep}{0.5pt}
\renewcommand{\arraystretch}{0.4}
\setlength{\figcw}{\dimexpr(\linewidth-18pt)/7-1pt\relax}
\begin{tabular}{cccccccc}
 & \multicolumn{1}{c}{\scriptsize Input} & \multicolumn{6}{c}{\scriptsize \ours{}} \\[-1pt]
\cmidrule(lr){2-2}\cmidrule(lr){3-8}
 & \parbox[b]{\figcw}{\centering\tiny Damaged\\input} & \parbox[b]{\figcw}{\centering\tiny detailed prompt} & \parbox[b]{\figcw}{\centering\tiny generic prompt} & \parbox[b]{\figcw}{\centering\tiny broken prompt} & \parbox[b]{\figcw}{\centering\tiny add-handle prompt} & \parbox[b]{\figcw}{\centering\tiny vivid-red prompt} & \parbox[b]{\figcw}{\centering\tiny jade-green prompt} \\[1pt]
\raisebox{2.0\figcw}{\rotatebox[origin=c]{90}{\tiny\shortstack{17403-1}}} & \includegraphics[width=\figcw,page=1]{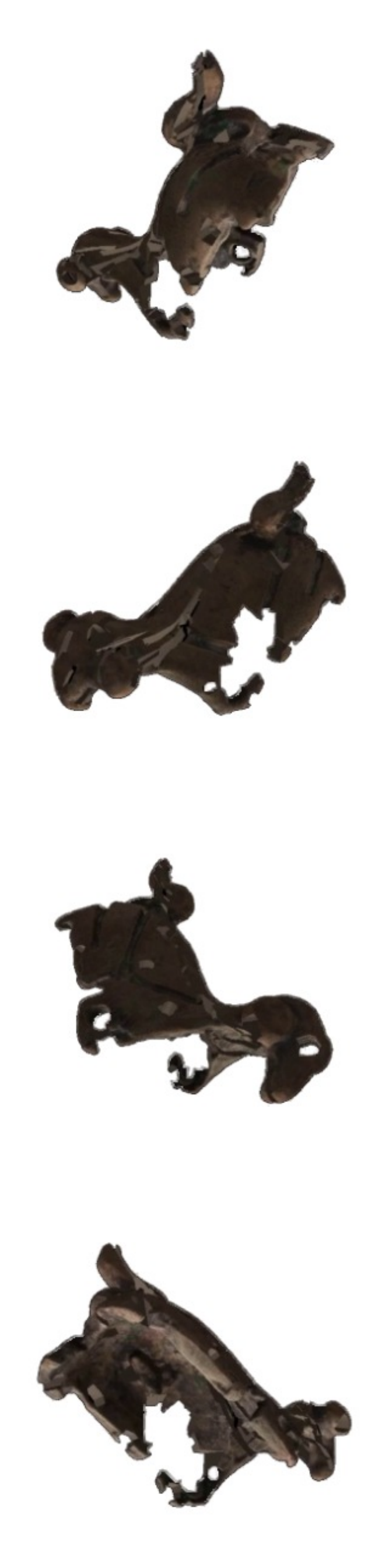} & \includegraphics[width=\figcw,page=7]{assets/image-packs/appendix/prompt_videos.pdf} & \includegraphics[width=\figcw,page=5]{assets/image-packs/appendix/prompt_videos.pdf} & \includegraphics[width=\figcw,page=3]{assets/image-packs/appendix/prompt_videos.pdf} & \includegraphics[width=\figcw,page=2]{assets/image-packs/appendix/prompt_videos.pdf} & \includegraphics[width=\figcw,page=6]{assets/image-packs/appendix/prompt_videos.pdf} & \includegraphics[width=\figcw,page=4]{assets/image-packs/appendix/prompt_videos.pdf} \\
\raisebox{2.0\figcw}{\rotatebox[origin=c]{90}{\tiny\shortstack{17455}}} & \includegraphics[width=\figcw,page=8]{assets/image-packs/appendix/prompt_videos.pdf} & \includegraphics[width=\figcw,page=14]{assets/image-packs/appendix/prompt_videos.pdf} & \includegraphics[width=\figcw,page=12]{assets/image-packs/appendix/prompt_videos.pdf} & \includegraphics[width=\figcw,page=10]{assets/image-packs/appendix/prompt_videos.pdf} & \includegraphics[width=\figcw,page=9]{assets/image-packs/appendix/prompt_videos.pdf} & \includegraphics[width=\figcw,page=13]{assets/image-packs/appendix/prompt_videos.pdf} & \includegraphics[width=\figcw,page=11]{assets/image-packs/appendix/prompt_videos.pdf} \\
\end{tabular}
\caption{\textbf{Ablation -- Text-prompt Controllability, R4.} Four evenly spaced frames of each video (top to bottom), one column per prompt: \emph{granularity} (\emph{detailed} vs.\ \emph{generic}: ``A restored artifact.''); \emph{state} (\emph{broken}: ``A broken, fragmented artifact with missing parts.''); \emph{structure} (\emph{add-handle}: detailed prompt + ``Add a tall ring-shaped handle on the artifact.''); and \emph{color/appearance} (\emph{vivid-red}: detailed prompt shifted to ``vivid red''; \emph{jade-green}: shifted to ``jade-green'').}
\label{fig:prompt-videos}
\end{figure}

\begin{table}[t]
\centering
\setcounter{table}{7}
\footnotesize
\setlength{\tabcolsep}{3.5pt}
\caption{\textbf{Ablation -- Video and 3D metrics.} (a) Video metrics of the rows that change the generated video; (b) 3D metrics of all rows.}
\label{tab:ablation}
\begin{subtable}{\linewidth}\centering
\caption{Generated video (A)}\label{tab:ablation_a}
\resizebox{0.69\linewidth}{!}{%
\begin{tabular}{lccccc}
\toprule
 Method & PSNR$_\text{int}$\,$\uparrow$ & filled\,$\uparrow$ & overfill\,$\downarrow$ & PSNR$_\text{dmg}$\,$\uparrow$ & warp err.\,$\downarrow$ \\
\midrule
\liftname{} (Poisson), detailed prompt & \ranksecond{24.73} & \rankfirst{70.81} & \ranksecond{4.41} & \ranksecond{20.69} & \ranksecond{5.07} \\
\midrule
generic prompt & \rankfirst{26.21} & \ranksecond{58.00} & \rankfirst{2.46} & \rankfirst{21.00} & \rankfirst{4.87} \\
\bottomrule
\end{tabular}}
\end{subtable}
\par\medskip
\begin{subtable}{\linewidth}\centering
\caption{3D result (B, C)}\label{tab:ablation_b}
\resizebox{\linewidth}{!}{%
\begin{tabular}{lcccccccc}
\toprule
 Method & \multicolumn{5}{c}{B. 3D vs.\ GT mesh} & \multicolumn{3}{c}{C. Re-render of the 3D result} \\
\cmidrule(lr){2-6}\cmidrule(lr){7-9}
 & \multicolumn{1}{c}{\textit{copy}} & \multicolumn{2}{c}{\textit{fill}} & \multicolumn{1}{c}{\textit{invented}} & \multicolumn{1}{c}{\textit{seam}} & \multicolumn{1}{c}{\textit{copy}} & \multicolumn{2}{c}{\textit{fill fidelity}} \\
\cmidrule(lr){2-2}\cmidrule(lr){3-4}\cmidrule(lr){5-5}\cmidrule(lr){6-6}\cmidrule(lr){7-7}\cmidrule(lr){8-9}
 & F@1\%$_\text{int}$\,$\uparrow$ & R@1\%\,$\uparrow$ & R@5\%\,$\uparrow$ & P@1\%\,$\uparrow$ & NC$_\text{seam}$\,$\uparrow$ & PSNR$_\text{int}$\,$\uparrow$ & PSNR$_\text{shape}$\,$\uparrow$ & LPIPS$_\text{shape}$\,$\downarrow$ \\
\hline\hline
\multicolumn{9}{l}{\textit{\ours{} (full)}} \\
\quad \liftname{} (Poisson), detailed prompt & \rankthird{96.37} & \ranksecond{58.14} & 94.99 & \rankthird{74.93} & \rankfirst{0.827} & 28.31 & \rankthird{22.90} & \rankthird{0.221} \\
\hline\hline
\multicolumn{9}{l}{\textit{Stage 1: prompt changed}} \\
\quad generic prompt & \ranksecond{96.58} & 52.43 & 93.37 & \rankfirst{77.32} & \ranksecond{0.822} & \rankthird{28.44} & 22.49 & \ranksecond{0.216} \\
\hline\hline
\multicolumn{9}{l}{\textit{Stage 2: one \liftname{} component swapped}} \\
\quad w/o scale alignment & 94.83 & 55.52 & 94.64 & 72.86 & 0.813 & 28.18 & 22.73 & 0.224 \\
\quad w/o non-rigid alignment & 94.36 & 57.23 & \ranksecond{95.72} & 69.91 & 0.760 & 28.17 & \rankthird{22.90} & 0.227 \\
\quad surface: 2DGS & 96.15 & 57.20 & \rankthird{95.32} & 74.67 & 0.812 & \ranksecond{28.51} & \ranksecond{22.94} & 0.225 \\
\quad surface: NeuS2 + depth & 89.72 & \rankfirst{58.51} & \rankfirst{95.82} & 65.59 & 0.767 & 27.60 & \rankfirst{23.33} & 0.262 \\
\quad w/o post-merge & 93.92 & \rankthird{57.67} & 94.53 & \ranksecond{75.96} & \rankthird{0.815} & 25.33 & 21.75 & 0.255 \\
\quad post-merge: fusion & \rankfirst{98.16} & 52.44 & 95.18 & 72.16 & 0.520 & \rankfirst{29.49} & 22.65 & \rankfirst{0.207} \\
\bottomrule
\end{tabular}}
\end{subtable}
\end{table}

\begin{figure}[!htbp]
\centering
\renewcommand{\thefigure}{11}
\begin{subfigure}{\linewidth}
\centering
\setlength{\tabcolsep}{0.5pt}
\renewcommand{\arraystretch}{0.4}
\setlength{\figcw}{\dimexpr(\linewidth-18pt)/8-1pt\relax}
\begin{tabular}{ccccccccc}
 & \multicolumn{2}{c}{\scriptsize Input / target} & \multicolumn{1}{c}{\scriptsize Full} & \multicolumn{5}{c}{\scriptsize \liftname{} ablation} \\[-1pt]
\cmidrule(lr){2-3}\cmidrule(lr){4-4}\cmidrule(lr){5-9}
 & \parbox[b]{\figcw}{\centering\tiny Damaged\\input} & \parbox[b]{\figcw}{\centering\tiny GT\\complete} & \parbox[b]{\figcw}{\centering\tiny \liftname{} (Poisson), detailed prompt} & \parbox[b]{\figcw}{\centering\tiny w/o non-rigid alignment} & \parbox[b]{\figcw}{\centering\tiny surface: 2DGS} & \parbox[b]{\figcw}{\centering\tiny surface: NeuS2 + depth} & \parbox[b]{\figcw}{\centering\tiny w/o post-merge} & \parbox[b]{\figcw}{\centering\tiny post-merge: fusion} \\[1pt]
\raisebox{0.5\figcw}{\rotatebox[origin=c]{90}{\tiny\shortstack{17403-1\\front}}} & \includegraphics[width=\figcw,page=9]{assets/image-packs/appendix/ablation_textured.pdf} & \includegraphics[width=\figcw,page=10]{assets/image-packs/appendix/ablation_textured.pdf} & \includegraphics[width=\figcw,page=14]{assets/image-packs/appendix/ablation_textured.pdf} & \includegraphics[width=\figcw,page=11]{assets/image-packs/appendix/ablation_textured.pdf} & \includegraphics[width=\figcw,page=12]{assets/image-packs/appendix/ablation_textured.pdf} & \includegraphics[width=\figcw,page=13]{assets/image-packs/appendix/ablation_textured.pdf} & \includegraphics[width=\figcw,page=16]{assets/image-packs/appendix/ablation_textured.pdf} & \includegraphics[width=\figcw,page=15]{assets/image-packs/appendix/ablation_textured.pdf} \\
\raisebox{0.5\figcw}{\rotatebox[origin=c]{90}{\tiny\shortstack{17403-1\\back}}} & \includegraphics[width=\figcw,page=1]{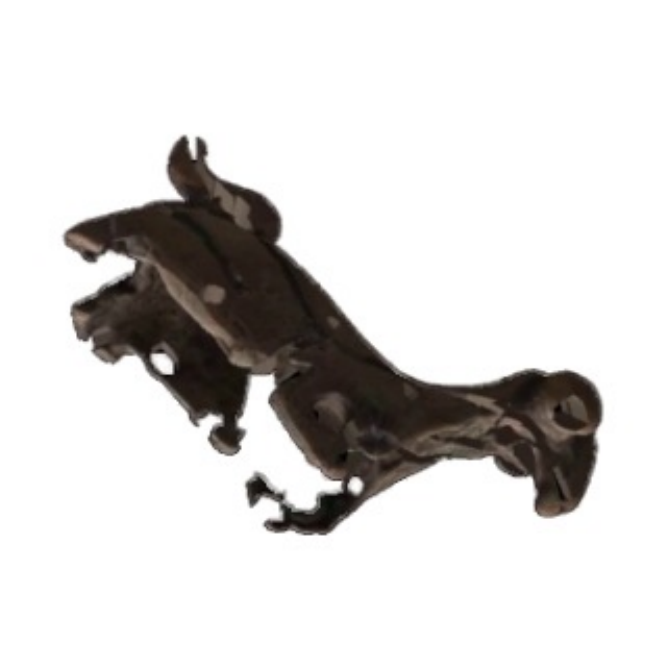} & \includegraphics[width=\figcw,page=2]{assets/image-packs/appendix/ablation_textured.pdf} & \includegraphics[width=\figcw,page=6]{assets/image-packs/appendix/ablation_textured.pdf} & \includegraphics[width=\figcw,page=3]{assets/image-packs/appendix/ablation_textured.pdf} & \includegraphics[width=\figcw,page=4]{assets/image-packs/appendix/ablation_textured.pdf} & \includegraphics[width=\figcw,page=5]{assets/image-packs/appendix/ablation_textured.pdf} & \includegraphics[width=\figcw,page=8]{assets/image-packs/appendix/ablation_textured.pdf} & \includegraphics[width=\figcw,page=7]{assets/image-packs/appendix/ablation_textured.pdf} \\
\raisebox{0.5\figcw}{\rotatebox[origin=c]{90}{\tiny\shortstack{17455\\front}}} & \includegraphics[width=\figcw,page=25]{assets/image-packs/appendix/ablation_textured.pdf} & \includegraphics[width=\figcw,page=26]{assets/image-packs/appendix/ablation_textured.pdf} & \includegraphics[width=\figcw,page=30]{assets/image-packs/appendix/ablation_textured.pdf} & \includegraphics[width=\figcw,page=27]{assets/image-packs/appendix/ablation_textured.pdf} & \includegraphics[width=\figcw,page=28]{assets/image-packs/appendix/ablation_textured.pdf} & \includegraphics[width=\figcw,page=29]{assets/image-packs/appendix/ablation_textured.pdf} & \includegraphics[width=\figcw,page=32]{assets/image-packs/appendix/ablation_textured.pdf} & \includegraphics[width=\figcw,page=31]{assets/image-packs/appendix/ablation_textured.pdf} \\
\raisebox{0.5\figcw}{\rotatebox[origin=c]{90}{\tiny\shortstack{17455\\back}}} & \includegraphics[width=\figcw,page=17]{assets/image-packs/appendix/ablation_textured.pdf} & \includegraphics[width=\figcw,page=18]{assets/image-packs/appendix/ablation_textured.pdf} & \includegraphics[width=\figcw,page=22]{assets/image-packs/appendix/ablation_textured.pdf} & \includegraphics[width=\figcw,page=19]{assets/image-packs/appendix/ablation_textured.pdf} & \includegraphics[width=\figcw,page=20]{assets/image-packs/appendix/ablation_textured.pdf} & \includegraphics[width=\figcw,page=21]{assets/image-packs/appendix/ablation_textured.pdf} & \includegraphics[width=\figcw,page=24]{assets/image-packs/appendix/ablation_textured.pdf} & \includegraphics[width=\figcw,page=23]{assets/image-packs/appendix/ablation_textured.pdf} \\
\end{tabular}
\caption{Textured renders}
\label{fig:ablation-textured}
\end{subfigure}

\par\vspace{3pt}
\begin{subfigure}{\linewidth}
\centering
\setlength{\tabcolsep}{0.5pt}
\renewcommand{\arraystretch}{0.4}
\setlength{\figcw}{\dimexpr(\linewidth-18pt)/8-1pt\relax}
\begin{tabular}{ccccccccc}
 & \multicolumn{2}{c}{\scriptsize Input / target} & \multicolumn{1}{c}{\scriptsize Full} & \multicolumn{5}{c}{\scriptsize \liftname{} ablation} \\[-1pt]
\cmidrule(lr){2-3}\cmidrule(lr){4-4}\cmidrule(lr){5-9}
 & \parbox[b]{\figcw}{\centering\tiny Damaged\\input} & \parbox[b]{\figcw}{\centering\tiny GT\\complete} & \parbox[b]{\figcw}{\centering\tiny \liftname{} (Poisson), detailed prompt} & \parbox[b]{\figcw}{\centering\tiny w/o non-rigid alignment} & \parbox[b]{\figcw}{\centering\tiny surface: 2DGS} & \parbox[b]{\figcw}{\centering\tiny surface: NeuS2 + depth} & \parbox[b]{\figcw}{\centering\tiny w/o post-merge} & \parbox[b]{\figcw}{\centering\tiny post-merge: fusion} \\[1pt]
\raisebox{0.540625\figcw}{\rotatebox[origin=c]{90}{\tiny\shortstack{17403-1\\front}}} & \includegraphics[width=\figcw,page=9]{assets/image-packs/appendix/ablation_zones.pdf} & \includegraphics[width=\figcw,page=10]{assets/image-packs/appendix/ablation_zones.pdf} & \includegraphics[width=\figcw,page=14]{assets/image-packs/appendix/ablation_zones.pdf} & \includegraphics[width=\figcw,page=11]{assets/image-packs/appendix/ablation_zones.pdf} & \includegraphics[width=\figcw,page=12]{assets/image-packs/appendix/ablation_zones.pdf} & \includegraphics[width=\figcw,page=13]{assets/image-packs/appendix/ablation_zones.pdf} & \includegraphics[width=\figcw,page=16]{assets/image-packs/appendix/ablation_zones.pdf} & \includegraphics[width=\figcw,page=15]{assets/image-packs/appendix/ablation_zones.pdf} \\
\raisebox{0.540625\figcw}{\rotatebox[origin=c]{90}{\tiny\shortstack{17403-1\\back}}} & \includegraphics[width=\figcw,page=1]{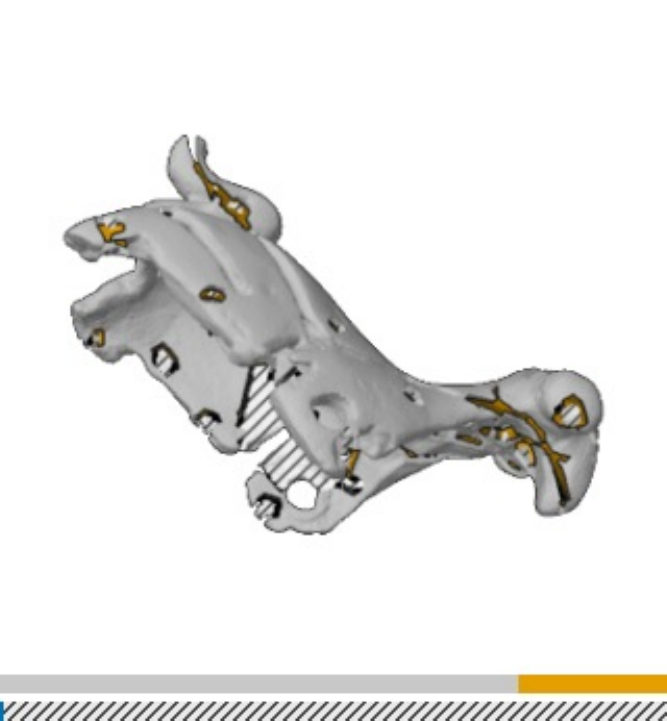} & \includegraphics[width=\figcw,page=2]{assets/image-packs/appendix/ablation_zones.pdf} & \includegraphics[width=\figcw,page=6]{assets/image-packs/appendix/ablation_zones.pdf} & \includegraphics[width=\figcw,page=3]{assets/image-packs/appendix/ablation_zones.pdf} & \includegraphics[width=\figcw,page=4]{assets/image-packs/appendix/ablation_zones.pdf} & \includegraphics[width=\figcw,page=5]{assets/image-packs/appendix/ablation_zones.pdf} & \includegraphics[width=\figcw,page=8]{assets/image-packs/appendix/ablation_zones.pdf} & \includegraphics[width=\figcw,page=7]{assets/image-packs/appendix/ablation_zones.pdf} \\
\raisebox{0.540625\figcw}{\rotatebox[origin=c]{90}{\tiny\shortstack{17455\\front}}} & \includegraphics[width=\figcw,page=25]{assets/image-packs/appendix/ablation_zones.pdf} & \includegraphics[width=\figcw,page=26]{assets/image-packs/appendix/ablation_zones.pdf} & \includegraphics[width=\figcw,page=30]{assets/image-packs/appendix/ablation_zones.pdf} & \includegraphics[width=\figcw,page=27]{assets/image-packs/appendix/ablation_zones.pdf} & \includegraphics[width=\figcw,page=28]{assets/image-packs/appendix/ablation_zones.pdf} & \includegraphics[width=\figcw,page=29]{assets/image-packs/appendix/ablation_zones.pdf} & \includegraphics[width=\figcw,page=32]{assets/image-packs/appendix/ablation_zones.pdf} & \includegraphics[width=\figcw,page=31]{assets/image-packs/appendix/ablation_zones.pdf} \\
\raisebox{0.540625\figcw}{\rotatebox[origin=c]{90}{\tiny\shortstack{17455\\back}}} & \includegraphics[width=\figcw,page=17]{assets/image-packs/appendix/ablation_zones.pdf} & \includegraphics[width=\figcw,page=18]{assets/image-packs/appendix/ablation_zones.pdf} & \includegraphics[width=\figcw,page=22]{assets/image-packs/appendix/ablation_zones.pdf} & \includegraphics[width=\figcw,page=19]{assets/image-packs/appendix/ablation_zones.pdf} & \includegraphics[width=\figcw,page=20]{assets/image-packs/appendix/ablation_zones.pdf} & \includegraphics[width=\figcw,page=21]{assets/image-packs/appendix/ablation_zones.pdf} & \includegraphics[width=\figcw,page=24]{assets/image-packs/appendix/ablation_zones.pdf} & \includegraphics[width=\figcw,page=23]{assets/image-packs/appendix/ablation_zones.pdf} \\
\end{tabular}
\caption{Surface by region}
\label{fig:ablation-zones}
\end{subfigure}

\caption{\textbf{Ablation -- Textured renders and surface by region.} (a) Front and back view; first columns: damaged input and GT. (b) Shapes only, front and back view; colors from the GT-defined evaluation regions at 1\% of the diagonal (not available to any method). \textcolor[HTML]{C8C8C8}{\rule{3mm}{1.3ex}}~intact region $\Oint$ kept (copy, R1); \textcolor[HTML]{0072B2}{\rule{3mm}{1.3ex}}~missing region $\Omiss$ filled (fill, R2); \textcolor[HTML]{E69F00}{\rule{3mm}{1.3ex}}~invented surface $\Oinv$, off the true shape (R3); \hatchswatch~missing region $\Omiss$ left open. Bars: share of the method surface in each color, and share of $\Omiss$ filled (solid) or left open (hatched).}
\label{fig:abl-pair}
\end{figure}

\begin{table}[t]
\centering
\scriptsize
\setlength{\tabcolsep}{3.2pt}
\caption{\textbf{Pipeline comparison (Test split) -- 3D metrics.} A slash (/) marks a metric that does not apply to the method.}
\label{tab:test_routes}
{%
\begin{adjustbox}{max width=\linewidth}
\begin{tabular}{lccccccccc}
\toprule
 Method & \multicolumn{5}{c}{B. 3D vs.\ GT mesh} & \multicolumn{4}{c}{C. Re-render of the 3D result} \\
\cmidrule(lr){2-6}\cmidrule(lr){7-10}
 & \multicolumn{1}{c}{\textit{copy}} & \multicolumn{2}{c}{\textit{fill}} & \multicolumn{1}{c}{\textit{invented}} & \multicolumn{1}{c}{\textit{seam}} & \multicolumn{1}{c}{\textit{copy}} & \multicolumn{2}{c}{\textit{fill fidelity}} & \multicolumn{1}{c}{\textit{2D$\rightarrow$3D}} \\
\cmidrule(lr){2-2}\cmidrule(lr){3-4}\cmidrule(lr){5-5}\cmidrule(lr){6-6}\cmidrule(lr){7-7}\cmidrule(lr){8-9}\cmidrule(lr){10-10}
 & F@1\%$_\text{int}$\,$\uparrow$ & R@1\%\,$\uparrow$ & R@5\%\,$\uparrow$ & P@1\%\,$\uparrow$ & NC$_\text{seam}$\,$\uparrow$ & PSNR$_\text{int}$\,$\uparrow$ & PSNR$_\text{shape}$\,$\uparrow$ & LPIPS$_\text{shape}$\,$\downarrow$ & survival\,$\uparrow$ \\
\hline\hline
\multicolumn{10}{l}{\textit{Video generation $\rightarrow$ 3D: our generated video}} \\
\quad \ours{}: Wan2.2-ControlNet + \liftname{} (Poisson) & \ranksecond{94.66} & \rankthird{56.64} & 95.27 & \ranksecond{69.55} & \rankfirst{0.851} & \rankfirst{28.61} & \rankfirst{23.60} & \rankfirst{0.252} & \rankfirst{44.31} \\
\quad Wan2.2-ControlNet + NeuS2 & 87.20 & 55.64 & \ranksecond{97.30} & 51.73 & 0.761 & \ranksecond{27.12} & \ranksecond{23.13} & 0.299 & \ranksecond{36.42} \\
\midrule
\multicolumn{10}{l}{\textit{Video generation $\rightarrow$ 3D: other video generators}} \\
\quad CogVideoX-2B (canny) + \liftname{} (Poisson) & 75.27 & 34.54 & 89.14 & 34.91 & 0.682 & 23.50 & \rankthird{20.37} & 0.370 & \rankthird{18.60} \\
\quad CogVideoX-2B (canny) + NeuS2 & 91.36 & 9.33 & 78.27 & 26.53 & 0.497 & 24.49 & 20.04 & 0.312 & -24.49 \\
\quad CogVideoX-5B (canny) + \liftname{} (Poisson) & 45.92 & 29.49 & 82.68 & 15.02 & 0.581 & 23.05 & 20.27 & 0.486 & 5.49 \\
\quad CogVideoX-5B (canny) + NeuS2 & \rankfirst{94.77} & 3.65 & 73.05 & 8.44 & 0.485 & 24.45 & 19.90 & 0.305 & -30.85 \\
\quad MiniMax-H3 (depth) + \liftname{} (Poisson) & \rankthird{93.74} & 15.87 & 69.38 & 53.46 & 0.679 & 24.93 & 19.37 & \rankthird{0.290} & -36.71 \\
\quad MiniMax-H3 (depth) + NeuS2 & 92.67 & 13.88 & 77.25 & 42.86 & 0.497 & \rankthird{26.15} & 20.05 & \ranksecond{0.278} & -25.18 \\
\hline\hline
\multicolumn{10}{l}{\textit{Image editing $\rightarrow$ image-to-3D}} \\
\quad Qwen-Edit $\rightarrow$ TRELLIS, front image & 30.63 & 20.44 & 64.90 & 25.65 & 0.702 & 14.05 & 13.73 & 0.464 & / \\
\quad Qwen-Edit $\rightarrow$ TRELLIS, back image & 33.90 & 22.36 & 68.19 & 29.75 & 0.721 & 13.72 & 13.89 & 0.437 & / \\
\hline\hline
\multicolumn{10}{l}{\textit{3D completion}} \\
\quad UniCo $\rightarrow$ PrimFit & 41.57 & 33.33 & 84.13 & 30.68 & 0.739 & / & / & / & / \\
\quad SDFusion (damage region given) & 46.44 & 16.22 & 63.45 & 19.67 & 0.625 & / & / & / & / \\
\quad LaS-Comp (text) & 79.70 & \ranksecond{81.84} & \rankfirst{99.49} & \rankthird{65.45} & \ranksecond{0.842} & / & / & / & / \\
\quad LaS-Comp (image, middle frame) & 85.85 & \rankfirst{84.27} & \rankthird{96.31} & \rankfirst{70.16} & \rankthird{0.815} & / & / & / & / \\
\bottomrule
\end{tabular}
\end{adjustbox}}
\end{table}

\begin{table}[t]
\centering
\footnotesize
\setlength{\tabcolsep}{3.5pt}
\caption{\textbf{Pipeline comparison (Test split) -- Video metrics.} }
\label{tab:test_video}
\resizebox{\linewidth}{!}{%
\begin{tabular}{lccccc}
\toprule
 Method & \multicolumn{5}{c}{A. Generated video} \\
\cmidrule(lr){2-6}
 & \multicolumn{1}{c}{\textit{copy}} & \multicolumn{2}{c}{\textit{fill}} & \multicolumn{1}{c}{\textit{fill fidelity}} & \multicolumn{1}{c}{\textit{consist.}} \\
\cmidrule(lr){2-2}\cmidrule(lr){3-4}\cmidrule(lr){5-5}\cmidrule(lr){6-6}
 & PSNR$_\text{int}$\,$\uparrow$ & filled\,$\uparrow$ & overfill\,$\downarrow$ & PSNR$_\text{dmg}$\,$\uparrow$ & warp err.\,$\downarrow$ \\
\midrule
\multicolumn{6}{l}{\textit{Input and target}} \\
\quad GT video & / & / & / & / & 2.11 \\
\quad Damaged video (input) & 40.80 & 0.00 & 0.16 & 26.20 & 2.17 \\
\midrule
\multicolumn{6}{l}{\textit{Video generation $\rightarrow$ 3D: our generated video}} \\
\quad \ours{} Stage 1: Wan2.2-ControlNet & \rankfirst{25.27} & \rankthird{77.04} & \ranksecond{3.74} & \rankfirst{21.05} & \rankfirst{4.97} \\
\midrule
\multicolumn{6}{l}{\textit{Video generation $\rightarrow$ 3D: other video generators}} \\
\quad CogVideoX-2B (canny) & 11.41 & \ranksecond{99.56} & 88.92 & 12.04 & \rankthird{12.99} \\
\quad CogVideoX-5B (canny) & \rankthird{13.51} & \rankfirst{99.65} & \rankthird{88.61} & \rankthird{13.82} & \ranksecond{12.56} \\
\quad MiniMax-H3 (depth) & \ranksecond{18.35} & 31.34 & \rankfirst{2.63} & \ranksecond{15.31} & 14.06 \\
\bottomrule
\end{tabular}}
\end{table}

\begin{table}[t]
\centering
\footnotesize
\setlength{\tabcolsep}{3.5pt}
\caption{\textbf{Lifting comparison (Test split) -- 3D metrics.} }
\label{tab:test_split}
\resizebox{\linewidth}{!}{%
\begin{tabular}{lccccccccc}
\toprule
 Method & \multicolumn{5}{c}{B. 3D vs.\ GT mesh} & \multicolumn{4}{c}{C. Re-render of the 3D result} \\
\cmidrule(lr){2-6}\cmidrule(lr){7-10}
 & \multicolumn{1}{c}{\textit{copy}} & \multicolumn{2}{c}{\textit{fill}} & \multicolumn{1}{c}{\textit{invented}} & \multicolumn{1}{c}{\textit{seam}} & \multicolumn{1}{c}{\textit{copy}} & \multicolumn{2}{c}{\textit{fill fidelity}} & \multicolumn{1}{c}{\textit{2D$\rightarrow$3D}} \\
\cmidrule(lr){2-2}\cmidrule(lr){3-4}\cmidrule(lr){5-5}\cmidrule(lr){6-6}\cmidrule(lr){7-7}\cmidrule(lr){8-9}\cmidrule(lr){10-10}
 & F@1\%$_\text{int}$\,$\uparrow$ & R@1\%\,$\uparrow$ & R@5\%\,$\uparrow$ & P@1\%\,$\uparrow$ & NC$_\text{seam}$\,$\uparrow$ & PSNR$_\text{int}$\,$\uparrow$ & PSNR$_\text{shape}$\,$\uparrow$ & LPIPS$_\text{shape}$\,$\downarrow$ & survival\,$\uparrow$ \\
\midrule
GT video + \liftname{} (Poisson) & 95.48 & 81.55 & 98.84 & 83.07 & 0.859 & 32.50 & 27.62 & 0.164 & -- \\
Damaged video + \liftname{} (Poisson) & 95.67 & 13.89 & 72.18 & 55.98 & 0.647 & 32.29 & 22.17 & 0.210 & -- \\
\midrule
NeuS2 & \rankthird{87.20} & \rankthird{55.64} & \rankfirst{97.30} & 51.73 & 0.761 & \rankthird{27.12} & \rankthird{23.13} & \rankthird{0.299} & \rankthird{36.42} \\
DepthFusion (anchored) & 84.28 & 45.77 & 90.18 & \rankthird{66.67} & \ranksecond{0.818} & 22.06 & 19.52 & 0.340 & 5.13 \\
\ours{} (Poisson) & \rankfirst{94.66} & \rankfirst{56.64} & 95.27 & \rankfirst{69.55} & \rankfirst{0.851} & \ranksecond{28.61} & \ranksecond{23.60} & \ranksecond{0.252} & \rankfirst{44.31} \\
\ours{} (2DGS) & \ranksecond{94.47} & \ranksecond{55.99} & \rankthird{95.78} & \ranksecond{67.81} & \rankthird{0.810} & \rankfirst{28.92} & \rankfirst{23.83} & \rankfirst{0.251} & 24.64 \\
MonoSDF-NeuS2 (anchored) & 79.57 & 52.26 & \ranksecond{96.54} & 49.22 & 0.680 & 26.04 & 22.89 & 0.334 & \ranksecond{37.36} \\
\bottomrule
\end{tabular}}
\end{table}

\begin{table}[t]
\centering
\footnotesize
\setcounter{table}{5}
\setlength{\tabcolsep}{3.5pt}
\caption{\textbf{Lifting comparison -- 3D metrics by damage family breakdown.} Mean over the samples of each damage family: copy of the intact surface, strict fill of the missing shape, and PSNR of the re-render on the damaged region. R@1 (strict Fill) is undefined (/) for surface and texture damage: these damages remove no shape beyond 1\% of the diagonal, so the missing region is empty.}
\label{tab:damage_states}
\resizebox{\textwidth}{!}{%
\begin{tabular}{lcccccccccccc}
\toprule
 Method & \multicolumn{3}{c}{Compositional} & \multicolumn{3}{c}{Structural} & \multicolumn{3}{c}{Surface} & \multicolumn{3}{c}{Texture} \\
\cmidrule(lr){2-4}\cmidrule(lr){5-7}\cmidrule(lr){8-10}\cmidrule(lr){11-13}
 & F@1\%$_\text{int}$\,$\uparrow$ & R@1\%\,$\uparrow$ & PSNR$_\text{dmg}$\,$\uparrow$ & F@1\%$_\text{int}$\,$\uparrow$ & R@1\%\,$\uparrow$ & PSNR$_\text{dmg}$\,$\uparrow$ & F@1\%$_\text{int}$\,$\uparrow$ & R@1\%\,$\uparrow$ & PSNR$_\text{dmg}$\,$\uparrow$ & F@1\%$_\text{int}$\,$\uparrow$ & R@1\%\,$\uparrow$ & PSNR$_\text{dmg}$\,$\uparrow$ \\
\midrule
GT video + \liftname{} (Poisson) & 98.04 & 84.38 & 27.10 & 98.68 & 84.47 & 24.97 & 98.76 & / & 25.76 & 98.75 & / & 26.05 \\
Damaged video + \liftname{} (Poisson) & 97.84 & 26.87 & 20.94 & 98.75 & 17.08 & 18.45 & 98.77 & / & 24.69 & 98.77 & / & 25.87 \\
\midrule
NeuS2 & 82.72 & \ranksecond{60.26} & \rankthird{23.11} & \rankthird{88.33} & \ranksecond{57.09} & \rankfirst{21.25} & \rankthird{90.26} & / & \rankthird{22.96} & \rankthird{90.53} & / & \rankthird{21.73} \\
DepthFusion (anchored) & \rankthird{87.25} & 45.55 & 20.26 & 86.43 & 39.88 & 18.20 & 88.53 & / & 19.87 & 88.95 & / & 18.86 \\
MonoSDF-NeuS2 (anchored) & 81.84 & 58.06 & 22.59 & 82.75 & \rankfirst{57.37} & 20.46 & 84.39 & / & 21.96 & 84.28 & / & 20.84 \\
\ours{} (Poisson) & \rankfirst{94.92} & \rankfirst{61.59} & \ranksecond{23.19} & \rankfirst{96.39} & 54.93 & \ranksecond{20.91} & \rankfirst{96.93} & / & \ranksecond{23.27} & \rankfirst{97.22} & / & \ranksecond{22.85} \\
\ours{} (2DGS) & \ranksecond{94.63} & \rankthird{58.77} & \rankfirst{23.35} & \ranksecond{96.13} & \rankthird{55.74} & \rankthird{20.82} & \ranksecond{96.91} & / & \rankfirst{23.52} & \ranksecond{96.93} & / & \rankfirst{22.97} \\
\bottomrule
\end{tabular}}
\end{table}

\begin{table}[t]
\centering
\footnotesize
\setcounter{table}{11}
\setlength{\tabcolsep}{3.5pt}
\caption{\textbf{Lifting comparison (Test split) -- 3D metrics by damage family breakdown.} R@1 (strict Fill) is undefined (/) for surface and texture damage: these damages remove no shape beyond 1\% of the diagonal, so the missing region is empty.}
\label{tab:test_damage}
\resizebox{\textwidth}{!}{%
\begin{tabular}{lcccccccccccc}
\toprule
 Method & \multicolumn{3}{c}{Compositional} & \multicolumn{3}{c}{Structural} & \multicolumn{3}{c}{Surface} & \multicolumn{3}{c}{Texture} \\
\cmidrule(lr){2-4}\cmidrule(lr){5-7}\cmidrule(lr){8-10}\cmidrule(lr){11-13}
 & F@1\%$_\text{int}$\,$\uparrow$ & R@1\%\,$\uparrow$ & PSNR$_\text{dmg}$\,$\uparrow$ & F@1\%$_\text{int}$\,$\uparrow$ & R@1\%\,$\uparrow$ & PSNR$_\text{dmg}$\,$\uparrow$ & F@1\%$_\text{int}$\,$\uparrow$ & R@1\%\,$\uparrow$ & PSNR$_\text{dmg}$\,$\uparrow$ & F@1\%$_\text{int}$\,$\uparrow$ & R@1\%\,$\uparrow$ & PSNR$_\text{dmg}$\,$\uparrow$ \\
\midrule
GT video + \liftname{} (Poisson) & 89.59 & 86.86 & 28.20 & 96.06 & 76.24 & 25.69 & 98.23 & / & 26.78 & 98.04 & / & 26.11 \\
Damaged video + \liftname{} (Poisson) & 89.43 & 22.66 & 20.74 & 97.11 & 5.11 & 18.10 & 97.95 & / & 25.85 & 98.18 & / & 26.13 \\
\midrule
NeuS2 & 78.51 & \rankthird{60.99} & 22.26 & \rankthird{87.81} & 50.30 & \rankthird{22.29} & \rankthird{91.43} & / & \rankthird{23.37} & \rankthird{91.03} & / & \rankthird{21.47} \\
DepthFusion (anchored) & \rankthird{81.59} & 48.60 & 19.88 & 85.72 & 42.94 & 18.99 & 85.32 & / & 19.80 & 84.48 & / & 18.38 \\
MonoSDF-NeuS2 (anchored) & 76.33 & 53.87 & \rankthird{22.71} & 79.75 & \rankfirst{50.64} & 21.17 & 81.39 & / & 22.31 & 80.82 & / & 20.39 \\
\ours{} (Poisson) & \ranksecond{89.36} & \rankfirst{62.88} & \ranksecond{23.43} & \ranksecond{95.64} & \ranksecond{50.40} & \ranksecond{22.38} & \rankfirst{96.78} & / & \ranksecond{23.90} & \rankfirst{96.86} & / & \ranksecond{22.75} \\
\ours{} (2DGS) & \rankfirst{89.40} & \ranksecond{61.62} & \rankfirst{23.59} & \rankfirst{95.68} & \rankthird{50.36} & \rankfirst{22.47} & \ranksecond{96.67} & / & \rankfirst{24.23} & \ranksecond{96.12} & / & \rankfirst{22.85} \\
\bottomrule
\end{tabular}}
\end{table}

\subsection{Additional Results: \comproutes{}}
\label{sec:suppl_damage}
\label{sec:suppl_videos}

\begin{figure}[!htbp]
\centering
\renewcommand{\thefigure}{6}
\setlength{\tabcolsep}{0.5pt}
\renewcommand{\arraystretch}{0.4}
\setlength{\figcw}{\dimexpr(\linewidth-18pt)/6-1pt\relax}
\begin{tabular}{ccccccc}
 & \multicolumn{2}{c}{\scriptsize Input / target} & \multicolumn{1}{c}{\scriptsize Ours} & \multicolumn{3}{c}{\scriptsize Other video generators} \\[-1pt]
\cmidrule(lr){2-3}\cmidrule(lr){4-4}\cmidrule(lr){5-7}
 & \parbox[b]{\figcw}{\centering\tiny Damaged\\input} & \parbox[b]{\figcw}{\centering\tiny GT\\complete} & \parbox[b]{\figcw}{\centering\tiny \ours{}} & \parbox[b]{\figcw}{\centering\tiny CogVideoX-2B\\(canny)} & \parbox[b]{\figcw}{\centering\tiny CogVideoX-5B\\(canny)} & \parbox[b]{\figcw}{\centering\tiny MiniMax-H3\\(depth)} \\[1pt]
\raisebox{0.5\figcw}{\rotatebox[origin=c]{90}{\tiny\shortstack{17403-1}}} & \includegraphics[width=\figcw,page=9]{assets/image-packs/appendix/video_main.pdf} & \includegraphics[width=\figcw,page=10]{assets/image-packs/appendix/video_main.pdf} & \includegraphics[width=\figcw,page=12]{assets/image-packs/appendix/video_main.pdf} & \includegraphics[width=\figcw,page=7]{assets/image-packs/appendix/video_main.pdf} & \includegraphics[width=\figcw,page=8]{assets/image-packs/appendix/video_main.pdf} & \includegraphics[width=\figcw,page=11]{assets/image-packs/appendix/video_main.pdf} \\
\raisebox{0.5\figcw}{\rotatebox[origin=c]{90}{\tiny\shortstack{17455}}} & \includegraphics[width=\figcw,page=21]{assets/image-packs/appendix/video_main.pdf} & \includegraphics[width=\figcw,page=22]{assets/image-packs/appendix/video_main.pdf} & \includegraphics[width=\figcw,page=24]{assets/image-packs/appendix/video_main.pdf} & \includegraphics[width=\figcw,page=19]{assets/image-packs/appendix/video_main.pdf} & \includegraphics[width=\figcw,page=20]{assets/image-packs/appendix/video_main.pdf} & \includegraphics[width=\figcw,page=23]{assets/image-packs/appendix/video_main.pdf} \\
\raisebox{0.5\figcw}{\rotatebox[origin=c]{90}{\tiny\shortstack{17422}}} & \includegraphics[width=\figcw,page=15]{assets/image-packs/appendix/video_main.pdf} & \includegraphics[width=\figcw,page=16]{assets/image-packs/appendix/video_main.pdf} & \includegraphics[width=\figcw,page=18]{assets/image-packs/appendix/video_main.pdf} & \includegraphics[width=\figcw,page=13]{assets/image-packs/appendix/video_main.pdf} & \includegraphics[width=\figcw,page=14]{assets/image-packs/appendix/video_main.pdf} & \includegraphics[width=\figcw,page=17]{assets/image-packs/appendix/video_main.pdf} \\
\raisebox{0.5\figcw}{\rotatebox[origin=c]{90}{\tiny\shortstack{17400}}} & \includegraphics[width=\figcw,page=3]{assets/image-packs/appendix/video_main.pdf} & \includegraphics[width=\figcw,page=4]{assets/image-packs/appendix/video_main.pdf} & \includegraphics[width=\figcw,page=6]{assets/image-packs/appendix/video_main.pdf} & \includegraphics[width=\figcw,page=1]{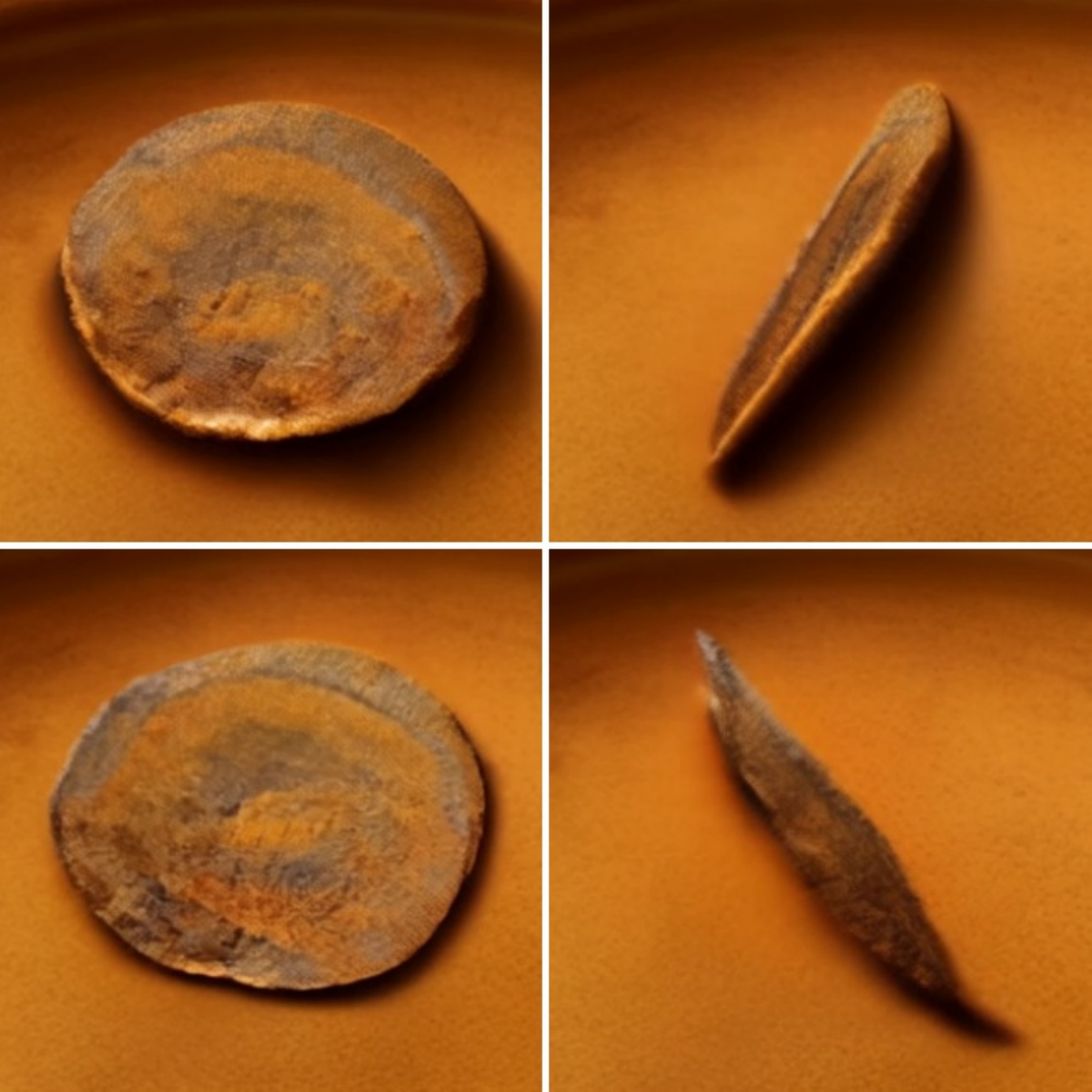} & \includegraphics[width=\figcw,page=2]{assets/image-packs/appendix/video_main.pdf} & \includegraphics[width=\figcw,page=5]{assets/image-packs/appendix/video_main.pdf} \\
\end{tabular}
\caption{\textbf{Pipeline comparison -- Generated videos.} Four evenly spaced frames of each video (left to right, top to bottom), one object per row.}
\label{fig:video-main}
\end{figure}

\begin{figure}[!htbp]
\centering
\renewcommand{\thefigure}{7}
\begin{subfigure}{0.93\linewidth}
\centering
\setlength{\tabcolsep}{0.5pt}
\renewcommand{\arraystretch}{0.4}
\setlength{\figcw}{\dimexpr(\linewidth-18pt)/16-1pt\relax}
\begin{tabular}{ccccccccccccccccc}
 & \multicolumn{2}{c}{\scriptsize Input / target} & \multicolumn{1}{c}{\scriptsize Reference} & \multicolumn{2}{c}{\scriptsize \ours{}} & \multicolumn{6}{c}{\scriptsize Other video generators} & \multicolumn{2}{c}{\scriptsize Image $\rightarrow$ 3D} & \multicolumn{3}{c}{\scriptsize 3D completion} \\[-1pt]
\cmidrule(lr){2-3}\cmidrule(lr){4-4}\cmidrule(lr){5-6}\cmidrule(lr){7-12}\cmidrule(lr){13-14}\cmidrule(lr){15-17}
 & \parbox[b]{\figcw}{\centering\tiny Damaged\\input} & \parbox[b]{\figcw}{\centering\tiny GT\\complete} & \parbox[b]{\figcw}{\centering\tiny GT video\\+ \liftname{}} & \parbox[b]{\figcw}{\centering\tiny \liftname{} (Poisson)} & \parbox[b]{\figcw}{\centering\tiny \liftname{} (2DGS)} & \parbox[b]{\figcw}{\centering\tiny \cogvideoheader{2B}\\+ \liftname{}} & \parbox[b]{\figcw}{\centering\tiny \cogvideoheader{2B}\\NeuS2} & \parbox[b]{\figcw}{\centering\tiny \cogvideoheader{5B}\\+ \liftname{}} & \parbox[b]{\figcw}{\centering\tiny \cogvideoheader{5B}\\NeuS2} & \parbox[b]{\figcw}{\centering\tiny MiniMax-H3 (depth)\\+ \liftname{}} & \parbox[b]{\figcw}{\centering\tiny MiniMax-H3 (depth)\\NeuS2} & \parbox[b]{\figcw}{\centering\tiny TRELLIS\\front} & \parbox[b]{\figcw}{\centering\tiny TRELLIS\\back} & \parbox[b]{\figcw}{\centering\tiny UniCo} & \parbox[b]{\figcw}{\centering\tiny SDFusion\\+ region} & \parbox[b]{\figcw}{\centering\tiny LaS-Comp\\image} \\[1pt]
\raisebox{0.5\figcw}{\rotatebox[origin=c]{90}{\tiny\shortstack{17403-1\\front}}} & \includegraphics[width=\figcw,page=53]{assets/image-packs/appendix/recon_main.pdf} & \includegraphics[width=\figcw,page=55]{assets/image-packs/appendix/recon_main.pdf} & \includegraphics[width=\figcw,page=54]{assets/image-packs/appendix/recon_main.pdf} & \includegraphics[width=\figcw,page=64]{assets/image-packs/appendix/recon_main.pdf} & \includegraphics[width=\figcw,page=63]{assets/image-packs/appendix/recon_main.pdf} & \includegraphics[width=\figcw,page=50]{assets/image-packs/appendix/recon_main.pdf} & \includegraphics[width=\figcw,page=49]{assets/image-packs/appendix/recon_main.pdf} & \includegraphics[width=\figcw,page=52]{assets/image-packs/appendix/recon_main.pdf} & \includegraphics[width=\figcw,page=51]{assets/image-packs/appendix/recon_main.pdf} & \includegraphics[width=\figcw,page=58]{assets/image-packs/appendix/recon_main.pdf} & \includegraphics[width=\figcw,page=57]{assets/image-packs/appendix/recon_main.pdf} & \includegraphics[width=\figcw,page=61]{assets/image-packs/appendix/recon_main.pdf} & \includegraphics[width=\figcw,page=60]{assets/image-packs/appendix/recon_main.pdf} & \includegraphics[width=\figcw,page=62]{assets/image-packs/appendix/recon_main.pdf} & \includegraphics[width=\figcw,page=59]{assets/image-packs/appendix/recon_main.pdf} & \includegraphics[width=\figcw,page=56]{assets/image-packs/appendix/recon_main.pdf} \\
\raisebox{0.5\figcw}{\rotatebox[origin=c]{90}{\tiny\shortstack{17403-1\\back}}} & \includegraphics[width=\figcw,page=37]{assets/image-packs/appendix/recon_main.pdf} & \includegraphics[width=\figcw,page=39]{assets/image-packs/appendix/recon_main.pdf} & \includegraphics[width=\figcw,page=38]{assets/image-packs/appendix/recon_main.pdf} & \includegraphics[width=\figcw,page=48]{assets/image-packs/appendix/recon_main.pdf} & \includegraphics[width=\figcw,page=47]{assets/image-packs/appendix/recon_main.pdf} & \includegraphics[width=\figcw,page=34]{assets/image-packs/appendix/recon_main.pdf} & \includegraphics[width=\figcw,page=33]{assets/image-packs/appendix/recon_main.pdf} & \includegraphics[width=\figcw,page=36]{assets/image-packs/appendix/recon_main.pdf} & \includegraphics[width=\figcw,page=35]{assets/image-packs/appendix/recon_main.pdf} & \includegraphics[width=\figcw,page=42]{assets/image-packs/appendix/recon_main.pdf} & \includegraphics[width=\figcw,page=41]{assets/image-packs/appendix/recon_main.pdf} & \includegraphics[width=\figcw,page=45]{assets/image-packs/appendix/recon_main.pdf} & \includegraphics[width=\figcw,page=44]{assets/image-packs/appendix/recon_main.pdf} & \includegraphics[width=\figcw,page=46]{assets/image-packs/appendix/recon_main.pdf} & \includegraphics[width=\figcw,page=43]{assets/image-packs/appendix/recon_main.pdf} & \includegraphics[width=\figcw,page=40]{assets/image-packs/appendix/recon_main.pdf} \\
\raisebox{0.5\figcw}{\rotatebox[origin=c]{90}{\tiny\shortstack{17455\\front}}} & \includegraphics[width=\figcw,page=117]{assets/image-packs/appendix/recon_main.pdf} & \includegraphics[width=\figcw,page=119]{assets/image-packs/appendix/recon_main.pdf} & \includegraphics[width=\figcw,page=118]{assets/image-packs/appendix/recon_main.pdf} & \includegraphics[width=\figcw,page=128]{assets/image-packs/appendix/recon_main.pdf} & \includegraphics[width=\figcw,page=127]{assets/image-packs/appendix/recon_main.pdf} & \includegraphics[width=\figcw,page=114]{assets/image-packs/appendix/recon_main.pdf} & \includegraphics[width=\figcw,page=113]{assets/image-packs/appendix/recon_main.pdf} & \includegraphics[width=\figcw,page=116]{assets/image-packs/appendix/recon_main.pdf} & \includegraphics[width=\figcw,page=115]{assets/image-packs/appendix/recon_main.pdf} & \includegraphics[width=\figcw,page=122]{assets/image-packs/appendix/recon_main.pdf} & \includegraphics[width=\figcw,page=121]{assets/image-packs/appendix/recon_main.pdf} & \includegraphics[width=\figcw,page=125]{assets/image-packs/appendix/recon_main.pdf} & \includegraphics[width=\figcw,page=124]{assets/image-packs/appendix/recon_main.pdf} & \includegraphics[width=\figcw,page=126]{assets/image-packs/appendix/recon_main.pdf} & \includegraphics[width=\figcw,page=123]{assets/image-packs/appendix/recon_main.pdf} & \includegraphics[width=\figcw,page=120]{assets/image-packs/appendix/recon_main.pdf} \\
\raisebox{0.5\figcw}{\rotatebox[origin=c]{90}{\tiny\shortstack{17455\\back}}} & \includegraphics[width=\figcw,page=101]{assets/image-packs/appendix/recon_main.pdf} & \includegraphics[width=\figcw,page=103]{assets/image-packs/appendix/recon_main.pdf} & \includegraphics[width=\figcw,page=102]{assets/image-packs/appendix/recon_main.pdf} & \includegraphics[width=\figcw,page=112]{assets/image-packs/appendix/recon_main.pdf} & \includegraphics[width=\figcw,page=111]{assets/image-packs/appendix/recon_main.pdf} & \includegraphics[width=\figcw,page=98]{assets/image-packs/appendix/recon_main.pdf} & \includegraphics[width=\figcw,page=97]{assets/image-packs/appendix/recon_main.pdf} & \includegraphics[width=\figcw,page=100]{assets/image-packs/appendix/recon_main.pdf} & \includegraphics[width=\figcw,page=99]{assets/image-packs/appendix/recon_main.pdf} & \includegraphics[width=\figcw,page=106]{assets/image-packs/appendix/recon_main.pdf} & \includegraphics[width=\figcw,page=105]{assets/image-packs/appendix/recon_main.pdf} & \includegraphics[width=\figcw,page=109]{assets/image-packs/appendix/recon_main.pdf} & \includegraphics[width=\figcw,page=108]{assets/image-packs/appendix/recon_main.pdf} & \includegraphics[width=\figcw,page=110]{assets/image-packs/appendix/recon_main.pdf} & \includegraphics[width=\figcw,page=107]{assets/image-packs/appendix/recon_main.pdf} & \includegraphics[width=\figcw,page=104]{assets/image-packs/appendix/recon_main.pdf} \\
\raisebox{0.5\figcw}{\rotatebox[origin=c]{90}{\tiny\shortstack{17422\\front}}} & \includegraphics[width=\figcw,page=85]{assets/image-packs/appendix/recon_main.pdf} & \includegraphics[width=\figcw,page=87]{assets/image-packs/appendix/recon_main.pdf} & \includegraphics[width=\figcw,page=86]{assets/image-packs/appendix/recon_main.pdf} & \includegraphics[width=\figcw,page=96]{assets/image-packs/appendix/recon_main.pdf} & \includegraphics[width=\figcw,page=95]{assets/image-packs/appendix/recon_main.pdf} & \includegraphics[width=\figcw,page=82]{assets/image-packs/appendix/recon_main.pdf} & \includegraphics[width=\figcw,page=81]{assets/image-packs/appendix/recon_main.pdf} & \includegraphics[width=\figcw,page=84]{assets/image-packs/appendix/recon_main.pdf} & \includegraphics[width=\figcw,page=83]{assets/image-packs/appendix/recon_main.pdf} & \includegraphics[width=\figcw,page=90]{assets/image-packs/appendix/recon_main.pdf} & \includegraphics[width=\figcw,page=89]{assets/image-packs/appendix/recon_main.pdf} & \includegraphics[width=\figcw,page=93]{assets/image-packs/appendix/recon_main.pdf} & \includegraphics[width=\figcw,page=92]{assets/image-packs/appendix/recon_main.pdf} & \includegraphics[width=\figcw,page=94]{assets/image-packs/appendix/recon_main.pdf} & \includegraphics[width=\figcw,page=91]{assets/image-packs/appendix/recon_main.pdf} & \includegraphics[width=\figcw,page=88]{assets/image-packs/appendix/recon_main.pdf} \\
\raisebox{0.5\figcw}{\rotatebox[origin=c]{90}{\tiny\shortstack{17422\\back}}} & \includegraphics[width=\figcw,page=69]{assets/image-packs/appendix/recon_main.pdf} & \includegraphics[width=\figcw,page=71]{assets/image-packs/appendix/recon_main.pdf} & \includegraphics[width=\figcw,page=70]{assets/image-packs/appendix/recon_main.pdf} & \includegraphics[width=\figcw,page=80]{assets/image-packs/appendix/recon_main.pdf} & \includegraphics[width=\figcw,page=79]{assets/image-packs/appendix/recon_main.pdf} & \includegraphics[width=\figcw,page=66]{assets/image-packs/appendix/recon_main.pdf} & \includegraphics[width=\figcw,page=65]{assets/image-packs/appendix/recon_main.pdf} & \includegraphics[width=\figcw,page=68]{assets/image-packs/appendix/recon_main.pdf} & \includegraphics[width=\figcw,page=67]{assets/image-packs/appendix/recon_main.pdf} & \includegraphics[width=\figcw,page=74]{assets/image-packs/appendix/recon_main.pdf} & \includegraphics[width=\figcw,page=73]{assets/image-packs/appendix/recon_main.pdf} & \includegraphics[width=\figcw,page=77]{assets/image-packs/appendix/recon_main.pdf} & \includegraphics[width=\figcw,page=76]{assets/image-packs/appendix/recon_main.pdf} & \includegraphics[width=\figcw,page=78]{assets/image-packs/appendix/recon_main.pdf} & \includegraphics[width=\figcw,page=75]{assets/image-packs/appendix/recon_main.pdf} & \includegraphics[width=\figcw,page=72]{assets/image-packs/appendix/recon_main.pdf} \\
\raisebox{0.5\figcw}{\rotatebox[origin=c]{90}{\tiny\shortstack{17400\\front}}} & \includegraphics[width=\figcw,page=21]{assets/image-packs/appendix/recon_main.pdf} & \includegraphics[width=\figcw,page=23]{assets/image-packs/appendix/recon_main.pdf} & \includegraphics[width=\figcw,page=22]{assets/image-packs/appendix/recon_main.pdf} & \includegraphics[width=\figcw,page=32]{assets/image-packs/appendix/recon_main.pdf} & \includegraphics[width=\figcw,page=31]{assets/image-packs/appendix/recon_main.pdf} & \includegraphics[width=\figcw,page=18]{assets/image-packs/appendix/recon_main.pdf} & \includegraphics[width=\figcw,page=17]{assets/image-packs/appendix/recon_main.pdf} & \includegraphics[width=\figcw,page=20]{assets/image-packs/appendix/recon_main.pdf} & \includegraphics[width=\figcw,page=19]{assets/image-packs/appendix/recon_main.pdf} & \includegraphics[width=\figcw,page=26]{assets/image-packs/appendix/recon_main.pdf} & \includegraphics[width=\figcw,page=25]{assets/image-packs/appendix/recon_main.pdf} & \includegraphics[width=\figcw,page=29]{assets/image-packs/appendix/recon_main.pdf} & \includegraphics[width=\figcw,page=28]{assets/image-packs/appendix/recon_main.pdf} & \includegraphics[width=\figcw,page=30]{assets/image-packs/appendix/recon_main.pdf} & \includegraphics[width=\figcw,page=27]{assets/image-packs/appendix/recon_main.pdf} & \includegraphics[width=\figcw,page=24]{assets/image-packs/appendix/recon_main.pdf} \\
\raisebox{0.5\figcw}{\rotatebox[origin=c]{90}{\tiny\shortstack{17400\\back}}} & \includegraphics[width=\figcw,page=5]{assets/image-packs/appendix/recon_main.pdf} & \includegraphics[width=\figcw,page=7]{assets/image-packs/appendix/recon_main.pdf} & \includegraphics[width=\figcw,page=6]{assets/image-packs/appendix/recon_main.pdf} & \includegraphics[width=\figcw,page=16]{assets/image-packs/appendix/recon_main.pdf} & \includegraphics[width=\figcw,page=15]{assets/image-packs/appendix/recon_main.pdf} & \includegraphics[width=\figcw,page=2]{assets/image-packs/appendix/recon_main.pdf} & \includegraphics[width=\figcw,page=1]{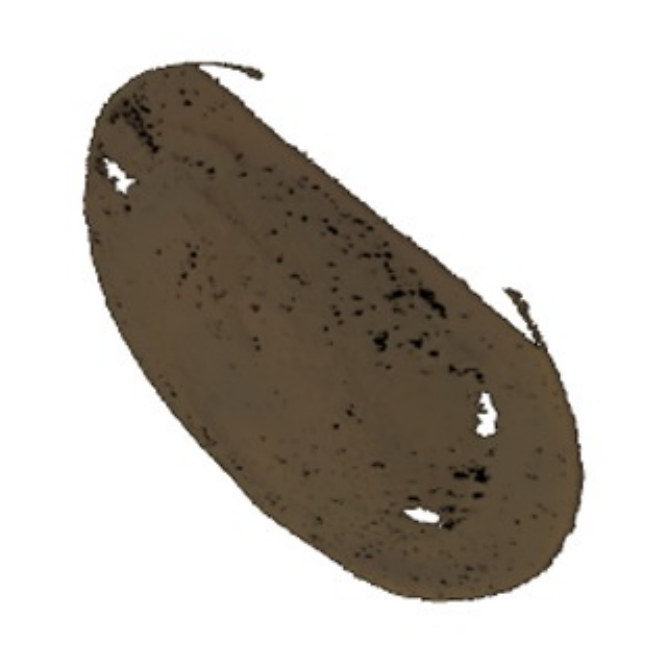} & \includegraphics[width=\figcw,page=4]{assets/image-packs/appendix/recon_main.pdf} & \includegraphics[width=\figcw,page=3]{assets/image-packs/appendix/recon_main.pdf} & \includegraphics[width=\figcw,page=10]{assets/image-packs/appendix/recon_main.pdf} & \includegraphics[width=\figcw,page=9]{assets/image-packs/appendix/recon_main.pdf} & \includegraphics[width=\figcw,page=13]{assets/image-packs/appendix/recon_main.pdf} & \includegraphics[width=\figcw,page=12]{assets/image-packs/appendix/recon_main.pdf} & \includegraphics[width=\figcw,page=14]{assets/image-packs/appendix/recon_main.pdf} & \includegraphics[width=\figcw,page=11]{assets/image-packs/appendix/recon_main.pdf} & \includegraphics[width=\figcw,page=8]{assets/image-packs/appendix/recon_main.pdf} \\
\end{tabular}
\caption{Textured renders}
\label{fig:recon-main}
\end{subfigure}

\par\vspace{3pt}
\begin{subfigure}{0.93\linewidth}
\centering
\setlength{\tabcolsep}{0.5pt}
\renewcommand{\arraystretch}{0.4}
\setlength{\figcw}{\dimexpr(\linewidth-18pt)/16-1pt\relax}
\begin{tabular}{ccccccccccccccccc}
 & \multicolumn{2}{c}{\scriptsize Input / target} & \multicolumn{1}{c}{\scriptsize Reference} & \multicolumn{2}{c}{\scriptsize \ours{}} & \multicolumn{6}{c}{\scriptsize Other video generators} & \multicolumn{2}{c}{\scriptsize Image $\rightarrow$ 3D} & \multicolumn{3}{c}{\scriptsize 3D completion} \\[-1pt]
\cmidrule(lr){2-3}\cmidrule(lr){4-4}\cmidrule(lr){5-6}\cmidrule(lr){7-12}\cmidrule(lr){13-14}\cmidrule(lr){15-17}
 & \parbox[b]{\figcw}{\centering\tiny Damaged\\input} & \parbox[b]{\figcw}{\centering\tiny GT\\complete} & \parbox[b]{\figcw}{\centering\tiny GT video\\+ \liftname{}} & \parbox[b]{\figcw}{\centering\tiny \liftname{} (Poisson)} & \parbox[b]{\figcw}{\centering\tiny \liftname{} (2DGS)} & \parbox[b]{\figcw}{\centering\tiny \cogvideoheader{2B}\\+ \liftname{}} & \parbox[b]{\figcw}{\centering\tiny \cogvideoheader{2B}\\NeuS2} & \parbox[b]{\figcw}{\centering\tiny \cogvideoheader{5B}\\+ \liftname{}} & \parbox[b]{\figcw}{\centering\tiny \cogvideoheader{5B}\\NeuS2} & \parbox[b]{\figcw}{\centering\tiny MiniMax-H3 (depth)\\+ \liftname{}} & \parbox[b]{\figcw}{\centering\tiny MiniMax-H3 (depth)\\NeuS2} & \parbox[b]{\figcw}{\centering\tiny TRELLIS\\front} & \parbox[b]{\figcw}{\centering\tiny TRELLIS\\back} & \parbox[b]{\figcw}{\centering\tiny UniCo} & \parbox[b]{\figcw}{\centering\tiny SDFusion\\+ region} & \parbox[b]{\figcw}{\centering\tiny LaS-Comp\\image} \\[1pt]
\raisebox{0.540625\figcw}{\rotatebox[origin=c]{90}{\tiny\shortstack{17403-1\\front}}} & \includegraphics[width=\figcw,page=53]{assets/image-packs/appendix/recon_main_zones.pdf} & \includegraphics[width=\figcw,page=55]{assets/image-packs/appendix/recon_main_zones.pdf} & \includegraphics[width=\figcw,page=54]{assets/image-packs/appendix/recon_main_zones.pdf} & \includegraphics[width=\figcw,page=64]{assets/image-packs/appendix/recon_main_zones.pdf} & \includegraphics[width=\figcw,page=63]{assets/image-packs/appendix/recon_main_zones.pdf} & \includegraphics[width=\figcw,page=50]{assets/image-packs/appendix/recon_main_zones.pdf} & \includegraphics[width=\figcw,page=49]{assets/image-packs/appendix/recon_main_zones.pdf} & \includegraphics[width=\figcw,page=52]{assets/image-packs/appendix/recon_main_zones.pdf} & \includegraphics[width=\figcw,page=51]{assets/image-packs/appendix/recon_main_zones.pdf} & \includegraphics[width=\figcw,page=58]{assets/image-packs/appendix/recon_main_zones.pdf} & \includegraphics[width=\figcw,page=57]{assets/image-packs/appendix/recon_main_zones.pdf} & \includegraphics[width=\figcw,page=61]{assets/image-packs/appendix/recon_main_zones.pdf} & \includegraphics[width=\figcw,page=60]{assets/image-packs/appendix/recon_main_zones.pdf} & \includegraphics[width=\figcw,page=62]{assets/image-packs/appendix/recon_main_zones.pdf} & \includegraphics[width=\figcw,page=59]{assets/image-packs/appendix/recon_main_zones.pdf} & \includegraphics[width=\figcw,page=56]{assets/image-packs/appendix/recon_main_zones.pdf} \\
\raisebox{0.540625\figcw}{\rotatebox[origin=c]{90}{\tiny\shortstack{17403-1\\back}}} & \includegraphics[width=\figcw,page=37]{assets/image-packs/appendix/recon_main_zones.pdf} & \includegraphics[width=\figcw,page=39]{assets/image-packs/appendix/recon_main_zones.pdf} & \includegraphics[width=\figcw,page=38]{assets/image-packs/appendix/recon_main_zones.pdf} & \includegraphics[width=\figcw,page=48]{assets/image-packs/appendix/recon_main_zones.pdf} & \includegraphics[width=\figcw,page=47]{assets/image-packs/appendix/recon_main_zones.pdf} & \includegraphics[width=\figcw,page=34]{assets/image-packs/appendix/recon_main_zones.pdf} & \includegraphics[width=\figcw,page=33]{assets/image-packs/appendix/recon_main_zones.pdf} & \includegraphics[width=\figcw,page=36]{assets/image-packs/appendix/recon_main_zones.pdf} & \includegraphics[width=\figcw,page=35]{assets/image-packs/appendix/recon_main_zones.pdf} & \includegraphics[width=\figcw,page=42]{assets/image-packs/appendix/recon_main_zones.pdf} & \includegraphics[width=\figcw,page=41]{assets/image-packs/appendix/recon_main_zones.pdf} & \includegraphics[width=\figcw,page=45]{assets/image-packs/appendix/recon_main_zones.pdf} & \includegraphics[width=\figcw,page=44]{assets/image-packs/appendix/recon_main_zones.pdf} & \includegraphics[width=\figcw,page=46]{assets/image-packs/appendix/recon_main_zones.pdf} & \includegraphics[width=\figcw,page=43]{assets/image-packs/appendix/recon_main_zones.pdf} & \includegraphics[width=\figcw,page=40]{assets/image-packs/appendix/recon_main_zones.pdf} \\
\raisebox{0.540625\figcw}{\rotatebox[origin=c]{90}{\tiny\shortstack{17455\\front}}} & \includegraphics[width=\figcw,page=117]{assets/image-packs/appendix/recon_main_zones.pdf} & \includegraphics[width=\figcw,page=119]{assets/image-packs/appendix/recon_main_zones.pdf} & \includegraphics[width=\figcw,page=118]{assets/image-packs/appendix/recon_main_zones.pdf} & \includegraphics[width=\figcw,page=128]{assets/image-packs/appendix/recon_main_zones.pdf} & \includegraphics[width=\figcw,page=127]{assets/image-packs/appendix/recon_main_zones.pdf} & \includegraphics[width=\figcw,page=114]{assets/image-packs/appendix/recon_main_zones.pdf} & \includegraphics[width=\figcw,page=113]{assets/image-packs/appendix/recon_main_zones.pdf} & \includegraphics[width=\figcw,page=116]{assets/image-packs/appendix/recon_main_zones.pdf} & \includegraphics[width=\figcw,page=115]{assets/image-packs/appendix/recon_main_zones.pdf} & \includegraphics[width=\figcw,page=122]{assets/image-packs/appendix/recon_main_zones.pdf} & \includegraphics[width=\figcw,page=121]{assets/image-packs/appendix/recon_main_zones.pdf} & \includegraphics[width=\figcw,page=125]{assets/image-packs/appendix/recon_main_zones.pdf} & \includegraphics[width=\figcw,page=124]{assets/image-packs/appendix/recon_main_zones.pdf} & \includegraphics[width=\figcw,page=126]{assets/image-packs/appendix/recon_main_zones.pdf} & \includegraphics[width=\figcw,page=123]{assets/image-packs/appendix/recon_main_zones.pdf} & \includegraphics[width=\figcw,page=120]{assets/image-packs/appendix/recon_main_zones.pdf} \\
\raisebox{0.540625\figcw}{\rotatebox[origin=c]{90}{\tiny\shortstack{17455\\back}}} & \includegraphics[width=\figcw,page=101]{assets/image-packs/appendix/recon_main_zones.pdf} & \includegraphics[width=\figcw,page=103]{assets/image-packs/appendix/recon_main_zones.pdf} & \includegraphics[width=\figcw,page=102]{assets/image-packs/appendix/recon_main_zones.pdf} & \includegraphics[width=\figcw,page=112]{assets/image-packs/appendix/recon_main_zones.pdf} & \includegraphics[width=\figcw,page=111]{assets/image-packs/appendix/recon_main_zones.pdf} & \includegraphics[width=\figcw,page=98]{assets/image-packs/appendix/recon_main_zones.pdf} & \includegraphics[width=\figcw,page=97]{assets/image-packs/appendix/recon_main_zones.pdf} & \includegraphics[width=\figcw,page=100]{assets/image-packs/appendix/recon_main_zones.pdf} & \includegraphics[width=\figcw,page=99]{assets/image-packs/appendix/recon_main_zones.pdf} & \includegraphics[width=\figcw,page=106]{assets/image-packs/appendix/recon_main_zones.pdf} & \includegraphics[width=\figcw,page=105]{assets/image-packs/appendix/recon_main_zones.pdf} & \includegraphics[width=\figcw,page=109]{assets/image-packs/appendix/recon_main_zones.pdf} & \includegraphics[width=\figcw,page=108]{assets/image-packs/appendix/recon_main_zones.pdf} & \includegraphics[width=\figcw,page=110]{assets/image-packs/appendix/recon_main_zones.pdf} & \includegraphics[width=\figcw,page=107]{assets/image-packs/appendix/recon_main_zones.pdf} & \includegraphics[width=\figcw,page=104]{assets/image-packs/appendix/recon_main_zones.pdf} \\
\raisebox{0.540625\figcw}{\rotatebox[origin=c]{90}{\tiny\shortstack{17422\\front}}} & \includegraphics[width=\figcw,page=85]{assets/image-packs/appendix/recon_main_zones.pdf} & \includegraphics[width=\figcw,page=87]{assets/image-packs/appendix/recon_main_zones.pdf} & \includegraphics[width=\figcw,page=86]{assets/image-packs/appendix/recon_main_zones.pdf} & \includegraphics[width=\figcw,page=96]{assets/image-packs/appendix/recon_main_zones.pdf} & \includegraphics[width=\figcw,page=95]{assets/image-packs/appendix/recon_main_zones.pdf} & \includegraphics[width=\figcw,page=82]{assets/image-packs/appendix/recon_main_zones.pdf} & \includegraphics[width=\figcw,page=81]{assets/image-packs/appendix/recon_main_zones.pdf} & \includegraphics[width=\figcw,page=84]{assets/image-packs/appendix/recon_main_zones.pdf} & \includegraphics[width=\figcw,page=83]{assets/image-packs/appendix/recon_main_zones.pdf} & \includegraphics[width=\figcw,page=90]{assets/image-packs/appendix/recon_main_zones.pdf} & \includegraphics[width=\figcw,page=89]{assets/image-packs/appendix/recon_main_zones.pdf} & \includegraphics[width=\figcw,page=93]{assets/image-packs/appendix/recon_main_zones.pdf} & \includegraphics[width=\figcw,page=92]{assets/image-packs/appendix/recon_main_zones.pdf} & \includegraphics[width=\figcw,page=94]{assets/image-packs/appendix/recon_main_zones.pdf} & \includegraphics[width=\figcw,page=91]{assets/image-packs/appendix/recon_main_zones.pdf} & \includegraphics[width=\figcw,page=88]{assets/image-packs/appendix/recon_main_zones.pdf} \\
\raisebox{0.540625\figcw}{\rotatebox[origin=c]{90}{\tiny\shortstack{17422\\back}}} & \includegraphics[width=\figcw,page=69]{assets/image-packs/appendix/recon_main_zones.pdf} & \includegraphics[width=\figcw,page=71]{assets/image-packs/appendix/recon_main_zones.pdf} & \includegraphics[width=\figcw,page=70]{assets/image-packs/appendix/recon_main_zones.pdf} & \includegraphics[width=\figcw,page=80]{assets/image-packs/appendix/recon_main_zones.pdf} & \includegraphics[width=\figcw,page=79]{assets/image-packs/appendix/recon_main_zones.pdf} & \includegraphics[width=\figcw,page=66]{assets/image-packs/appendix/recon_main_zones.pdf} & \includegraphics[width=\figcw,page=65]{assets/image-packs/appendix/recon_main_zones.pdf} & \includegraphics[width=\figcw,page=68]{assets/image-packs/appendix/recon_main_zones.pdf} & \includegraphics[width=\figcw,page=67]{assets/image-packs/appendix/recon_main_zones.pdf} & \includegraphics[width=\figcw,page=74]{assets/image-packs/appendix/recon_main_zones.pdf} & \includegraphics[width=\figcw,page=73]{assets/image-packs/appendix/recon_main_zones.pdf} & \includegraphics[width=\figcw,page=77]{assets/image-packs/appendix/recon_main_zones.pdf} & \includegraphics[width=\figcw,page=76]{assets/image-packs/appendix/recon_main_zones.pdf} & \includegraphics[width=\figcw,page=78]{assets/image-packs/appendix/recon_main_zones.pdf} & \includegraphics[width=\figcw,page=75]{assets/image-packs/appendix/recon_main_zones.pdf} & \includegraphics[width=\figcw,page=72]{assets/image-packs/appendix/recon_main_zones.pdf} \\
\raisebox{0.540625\figcw}{\rotatebox[origin=c]{90}{\tiny\shortstack{17400\\front}}} & \includegraphics[width=\figcw,page=21]{assets/image-packs/appendix/recon_main_zones.pdf} & \includegraphics[width=\figcw,page=23]{assets/image-packs/appendix/recon_main_zones.pdf} & \includegraphics[width=\figcw,page=22]{assets/image-packs/appendix/recon_main_zones.pdf} & \includegraphics[width=\figcw,page=32]{assets/image-packs/appendix/recon_main_zones.pdf} & \includegraphics[width=\figcw,page=31]{assets/image-packs/appendix/recon_main_zones.pdf} & \includegraphics[width=\figcw,page=18]{assets/image-packs/appendix/recon_main_zones.pdf} & \includegraphics[width=\figcw,page=17]{assets/image-packs/appendix/recon_main_zones.pdf} & \includegraphics[width=\figcw,page=20]{assets/image-packs/appendix/recon_main_zones.pdf} & \includegraphics[width=\figcw,page=19]{assets/image-packs/appendix/recon_main_zones.pdf} & \includegraphics[width=\figcw,page=26]{assets/image-packs/appendix/recon_main_zones.pdf} & \includegraphics[width=\figcw,page=25]{assets/image-packs/appendix/recon_main_zones.pdf} & \includegraphics[width=\figcw,page=29]{assets/image-packs/appendix/recon_main_zones.pdf} & \includegraphics[width=\figcw,page=28]{assets/image-packs/appendix/recon_main_zones.pdf} & \includegraphics[width=\figcw,page=30]{assets/image-packs/appendix/recon_main_zones.pdf} & \includegraphics[width=\figcw,page=27]{assets/image-packs/appendix/recon_main_zones.pdf} & \includegraphics[width=\figcw,page=24]{assets/image-packs/appendix/recon_main_zones.pdf} \\
\raisebox{0.540625\figcw}{\rotatebox[origin=c]{90}{\tiny\shortstack{17400\\back}}} & \includegraphics[width=\figcw,page=5]{assets/image-packs/appendix/recon_main_zones.pdf} & \includegraphics[width=\figcw,page=7]{assets/image-packs/appendix/recon_main_zones.pdf} & \includegraphics[width=\figcw,page=6]{assets/image-packs/appendix/recon_main_zones.pdf} & \includegraphics[width=\figcw,page=16]{assets/image-packs/appendix/recon_main_zones.pdf} & \includegraphics[width=\figcw,page=15]{assets/image-packs/appendix/recon_main_zones.pdf} & \includegraphics[width=\figcw,page=2]{assets/image-packs/appendix/recon_main_zones.pdf} & \includegraphics[width=\figcw,page=1]{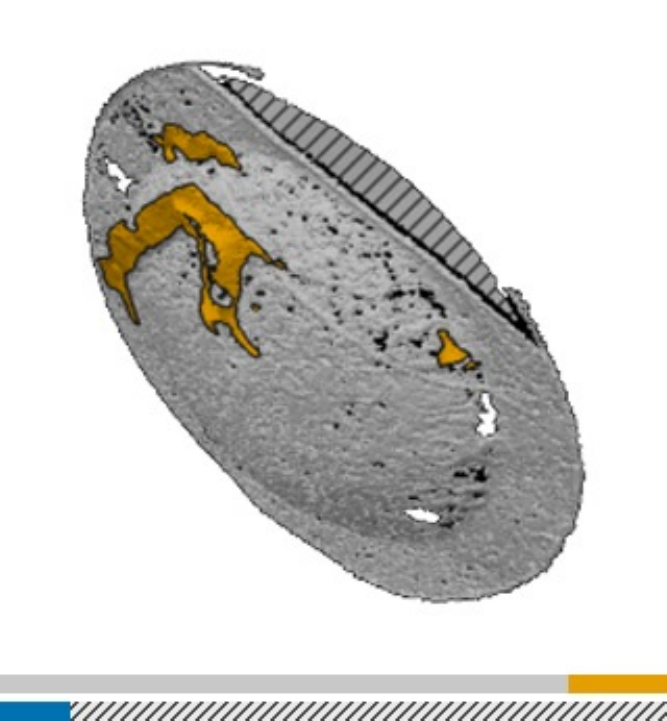} & \includegraphics[width=\figcw,page=4]{assets/image-packs/appendix/recon_main_zones.pdf} & \includegraphics[width=\figcw,page=3]{assets/image-packs/appendix/recon_main_zones.pdf} & \includegraphics[width=\figcw,page=10]{assets/image-packs/appendix/recon_main_zones.pdf} & \includegraphics[width=\figcw,page=9]{assets/image-packs/appendix/recon_main_zones.pdf} & \includegraphics[width=\figcw,page=13]{assets/image-packs/appendix/recon_main_zones.pdf} & \includegraphics[width=\figcw,page=12]{assets/image-packs/appendix/recon_main_zones.pdf} & \includegraphics[width=\figcw,page=14]{assets/image-packs/appendix/recon_main_zones.pdf} & \includegraphics[width=\figcw,page=11]{assets/image-packs/appendix/recon_main_zones.pdf} & \includegraphics[width=\figcw,page=8]{assets/image-packs/appendix/recon_main_zones.pdf} \\
\end{tabular}
\caption{Surface by region}
\label{fig:recon-main-zones}
\end{subfigure}

\caption{\textbf{Pipeline comparison -- Textured renders and surface by region.} (a) Front and back view of each result, one object per row pair; first columns: damaged input and GT. 3D completion results are grey (no color). (b) Shapes only, front and back view, one object per row pair; colors from the GT-defined evaluation regions at 1\% of the diagonal (not available to any method). \textcolor[HTML]{C8C8C8}{\rule{3mm}{1.3ex}}~intact region $\Oint$ kept (copy, R1); \textcolor[HTML]{0072B2}{\rule{3mm}{1.3ex}}~missing region $\Omiss$ filled (fill, R2); \textcolor[HTML]{E69F00}{\rule{3mm}{1.3ex}}~invented surface $\Oinv$, off the true shape (R3); \hatchswatch~missing region $\Omiss$ left open. Bars: share of the method surface in each color, and share of $\Omiss$ filled (solid) or left open (hatched).}
\label{fig:recon-pair}
\end{figure}

Complementing Sec.~\ref{sec:main_comparison} (\textbf{Q1}), Fig.~\ref{fig:video-main} and Fig.~\ref{fig:recon-pair} compare the frameworks end to end on \textbf{R1--R3}, and \cref{tab:damage_states} breaks our framework down by damage family.

\paragraph{Full-pipeline advantages.}
Viewed as a complete workflow, each alternative framework falls short on at least one requirement \textbf{R1--R4} (Fig.~\ref{fig:recon-pair}, Tab.~\ref{tab:main}):

\begin{itemize}
    \item \emph{Image-to-3D} (Qwen-Edit $\rightarrow$ TRELLIS) infers the full object from one view, losing scan alignment and overwriting over half of $\Omega_{\text{int}}$ (Copy $38.41$--$41.51\%$, \textbf{R1}) with heavy invented geometry ($\text{P@1\%}$ $28.46$--$32.16\%$, \textbf{R3}).
    \item \emph{3D-native completion} either loses fine relief and intact surfaces (UniCo $\rightarrow$ PrimFit, SDFusion: Copy $45.56\%$, $34.40\%$) or remains incomplete as a restoration pipeline: LaS-Comp has the highest strict Fill ($\text{R@1\%}$ $74.08$--$78.09\%$), yet outputs untextured meshes (Fig.~\ref{fig:recon-main}, \textbf{R2}), alters intact regions more than ours (Copy $73.70$--$88.86\%$ \vs $96.37\%$, \textbf{R1}), and invents more off-shape surface under text guidance ($\text{P@1\%}$ $58.88\%$ \vs $74.93\%$, \textbf{R3}).
    \item \emph{Other video-to-3D baselines} break down in Stage~1 (Fig.~\ref{fig:video-main}, Tab.~\ref{tab:video}): CogVideoX-2B/5B redraw the artifact ($91.15$--$91.52\%$ overfill); DA3 also fails on one CogVideoX-2B video, while MiniMax-H3 leaves most missing parts unfilled ($34.63\%$ filled \vs $70.81\%$ for ours; $\text{R@1\%}$ $17.45\%$ with EA-Lift).
\end{itemize}
By coupling text-guided, scan-conditioned video restoration (Stage~1, \textbf{R4}) with anchored lifting (Stage~2), ArchaeoRestore resolves these trade-offs: it achieves the highest intact fidelity ($\text{Copy}$ $96.37\%$, $\text{PSNR}_{\text{int}}$ $28.31$~dB; \textbf{R1}), the best textured fill quality ($\text{PSNR}_{\text{shape}}$ $22.90$~dB, $\text{LPIPS}_{\text{shape}}$ $0.221$) and 2D-to-3D survival ($43.27\%$; \textbf{R2}), and strong minimal intervention ($\text{P@1\%}$ $74.93\%$; \textbf{R3}).

\paragraph{By damage family.}
In \cref{tab:damage_states}, EA-Lift preserves $\Omega_{\text{int}}$ across every family (Copy $94.63$--$97.22\%$ \vs $81.84$--$90.53\%$ for other lifting methods). Where shape is missing (\emph{compositional} and \emph{structural}), ArchaeoRestore (Poisson) more than doubles strict Fill over the damaged-video reference ($26.87\% \rightarrow 61.59\%$ and $17.08\% \rightarrow 54.93\%$) and raises $\text{PSNR}_{\text{dmg}}$ ($20.94 \rightarrow 23.19$~dB and $18.45 \rightarrow 20.91$~dB). On \emph{surface} and \emph{texture} damage with no missing shape, the unrestored reference retains higher $\text{PSNR}_{\text{dmg}}$ ($24.69$ / $25.87$~dB \vs $23.27$ / $22.85$~dB), as the generator's slight color shift outweighs mild degradation.

\subsection{Additional Results: \complift{}}
\label{sec:suppl_lifting}

\begin{figure}[!htbp]
\centering
\renewcommand{\thefigure}{8}
\captionsetup[subfigure]{labelformat=empty} \renewcommand{\thesubfigure}{}
\begin{subfigure}{0.84\linewidth}
\centering
\setlength{\tabcolsep}{0.5pt}
\renewcommand{\arraystretch}{0.4}
\setlength{\figcw}{\dimexpr(\linewidth-18pt)/8-1pt\relax}
\begin{adjustbox}{max width=\linewidth}
\begin{tabular}{ccccccccc}
 & \multicolumn{2}{c}{\scriptsize Input / target} & \multicolumn{1}{c}{\scriptsize Reference} & \multicolumn{1}{c}{\scriptsize NeuS2} & \multicolumn{1}{c}{\scriptsize DepthFusion} & \multicolumn{1}{c}{\scriptsize MonoSDF-NeuS2} & \multicolumn{2}{c}{\scriptsize \liftname{} (ours)} \\[-1pt]
\cmidrule(lr){2-3}\cmidrule(lr){4-4}\cmidrule(lr){5-5}\cmidrule(lr){6-6}\cmidrule(lr){7-7}\cmidrule(lr){8-9}
 & \parbox[b]{\figcw}{\centering\tiny Damaged\\input} & \parbox[b]{\figcw}{\centering\tiny GT\\complete} & \parbox[b]{\figcw}{\centering\tiny GT video\\+ \liftname{}} & \parbox[b]{\figcw}{\centering\tiny NeuS2} & \parbox[b]{\figcw}{\centering\tiny DepthFusion\\(anchored)} & \parbox[b]{\figcw}{\centering\tiny MonoSDF-NeuS2\\(anchored)} & \parbox[b]{\figcw}{\centering\tiny \liftname{} (Poisson)} & \parbox[b]{\figcw}{\centering\tiny \liftname{} (2DGS)} \\[1pt]
\raisebox{0.5\figcw}{\rotatebox[origin=c]{90}{\tiny\shortstack{17403-1\\front}}} & \includegraphics[width=\figcw,page=9]{assets/image-packs/appendix/recon_ablation.pdf} & \includegraphics[width=\figcw,page=11]{assets/image-packs/appendix/recon_ablation.pdf} & \includegraphics[width=\figcw,page=10]{assets/image-packs/appendix/recon_ablation.pdf} & \includegraphics[width=\figcw,page=12]{assets/image-packs/appendix/recon_ablation.pdf} & \includegraphics[width=\figcw,page=13]{assets/image-packs/appendix/recon_ablation.pdf} & \includegraphics[width=\figcw,page=14]{assets/image-packs/appendix/recon_ablation.pdf} & \includegraphics[width=\figcw,page=16]{assets/image-packs/appendix/recon_ablation.pdf} & \includegraphics[width=\figcw,page=15]{assets/image-packs/appendix/recon_ablation.pdf} \\
\raisebox{0.5\figcw}{\rotatebox[origin=c]{90}{\tiny\shortstack{17403-1\\back}}} & \includegraphics[width=\figcw,page=1]{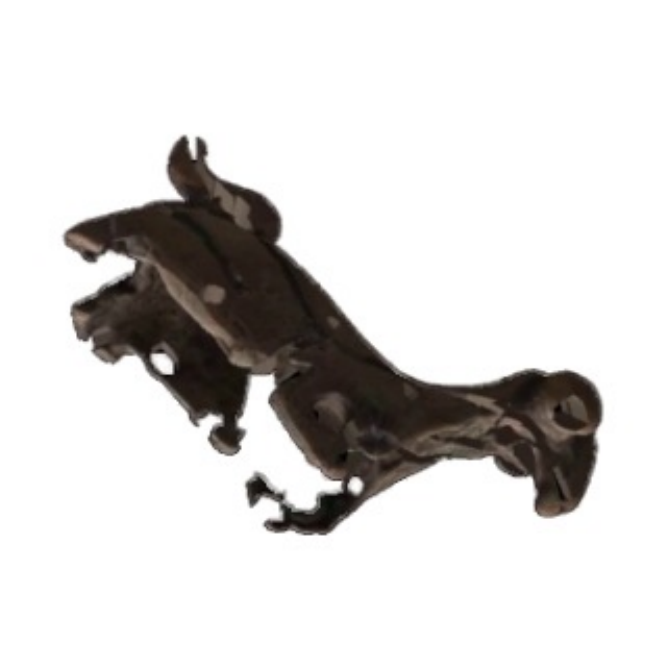} & \includegraphics[width=\figcw,page=3]{assets/image-packs/appendix/recon_ablation.pdf} & \includegraphics[width=\figcw,page=2]{assets/image-packs/appendix/recon_ablation.pdf} & \includegraphics[width=\figcw,page=4]{assets/image-packs/appendix/recon_ablation.pdf} & \includegraphics[width=\figcw,page=5]{assets/image-packs/appendix/recon_ablation.pdf} & \includegraphics[width=\figcw,page=6]{assets/image-packs/appendix/recon_ablation.pdf} & \includegraphics[width=\figcw,page=8]{assets/image-packs/appendix/recon_ablation.pdf} & \includegraphics[width=\figcw,page=7]{assets/image-packs/appendix/recon_ablation.pdf} \\
\raisebox{0.5\figcw}{\rotatebox[origin=c]{90}{\tiny\shortstack{17455\\front}}} & \includegraphics[width=\figcw,page=25]{assets/image-packs/appendix/recon_ablation.pdf} & \includegraphics[width=\figcw,page=27]{assets/image-packs/appendix/recon_ablation.pdf} & \includegraphics[width=\figcw,page=26]{assets/image-packs/appendix/recon_ablation.pdf} & \includegraphics[width=\figcw,page=28]{assets/image-packs/appendix/recon_ablation.pdf} & \includegraphics[width=\figcw,page=29]{assets/image-packs/appendix/recon_ablation.pdf} & \includegraphics[width=\figcw,page=30]{assets/image-packs/appendix/recon_ablation.pdf} & \includegraphics[width=\figcw,page=32]{assets/image-packs/appendix/recon_ablation.pdf} & \includegraphics[width=\figcw,page=31]{assets/image-packs/appendix/recon_ablation.pdf} \\
\raisebox{0.5\figcw}{\rotatebox[origin=c]{90}{\tiny\shortstack{17455\\back}}} & \includegraphics[width=\figcw,page=17]{assets/image-packs/appendix/recon_ablation.pdf} & \includegraphics[width=\figcw,page=19]{assets/image-packs/appendix/recon_ablation.pdf} & \includegraphics[width=\figcw,page=18]{assets/image-packs/appendix/recon_ablation.pdf} & \includegraphics[width=\figcw,page=20]{assets/image-packs/appendix/recon_ablation.pdf} & \includegraphics[width=\figcw,page=21]{assets/image-packs/appendix/recon_ablation.pdf} & \includegraphics[width=\figcw,page=22]{assets/image-packs/appendix/recon_ablation.pdf} & \includegraphics[width=\figcw,page=24]{assets/image-packs/appendix/recon_ablation.pdf} & \includegraphics[width=\figcw,page=23]{assets/image-packs/appendix/recon_ablation.pdf} \\
\end{tabular}
\end{adjustbox}
\caption{Textured renders}
\label{fig:recon-ablation}
\end{subfigure}

\caption{\textbf{Lifting comparison - Textured renders.} Front and back view; one column per lifting method.} 
\label{fig:lift-pair} 
\end{figure}

Complementing Sec.~\ref{sec:video_to_3d_loss} (\textbf{Q2}), Fig.~\ref{fig:lift-pair} and Fig.~\ref{fig:lift-pair-zones} visualizes the 3D reconstructions and region-wise surface distributions of all lifting methods in Tab.~\ref{tab:recon_baselines} on the exact same Stage~1 video $V_{\text{gen}}$.

\begin{itemize}
    \item \emph{Resolving the \textbf{R1--R3} trade-off in Stage~2.} Without non-rigid depth alignment and scan-preserving post-merge, competing lifting methods force a compromise. NeuS2 fits an SDF directly to the composited colors, introducing spurious surface off the true shape (Tab.~\ref{tab:recon_baselines}, \textbf{R3}), losing intact geometry (\textbf{R1}), and has a lower fill survival. Even when supplied with the same scale-aligned scan depth, DepthFusion (anchored) rejects inconsistent predictions, leaving missing regions open (Fig.~\ref{fig:lift-pair-zones} \textbf{R2}) and degrading re-render quality. MonoSDF-NeuS2 (anchored) fits through them at the cost of the lowest intact fidelity and a rough seam.
    \item \emph{Advantages and robustness of EA-Lift.} By anchoring per-frame depths to $M_{\text{dmg}}$ via non-rigid alignment and merging only the inferred fill surface, EA-Lift (Poisson) achieves the best overall balance on the same video (Tab.~\ref{tab:recon_baselines}): the highest Copy ($96.37\%$, \textbf{R1}), highest $\text{P@1\%}$ ($74.93\%$, \textbf{R3}), best seam consistency ($\text{NC}_{\text{seam}}$ $0.827$, \textbf{R2}), best $\text{LPIPS}_{\text{shape}}$ ($0.221$), and highest 2D-to-3D survival ($43.27\%$) while matching NeuS2's strict Fill. Visually, Fig.~\ref{fig:lift-pair} and Fig.~\ref{fig:lift-pair-zones} show textured completions dominated by preserved intact surface (grey) and filled missing shape (blue). Replacing Poisson with 2DGS yields comparable 3D geometry and higher re-render PSNR, showing that EA-Lift performs 3D geometry and re-render quality consistently across both Poisson and 2DGS reconstructions.
\end{itemize}

\subsection{Held-Out Artifacts}
\label{sec:held_out}

Tabs.~9--12 and Fig.~\ref{fig:test-recon-pair} and Fig.~\ref{fig:test-lift-pair} repeat the full-pipeline, lifting, and damage-family evaluations on $64$ samples from $8$ held-out test objects during Stage~1 training.

\noindent{\bf Stage~1 transfers cleanly to unseen objects.} As shown in Tab.~10, our video generator generalizes, it fills $77.04\%$ of the missing silhouette, and all four video metrics match or improve on the main-set results. By contrast, CogVideoX-2B/5B still overfill $88.61$--$88.92\%$ of the frame ($\text{PSNR}_{\text{int}}$ $11.41$--$13.51$~dB), and MiniMax-H3 fills only $31.34\%$ with high inconsistency. %

\noindent{\bf Full-pipeline and main-set pattern repeats in 3D.} Across lifting methods (Tab.~\ref{tab:test_split}, Fig.~\ref{fig:test-lift-pair}), ArchaeoRestore (Poisson) preserves the most intact surface (Copy $94.66\%$, \textbf{R1}), achieves the highest strict Fill (\textbf{R2}) and highest fill survival, and the best seam, while both EA-Lift variants have the highest invented-material precision (\textbf{R3}) and the best textured re-renders%
. DepthFusion comes close in $\text{P@1\%}$ ($66.67\%$) and seam, but has the lowest strict Fill, 
and the lowest fill survival.
Across frameworks (Tab.~\ref{tab:test_routes}, Fig.~\ref{fig:test-recon-pair}), the pattern of Sec.~\ref{sec:main_comparison} repeats: Qwen-Edit $\rightarrow$ TRELLIS replaces most of the artifact (Copy $30.63$--$33.90\%$); LaS-Comp has a higher strict Fill than ours, but outputs no texture and alters intact regions (Copy $79.70$--$85.85\%$ \vs $94.66\%$); and the only video baselines with comparable Copy (CogVideoX-5B + NeuS2, MiniMax-H3 + EA-Lift) barely complete missing geometry ($\text{R@1\%}$ $3.65\%$ and $15.87\%$).

\noindent{\bf Gains by damage family and object difficulty.} In Tab.~\ref{tab:test_damage}, ArchaeoRestore (Poisson) improves strict Fill over the damaged-video reference from $22.66\%$ to $62.88\%$ on compositional damage and from $5.11\%$ to $50.40\%$ on structural damage, while Copy stays within $1.5$ points of the damaged-video reference across all families ($89.36$--$96.86\%$). Compared to Tab.~\ref{tab:recon_baselines}, $\text{P@1\%}$ in Tab.~\ref{tab:test_split} drops by $12.5$--$12.9$ points for the two non-generative references, versus only $5.4$ points for ArchaeoRestore, showing that lower absolute precision on this split reflects more challenging object geometry rather than a loss of generalization.

\subsection{Text-Prompt Controllability: What Is Restored}
\label{sec:textcontrols}

Complementing Sec.~\ref{sec:ablation_integration} (\textbf{Q3}) and Tab.~\ref{tab:ablation}, Fig.~\ref{fig:prompt-videos} evaluates whether Stage~1 understands and follows expert semantic prompts across restoration granularity, artifact state, surface appearance, and added structure.

\begin{itemize}
    \item \emph{Expert descriptions drive completion (\textbf{R2}, \textbf{R4}) with the intact surface preserved (\textbf{R1}).} Replacing the detailed object-level prompt $c_{\text{prompt}}$ with the generic prompt (``A restored artifact.'') reduces the filled silhouette and strict 3D Fill, leaving more missing regions incomplete (Tab.~\ref{tab:ablation}, Fig.~\ref{fig:prompt-videos} ). Intact preservation in 3D stays essentially unchanged (\textbf{R1}), invented-material precision remains high: the description controls how much is restored (\textbf{R2}).

    \item \emph{Qualitative prompt variations.} Changing the prompt produces corresponding visual changes while keeping the overall artifact form (Fig.~\ref{fig:prompt-videos} ): the \emph{broken} prompt preserves fractures, holes, and ragged edges instead of filling them, confirming sensitivity to the requested object state; the \emph{vivid-red} and \emph{jade-green} prompts shift the surface color and tone while maintaining the underlying shape; and the \emph{add-handle} prompt synthesizes a coherent ring-shaped handle plausibly grounded onto an existing surface. Overall, text prompts reliably steer restoration completeness, object state, and surface appearance (\textbf{R4}).

\end{itemize}

\section{Conclusion and Future Work}
\label{sec:limitations}

\paragraph{Conclusion.}
The supplementary experiments support our main claims. Where material is lost, ArchaeoRestore keeps the intact surface (\textbf{R1}), fills the missing shape and damaged texture (\textbf{R2}), and adds little invented surface (\textbf{R3}) (Tab.~\ref{tab:damage_states}). The same pattern holds on held-out test objects (Tabs.~\ref{tab:test_routes}--\ref{tab:test_damage}). Detailed prompts help restore more of the missing parts (\textbf{R4}, Tab.~\ref{tab:ablation}) and can also change the state, color tone, and---in one case---add a new part in qualitative tests (Fig.~\ref{fig:prompt-videos}).

\paragraph{Limitations and future work.}
 For texture-only repair: when no geometry is missing (surface and texture damage), the generator's slight color shift outweighs the mild degradation. Finer color calibration beyond per-frame affine alignment (Sec.~\ref{sec:ealift}) is needed for reliable texture-only repair. For synthetic damage and additive degradation: ArchaeoPairs covers only synthetic damage families. Future work should evaluate ArchaeoRestore on scans with real damage and more specialized degradations, such as underwater erosion.

Upon acceptance, we will publicly release our code, pretrained models, and the open-access tier of ArchaeoPairs.

\FloatBarrier

\begin{figure}[!htbp]
\centering
\renewcommand{\thefigure}{9}
\captionsetup[subfigure]{labelformat=empty}\renewcommand{\thesubfigure}{}
\begin{subfigure}{0.84\linewidth}
\centering
\setlength{\tabcolsep}{0.5pt}
\renewcommand{\arraystretch}{0.4}
\setlength{\figcw}{\dimexpr(\linewidth-18pt)/7-1pt\relax}
\begin{tabular}{cccccccc}
 & \multicolumn{2}{c}{\scriptsize Input / target} & \multicolumn{1}{c}{\scriptsize NeuS2} & \multicolumn{1}{c}{\scriptsize DepthFusion} & \multicolumn{1}{c}{\scriptsize MonoSDF-NeuS2} & \multicolumn{2}{c}{\scriptsize \liftname{} (ours)} \\[-1pt]
\cmidrule(lr){2-3}\cmidrule(lr){4-4}\cmidrule(lr){5-5}\cmidrule(lr){6-6}\cmidrule(lr){7-8}
 & \parbox[b]{\figcw}{\centering\tiny Damaged\\input} & \parbox[b]{\figcw}{\centering\tiny GT\\complete} & \parbox[b]{\figcw}{\centering\tiny NeuS2} & \parbox[b]{\figcw}{\centering\tiny DepthFusion\\(anchored)} & \parbox[b]{\figcw}{\centering\tiny MonoSDF-NeuS2\\(anchored)} & \parbox[b]{\figcw}{\centering\tiny \liftname{} (Poisson)} & \parbox[b]{\figcw}{\centering\tiny \liftname{} (2DGS)} \\[1pt]
\raisebox{0.540625\figcw}{\rotatebox[origin=c]{90}{\tiny\shortstack{17403-1\\front}}} & \includegraphics[width=\figcw,page=8]{assets/image-packs/appendix/lift_zones.pdf} & \includegraphics[width=\figcw,page=9]{assets/image-packs/appendix/lift_zones.pdf} & \includegraphics[width=\figcw,page=10]{assets/image-packs/appendix/lift_zones.pdf} & \includegraphics[width=\figcw,page=11]{assets/image-packs/appendix/lift_zones.pdf} & \includegraphics[width=\figcw,page=12]{assets/image-packs/appendix/lift_zones.pdf} & \includegraphics[width=\figcw,page=14]{assets/image-packs/appendix/lift_zones.pdf} & \includegraphics[width=\figcw,page=13]{assets/image-packs/appendix/lift_zones.pdf} \\
\raisebox{0.540625\figcw}{\rotatebox[origin=c]{90}{\tiny\shortstack{17403-1\\back}}} & \includegraphics[width=\figcw,page=1]{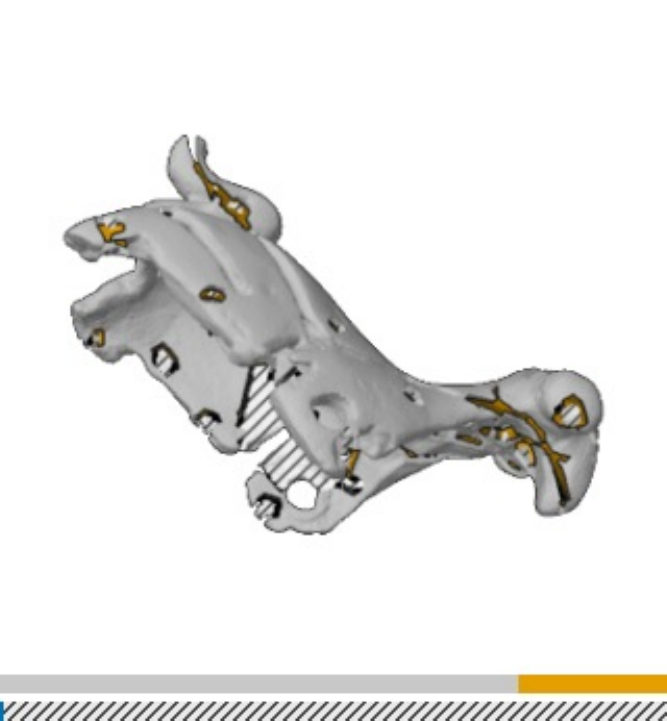} & \includegraphics[width=\figcw,page=2]{assets/image-packs/appendix/lift_zones.pdf} & \includegraphics[width=\figcw,page=3]{assets/image-packs/appendix/lift_zones.pdf} & \includegraphics[width=\figcw,page=4]{assets/image-packs/appendix/lift_zones.pdf} & \includegraphics[width=\figcw,page=5]{assets/image-packs/appendix/lift_zones.pdf} & \includegraphics[width=\figcw,page=7]{assets/image-packs/appendix/lift_zones.pdf} & \includegraphics[width=\figcw,page=6]{assets/image-packs/appendix/lift_zones.pdf} \\
\raisebox{0.540625\figcw}{\rotatebox[origin=c]{90}{\tiny\shortstack{17455\\front}}} & \includegraphics[width=\figcw,page=22]{assets/image-packs/appendix/lift_zones.pdf} & \includegraphics[width=\figcw,page=23]{assets/image-packs/appendix/lift_zones.pdf} & \includegraphics[width=\figcw,page=24]{assets/image-packs/appendix/lift_zones.pdf} & \includegraphics[width=\figcw,page=25]{assets/image-packs/appendix/lift_zones.pdf} & \includegraphics[width=\figcw,page=26]{assets/image-packs/appendix/lift_zones.pdf} & \includegraphics[width=\figcw,page=28]{assets/image-packs/appendix/lift_zones.pdf} & \includegraphics[width=\figcw,page=27]{assets/image-packs/appendix/lift_zones.pdf} \\
\raisebox{0.540625\figcw}{\rotatebox[origin=c]{90}{\tiny\shortstack{17455\\back}}} & \includegraphics[width=\figcw,page=15]{assets/image-packs/appendix/lift_zones.pdf} & \includegraphics[width=\figcw,page=16]{assets/image-packs/appendix/lift_zones.pdf} & \includegraphics[width=\figcw,page=17]{assets/image-packs/appendix/lift_zones.pdf} & \includegraphics[width=\figcw,page=18]{assets/image-packs/appendix/lift_zones.pdf} & \includegraphics[width=\figcw,page=19]{assets/image-packs/appendix/lift_zones.pdf} & \includegraphics[width=\figcw,page=21]{assets/image-packs/appendix/lift_zones.pdf} & \includegraphics[width=\figcw,page=20]{assets/image-packs/appendix/lift_zones.pdf} \\
\end{tabular}
\caption{Surface by region}
\label{fig:lift-zones}
\end{subfigure}

\caption{\textbf{Lifting comparison -- Surface by region.} Shapes only, front and back view; colours from the GT-defined evaluation regions at 1\% of the diagonal (not available to any method). \textcolor[HTML]{C8C8C8}{\rule{3mm}{1.3ex}}~intact region $\Oint$ kept (copy, R1); \textcolor[HTML]{0072B2}{\rule{3mm}{1.3ex}}~missing region $\Omiss$ filled (fill, R2); \textcolor[HTML]{E69F00}{\rule{3mm}{1.3ex}}~invented surface $\Oinv$, off the true shape (R3); \hatchswatch~missing region $\Omiss$ left open. Bars: share of the method surface in each color, and share of $\Omiss$ filled (solid) or left open (hatched).}
\label{fig:lift-pair-zones} 
\end{figure}

\begin{figure}[!htbp]
\centering
\setcounter{figure}{11}
\begin{subfigure}{0.93\linewidth}
\centering
\setlength{\tabcolsep}{0.5pt}
\renewcommand{\arraystretch}{0.4}
\setlength{\figcw}{\dimexpr(\linewidth-18pt)/16-1pt\relax}
\begin{tabular}{ccccccccccccccccc}
 & \multicolumn{2}{c}{\scriptsize Input / target} & \multicolumn{1}{c}{\scriptsize Reference} & \multicolumn{2}{c}{\scriptsize \ours{}} & \multicolumn{6}{c}{\scriptsize Other video generators} & \multicolumn{2}{c}{\scriptsize Image $\rightarrow$ 3D} & \multicolumn{3}{c}{\scriptsize 3D completion} \\[-1pt]
\cmidrule(lr){2-3}\cmidrule(lr){4-4}\cmidrule(lr){5-6}\cmidrule(lr){7-12}\cmidrule(lr){13-14}\cmidrule(lr){15-17}
 & \parbox[b]{\figcw}{\centering\tiny Damaged\\input} & \parbox[b]{\figcw}{\centering\tiny GT\\complete} & \parbox[b]{\figcw}{\centering\tiny GT video\\+ \liftname{}} & \parbox[b]{\figcw}{\centering\tiny \liftname{} (Poisson)} & \parbox[b]{\figcw}{\centering\tiny \liftname{} (2DGS)} & \parbox[b]{\figcw}{\centering\tiny \cogvideoheader{2B}\\+ \liftname{}} & \parbox[b]{\figcw}{\centering\tiny \cogvideoheader{2B}\\+ NeuS2} & \parbox[b]{\figcw}{\centering\tiny \cogvideoheader{5B}\\+ \liftname{}} & \parbox[b]{\figcw}{\centering\tiny \cogvideoheader{5B}\\+ NeuS2} & \parbox[b]{\figcw}{\centering\tiny MiniMax-H3 (depth)\\+ \liftname{}} & \parbox[b]{\figcw}{\centering\tiny MiniMax-H3 (depth)\\+ NeuS2} & \parbox[b]{\figcw}{\centering\tiny TRELLIS\\front} & \parbox[b]{\figcw}{\centering\tiny TRELLIS\\back} & \parbox[b]{\figcw}{\centering\tiny UniCo} & \parbox[b]{\figcw}{\centering\tiny SDFusion\\+ region} & \parbox[b]{\figcw}{\centering\tiny LaS-Comp\\image} \\[1pt]
\raisebox{0.5\figcw}{\rotatebox[origin=c]{90}{\tiny\shortstack{17403-7\\front}}} & \includegraphics[width=\figcw,page=17]{assets/image-packs/appendix/test_recon_main.pdf} & \includegraphics[width=\figcw,page=18]{assets/image-packs/appendix/test_recon_main.pdf} & \includegraphics[width=\figcw,page=23]{assets/image-packs/appendix/test_recon_main.pdf} & \includegraphics[width=\figcw,page=32]{assets/image-packs/appendix/test_recon_main.pdf} & \includegraphics[width=\figcw,page=31]{assets/image-packs/appendix/test_recon_main.pdf} & \includegraphics[width=\figcw,page=20]{assets/image-packs/appendix/test_recon_main.pdf} & \includegraphics[width=\figcw,page=19]{assets/image-packs/appendix/test_recon_main.pdf} & \includegraphics[width=\figcw,page=22]{assets/image-packs/appendix/test_recon_main.pdf} & \includegraphics[width=\figcw,page=21]{assets/image-packs/appendix/test_recon_main.pdf} & \includegraphics[width=\figcw,page=26]{assets/image-packs/appendix/test_recon_main.pdf} & \includegraphics[width=\figcw,page=25]{assets/image-packs/appendix/test_recon_main.pdf} & \includegraphics[width=\figcw,page=29]{assets/image-packs/appendix/test_recon_main.pdf} & \includegraphics[width=\figcw,page=28]{assets/image-packs/appendix/test_recon_main.pdf} & \includegraphics[width=\figcw,page=30]{assets/image-packs/appendix/test_recon_main.pdf} & \includegraphics[width=\figcw,page=27]{assets/image-packs/appendix/test_recon_main.pdf} & \includegraphics[width=\figcw,page=24]{assets/image-packs/appendix/test_recon_main.pdf} \\
\raisebox{0.5\figcw}{\rotatebox[origin=c]{90}{\tiny\shortstack{17403-7\\back}}} & \includegraphics[width=\figcw,page=1]{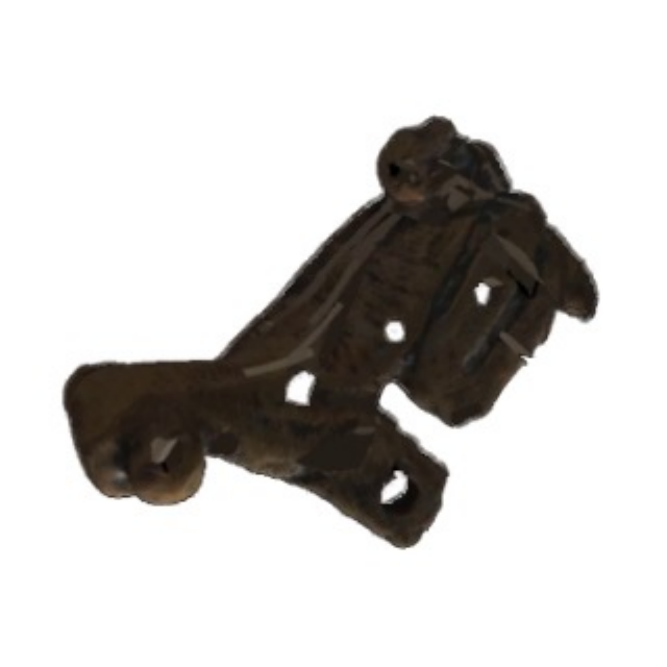} & \includegraphics[width=\figcw,page=2]{assets/image-packs/appendix/test_recon_main.pdf} & \includegraphics[width=\figcw,page=7]{assets/image-packs/appendix/test_recon_main.pdf} & \includegraphics[width=\figcw,page=16]{assets/image-packs/appendix/test_recon_main.pdf} & \includegraphics[width=\figcw,page=15]{assets/image-packs/appendix/test_recon_main.pdf} & \includegraphics[width=\figcw,page=4]{assets/image-packs/appendix/test_recon_main.pdf} & \includegraphics[width=\figcw,page=3]{assets/image-packs/appendix/test_recon_main.pdf} & \includegraphics[width=\figcw,page=6]{assets/image-packs/appendix/test_recon_main.pdf} & \includegraphics[width=\figcw,page=5]{assets/image-packs/appendix/test_recon_main.pdf} & \includegraphics[width=\figcw,page=10]{assets/image-packs/appendix/test_recon_main.pdf} & \includegraphics[width=\figcw,page=9]{assets/image-packs/appendix/test_recon_main.pdf} & \includegraphics[width=\figcw,page=13]{assets/image-packs/appendix/test_recon_main.pdf} & \includegraphics[width=\figcw,page=12]{assets/image-packs/appendix/test_recon_main.pdf} & \includegraphics[width=\figcw,page=14]{assets/image-packs/appendix/test_recon_main.pdf} & \includegraphics[width=\figcw,page=11]{assets/image-packs/appendix/test_recon_main.pdf} & \includegraphics[width=\figcw,page=8]{assets/image-packs/appendix/test_recon_main.pdf} \\
\raisebox{0.5\figcw}{\rotatebox[origin=c]{90}{\tiny\shortstack{17443\\front}}} & \includegraphics[width=\figcw,page=81]{assets/image-packs/appendix/test_recon_main.pdf} & \includegraphics[width=\figcw,page=82]{assets/image-packs/appendix/test_recon_main.pdf} & \includegraphics[width=\figcw,page=87]{assets/image-packs/appendix/test_recon_main.pdf} & \includegraphics[width=\figcw,page=96]{assets/image-packs/appendix/test_recon_main.pdf} & \includegraphics[width=\figcw,page=95]{assets/image-packs/appendix/test_recon_main.pdf} & \includegraphics[width=\figcw,page=84]{assets/image-packs/appendix/test_recon_main.pdf} & \includegraphics[width=\figcw,page=83]{assets/image-packs/appendix/test_recon_main.pdf} & \includegraphics[width=\figcw,page=86]{assets/image-packs/appendix/test_recon_main.pdf} & \includegraphics[width=\figcw,page=85]{assets/image-packs/appendix/test_recon_main.pdf} & \includegraphics[width=\figcw,page=90]{assets/image-packs/appendix/test_recon_main.pdf} & \includegraphics[width=\figcw,page=89]{assets/image-packs/appendix/test_recon_main.pdf} & \includegraphics[width=\figcw,page=93]{assets/image-packs/appendix/test_recon_main.pdf} & \includegraphics[width=\figcw,page=92]{assets/image-packs/appendix/test_recon_main.pdf} & \includegraphics[width=\figcw,page=94]{assets/image-packs/appendix/test_recon_main.pdf} & \includegraphics[width=\figcw,page=91]{assets/image-packs/appendix/test_recon_main.pdf} & \includegraphics[width=\figcw,page=88]{assets/image-packs/appendix/test_recon_main.pdf} \\
\raisebox{0.5\figcw}{\rotatebox[origin=c]{90}{\tiny\shortstack{17443\\back}}} & \includegraphics[width=\figcw,page=65]{assets/image-packs/appendix/test_recon_main.pdf} & \includegraphics[width=\figcw,page=66]{assets/image-packs/appendix/test_recon_main.pdf} & \includegraphics[width=\figcw,page=71]{assets/image-packs/appendix/test_recon_main.pdf} & \includegraphics[width=\figcw,page=80]{assets/image-packs/appendix/test_recon_main.pdf} & \includegraphics[width=\figcw,page=79]{assets/image-packs/appendix/test_recon_main.pdf} & \includegraphics[width=\figcw,page=68]{assets/image-packs/appendix/test_recon_main.pdf} & \includegraphics[width=\figcw,page=67]{assets/image-packs/appendix/test_recon_main.pdf} & \includegraphics[width=\figcw,page=70]{assets/image-packs/appendix/test_recon_main.pdf} & \includegraphics[width=\figcw,page=69]{assets/image-packs/appendix/test_recon_main.pdf} & \includegraphics[width=\figcw,page=74]{assets/image-packs/appendix/test_recon_main.pdf} & \includegraphics[width=\figcw,page=73]{assets/image-packs/appendix/test_recon_main.pdf} & \includegraphics[width=\figcw,page=77]{assets/image-packs/appendix/test_recon_main.pdf} & \includegraphics[width=\figcw,page=76]{assets/image-packs/appendix/test_recon_main.pdf} & \includegraphics[width=\figcw,page=78]{assets/image-packs/appendix/test_recon_main.pdf} & \includegraphics[width=\figcw,page=75]{assets/image-packs/appendix/test_recon_main.pdf} & \includegraphics[width=\figcw,page=72]{assets/image-packs/appendix/test_recon_main.pdf} \\
\raisebox{0.5\figcw}{\rotatebox[origin=c]{90}{\tiny\shortstack{17422-8\\front}}} & \includegraphics[width=\figcw,page=49]{assets/image-packs/appendix/test_recon_main.pdf} & \includegraphics[width=\figcw,page=50]{assets/image-packs/appendix/test_recon_main.pdf} & \includegraphics[width=\figcw,page=55]{assets/image-packs/appendix/test_recon_main.pdf} & \includegraphics[width=\figcw,page=64]{assets/image-packs/appendix/test_recon_main.pdf} & \includegraphics[width=\figcw,page=63]{assets/image-packs/appendix/test_recon_main.pdf} & \includegraphics[width=\figcw,page=52]{assets/image-packs/appendix/test_recon_main.pdf} & \includegraphics[width=\figcw,page=51]{assets/image-packs/appendix/test_recon_main.pdf} & \includegraphics[width=\figcw,page=54]{assets/image-packs/appendix/test_recon_main.pdf} & \includegraphics[width=\figcw,page=53]{assets/image-packs/appendix/test_recon_main.pdf} & \includegraphics[width=\figcw,page=58]{assets/image-packs/appendix/test_recon_main.pdf} & \includegraphics[width=\figcw,page=57]{assets/image-packs/appendix/test_recon_main.pdf} & \includegraphics[width=\figcw,page=61]{assets/image-packs/appendix/test_recon_main.pdf} & \includegraphics[width=\figcw,page=60]{assets/image-packs/appendix/test_recon_main.pdf} & \includegraphics[width=\figcw,page=62]{assets/image-packs/appendix/test_recon_main.pdf} & \includegraphics[width=\figcw,page=59]{assets/image-packs/appendix/test_recon_main.pdf} & \includegraphics[width=\figcw,page=56]{assets/image-packs/appendix/test_recon_main.pdf} \\
\raisebox{0.5\figcw}{\rotatebox[origin=c]{90}{\tiny\shortstack{17422-8\\back}}} & \includegraphics[width=\figcw,page=33]{assets/image-packs/appendix/test_recon_main.pdf} & \includegraphics[width=\figcw,page=34]{assets/image-packs/appendix/test_recon_main.pdf} & \includegraphics[width=\figcw,page=39]{assets/image-packs/appendix/test_recon_main.pdf} & \includegraphics[width=\figcw,page=48]{assets/image-packs/appendix/test_recon_main.pdf} & \includegraphics[width=\figcw,page=47]{assets/image-packs/appendix/test_recon_main.pdf} & \includegraphics[width=\figcw,page=36]{assets/image-packs/appendix/test_recon_main.pdf} & \includegraphics[width=\figcw,page=35]{assets/image-packs/appendix/test_recon_main.pdf} & \includegraphics[width=\figcw,page=38]{assets/image-packs/appendix/test_recon_main.pdf} & \includegraphics[width=\figcw,page=37]{assets/image-packs/appendix/test_recon_main.pdf} & \includegraphics[width=\figcw,page=42]{assets/image-packs/appendix/test_recon_main.pdf} & \includegraphics[width=\figcw,page=41]{assets/image-packs/appendix/test_recon_main.pdf} & \includegraphics[width=\figcw,page=45]{assets/image-packs/appendix/test_recon_main.pdf} & \includegraphics[width=\figcw,page=44]{assets/image-packs/appendix/test_recon_main.pdf} & \includegraphics[width=\figcw,page=46]{assets/image-packs/appendix/test_recon_main.pdf} & \includegraphics[width=\figcw,page=43]{assets/image-packs/appendix/test_recon_main.pdf} & \includegraphics[width=\figcw,page=40]{assets/image-packs/appendix/test_recon_main.pdf} \\
\raisebox{0.5\figcw}{\rotatebox[origin=c]{90}{\tiny\shortstack{17453\\front}}} & \includegraphics[width=\figcw,page=113]{assets/image-packs/appendix/test_recon_main.pdf} & \includegraphics[width=\figcw,page=114]{assets/image-packs/appendix/test_recon_main.pdf} & \includegraphics[width=\figcw,page=119]{assets/image-packs/appendix/test_recon_main.pdf} & \includegraphics[width=\figcw,page=128]{assets/image-packs/appendix/test_recon_main.pdf} & \includegraphics[width=\figcw,page=127]{assets/image-packs/appendix/test_recon_main.pdf} & \includegraphics[width=\figcw,page=116]{assets/image-packs/appendix/test_recon_main.pdf} & \includegraphics[width=\figcw,page=115]{assets/image-packs/appendix/test_recon_main.pdf} & \includegraphics[width=\figcw,page=118]{assets/image-packs/appendix/test_recon_main.pdf} & \includegraphics[width=\figcw,page=117]{assets/image-packs/appendix/test_recon_main.pdf} & \includegraphics[width=\figcw,page=122]{assets/image-packs/appendix/test_recon_main.pdf} & \includegraphics[width=\figcw,page=121]{assets/image-packs/appendix/test_recon_main.pdf} & \includegraphics[width=\figcw,page=125]{assets/image-packs/appendix/test_recon_main.pdf} & \includegraphics[width=\figcw,page=124]{assets/image-packs/appendix/test_recon_main.pdf} & \includegraphics[width=\figcw,page=126]{assets/image-packs/appendix/test_recon_main.pdf} & \includegraphics[width=\figcw,page=123]{assets/image-packs/appendix/test_recon_main.pdf} & \includegraphics[width=\figcw,page=120]{assets/image-packs/appendix/test_recon_main.pdf} \\
\raisebox{0.5\figcw}{\rotatebox[origin=c]{90}{\tiny\shortstack{17453\\back}}} & \includegraphics[width=\figcw,page=97]{assets/image-packs/appendix/test_recon_main.pdf} & \includegraphics[width=\figcw,page=98]{assets/image-packs/appendix/test_recon_main.pdf} & \includegraphics[width=\figcw,page=103]{assets/image-packs/appendix/test_recon_main.pdf} & \includegraphics[width=\figcw,page=112]{assets/image-packs/appendix/test_recon_main.pdf} & \includegraphics[width=\figcw,page=111]{assets/image-packs/appendix/test_recon_main.pdf} & \includegraphics[width=\figcw,page=100]{assets/image-packs/appendix/test_recon_main.pdf} & \includegraphics[width=\figcw,page=99]{assets/image-packs/appendix/test_recon_main.pdf} & \includegraphics[width=\figcw,page=102]{assets/image-packs/appendix/test_recon_main.pdf} & \includegraphics[width=\figcw,page=101]{assets/image-packs/appendix/test_recon_main.pdf} & \includegraphics[width=\figcw,page=106]{assets/image-packs/appendix/test_recon_main.pdf} & \includegraphics[width=\figcw,page=105]{assets/image-packs/appendix/test_recon_main.pdf} & \includegraphics[width=\figcw,page=109]{assets/image-packs/appendix/test_recon_main.pdf} & \includegraphics[width=\figcw,page=108]{assets/image-packs/appendix/test_recon_main.pdf} & \includegraphics[width=\figcw,page=110]{assets/image-packs/appendix/test_recon_main.pdf} & \includegraphics[width=\figcw,page=107]{assets/image-packs/appendix/test_recon_main.pdf} & \includegraphics[width=\figcw,page=104]{assets/image-packs/appendix/test_recon_main.pdf} \\
\end{tabular}
\caption{Textured renders}
\label{fig:test-recon-main}
\end{subfigure}

\par\vspace{3pt}
\begin{subfigure}{0.93\linewidth}
\centering
\setlength{\tabcolsep}{0.5pt}
\renewcommand{\arraystretch}{0.4}
\setlength{\figcw}{\dimexpr(\linewidth-18pt)/16-1pt\relax}
\begin{tabular}{ccccccccccccccccc}
 & \multicolumn{2}{c}{\scriptsize Input / target} & \multicolumn{1}{c}{\scriptsize Reference} & \multicolumn{2}{c}{\scriptsize \ours{}} & \multicolumn{6}{c}{\scriptsize Other video generators} & \multicolumn{2}{c}{\scriptsize Image $\rightarrow$ 3D} & \multicolumn{3}{c}{\scriptsize 3D completion} \\[-1pt]
\cmidrule(lr){2-3}\cmidrule(lr){4-4}\cmidrule(lr){5-6}\cmidrule(lr){7-12}\cmidrule(lr){13-14}\cmidrule(lr){15-17}
 & \parbox[b]{\figcw}{\centering\tiny Damaged\\input} & \parbox[b]{\figcw}{\centering\tiny GT\\complete} & \parbox[b]{\figcw}{\centering\tiny GT video\\+ \liftname{}} & \parbox[b]{\figcw}{\centering\tiny \liftname{} (Poisson)} & \parbox[b]{\figcw}{\centering\tiny \liftname{} (2DGS)} & \parbox[b]{\figcw}{\centering\tiny \cogvideoheader{2B}\\+ \liftname{}} & \parbox[b]{\figcw}{\centering\tiny \cogvideoheader{2B}\\+ NeuS2} & \parbox[b]{\figcw}{\centering\tiny \cogvideoheader{5B}\\+ \liftname{}} & \parbox[b]{\figcw}{\centering\tiny \cogvideoheader{5B}\\+ NeuS2} & \parbox[b]{\figcw}{\centering\tiny MiniMax-H3 (depth)\\+ \liftname{}} & \parbox[b]{\figcw}{\centering\tiny MiniMax-H3 (depth)\\+ NeuS2} & \parbox[b]{\figcw}{\centering\tiny TRELLIS\\front} & \parbox[b]{\figcw}{\centering\tiny TRELLIS\\back} & \parbox[b]{\figcw}{\centering\tiny UniCo} & \parbox[b]{\figcw}{\centering\tiny SDFusion\\+ region} & \parbox[b]{\figcw}{\centering\tiny LaS-Comp\\image} \\[1pt]
\raisebox{0.540625\figcw}{\rotatebox[origin=c]{90}{\tiny\shortstack{17403-7\\front}}} & \includegraphics[width=\figcw,page=21]{assets/image-packs/appendix/test_recon_main_zones.pdf} & \includegraphics[width=\figcw,page=23]{assets/image-packs/appendix/test_recon_main_zones.pdf} & \includegraphics[width=\figcw,page=22]{assets/image-packs/appendix/test_recon_main_zones.pdf} & \includegraphics[width=\figcw,page=32]{assets/image-packs/appendix/test_recon_main_zones.pdf} & \includegraphics[width=\figcw,page=31]{assets/image-packs/appendix/test_recon_main_zones.pdf} & \includegraphics[width=\figcw,page=18]{assets/image-packs/appendix/test_recon_main_zones.pdf} & \includegraphics[width=\figcw,page=17]{assets/image-packs/appendix/test_recon_main_zones.pdf} & \includegraphics[width=\figcw,page=20]{assets/image-packs/appendix/test_recon_main_zones.pdf} & \includegraphics[width=\figcw,page=19]{assets/image-packs/appendix/test_recon_main_zones.pdf} & \includegraphics[width=\figcw,page=26]{assets/image-packs/appendix/test_recon_main_zones.pdf} & \includegraphics[width=\figcw,page=25]{assets/image-packs/appendix/test_recon_main_zones.pdf} & \includegraphics[width=\figcw,page=29]{assets/image-packs/appendix/test_recon_main_zones.pdf} & \includegraphics[width=\figcw,page=28]{assets/image-packs/appendix/test_recon_main_zones.pdf} & \includegraphics[width=\figcw,page=30]{assets/image-packs/appendix/test_recon_main_zones.pdf} & \includegraphics[width=\figcw,page=27]{assets/image-packs/appendix/test_recon_main_zones.pdf} & \includegraphics[width=\figcw,page=24]{assets/image-packs/appendix/test_recon_main_zones.pdf} \\
\raisebox{0.540625\figcw}{\rotatebox[origin=c]{90}{\tiny\shortstack{17403-7\\back}}} & \includegraphics[width=\figcw,page=5]{assets/image-packs/appendix/test_recon_main_zones.pdf} & \includegraphics[width=\figcw,page=7]{assets/image-packs/appendix/test_recon_main_zones.pdf} & \includegraphics[width=\figcw,page=6]{assets/image-packs/appendix/test_recon_main_zones.pdf} & \includegraphics[width=\figcw,page=16]{assets/image-packs/appendix/test_recon_main_zones.pdf} & \includegraphics[width=\figcw,page=15]{assets/image-packs/appendix/test_recon_main_zones.pdf} & \includegraphics[width=\figcw,page=2]{assets/image-packs/appendix/test_recon_main_zones.pdf} & \includegraphics[width=\figcw,page=1]{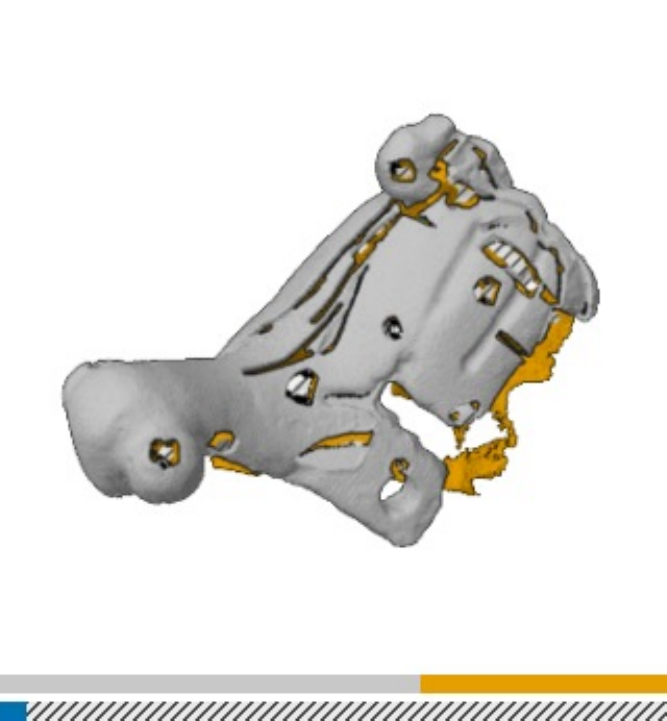} & \includegraphics[width=\figcw,page=4]{assets/image-packs/appendix/test_recon_main_zones.pdf} & \includegraphics[width=\figcw,page=3]{assets/image-packs/appendix/test_recon_main_zones.pdf} & \includegraphics[width=\figcw,page=10]{assets/image-packs/appendix/test_recon_main_zones.pdf} & \includegraphics[width=\figcw,page=9]{assets/image-packs/appendix/test_recon_main_zones.pdf} & \includegraphics[width=\figcw,page=13]{assets/image-packs/appendix/test_recon_main_zones.pdf} & \includegraphics[width=\figcw,page=12]{assets/image-packs/appendix/test_recon_main_zones.pdf} & \includegraphics[width=\figcw,page=14]{assets/image-packs/appendix/test_recon_main_zones.pdf} & \includegraphics[width=\figcw,page=11]{assets/image-packs/appendix/test_recon_main_zones.pdf} & \includegraphics[width=\figcw,page=8]{assets/image-packs/appendix/test_recon_main_zones.pdf} \\
\raisebox{0.540625\figcw}{\rotatebox[origin=c]{90}{\tiny\shortstack{17443\\front}}} & \includegraphics[width=\figcw,page=85]{assets/image-packs/appendix/test_recon_main_zones.pdf} & \includegraphics[width=\figcw,page=87]{assets/image-packs/appendix/test_recon_main_zones.pdf} & \includegraphics[width=\figcw,page=86]{assets/image-packs/appendix/test_recon_main_zones.pdf} & \includegraphics[width=\figcw,page=96]{assets/image-packs/appendix/test_recon_main_zones.pdf} & \includegraphics[width=\figcw,page=95]{assets/image-packs/appendix/test_recon_main_zones.pdf} & \includegraphics[width=\figcw,page=82]{assets/image-packs/appendix/test_recon_main_zones.pdf} & \includegraphics[width=\figcw,page=81]{assets/image-packs/appendix/test_recon_main_zones.pdf} & \includegraphics[width=\figcw,page=84]{assets/image-packs/appendix/test_recon_main_zones.pdf} & \includegraphics[width=\figcw,page=83]{assets/image-packs/appendix/test_recon_main_zones.pdf} & \includegraphics[width=\figcw,page=90]{assets/image-packs/appendix/test_recon_main_zones.pdf} & \includegraphics[width=\figcw,page=89]{assets/image-packs/appendix/test_recon_main_zones.pdf} & \includegraphics[width=\figcw,page=93]{assets/image-packs/appendix/test_recon_main_zones.pdf} & \includegraphics[width=\figcw,page=92]{assets/image-packs/appendix/test_recon_main_zones.pdf} & \includegraphics[width=\figcw,page=94]{assets/image-packs/appendix/test_recon_main_zones.pdf} & \includegraphics[width=\figcw,page=91]{assets/image-packs/appendix/test_recon_main_zones.pdf} & \includegraphics[width=\figcw,page=88]{assets/image-packs/appendix/test_recon_main_zones.pdf} \\
\raisebox{0.540625\figcw}{\rotatebox[origin=c]{90}{\tiny\shortstack{17443\\back}}} & \includegraphics[width=\figcw,page=69]{assets/image-packs/appendix/test_recon_main_zones.pdf} & \includegraphics[width=\figcw,page=71]{assets/image-packs/appendix/test_recon_main_zones.pdf} & \includegraphics[width=\figcw,page=70]{assets/image-packs/appendix/test_recon_main_zones.pdf} & \includegraphics[width=\figcw,page=80]{assets/image-packs/appendix/test_recon_main_zones.pdf} & \includegraphics[width=\figcw,page=79]{assets/image-packs/appendix/test_recon_main_zones.pdf} & \includegraphics[width=\figcw,page=66]{assets/image-packs/appendix/test_recon_main_zones.pdf} & \includegraphics[width=\figcw,page=65]{assets/image-packs/appendix/test_recon_main_zones.pdf} & \includegraphics[width=\figcw,page=68]{assets/image-packs/appendix/test_recon_main_zones.pdf} & \includegraphics[width=\figcw,page=67]{assets/image-packs/appendix/test_recon_main_zones.pdf} & \includegraphics[width=\figcw,page=74]{assets/image-packs/appendix/test_recon_main_zones.pdf} & \includegraphics[width=\figcw,page=73]{assets/image-packs/appendix/test_recon_main_zones.pdf} & \includegraphics[width=\figcw,page=77]{assets/image-packs/appendix/test_recon_main_zones.pdf} & \includegraphics[width=\figcw,page=76]{assets/image-packs/appendix/test_recon_main_zones.pdf} & \includegraphics[width=\figcw,page=78]{assets/image-packs/appendix/test_recon_main_zones.pdf} & \includegraphics[width=\figcw,page=75]{assets/image-packs/appendix/test_recon_main_zones.pdf} & \includegraphics[width=\figcw,page=72]{assets/image-packs/appendix/test_recon_main_zones.pdf} \\
\raisebox{0.540625\figcw}{\rotatebox[origin=c]{90}{\tiny\shortstack{17422-8\\front}}} & \includegraphics[width=\figcw,page=53]{assets/image-packs/appendix/test_recon_main_zones.pdf} & \includegraphics[width=\figcw,page=55]{assets/image-packs/appendix/test_recon_main_zones.pdf} & \includegraphics[width=\figcw,page=54]{assets/image-packs/appendix/test_recon_main_zones.pdf} & \includegraphics[width=\figcw,page=64]{assets/image-packs/appendix/test_recon_main_zones.pdf} & \includegraphics[width=\figcw,page=63]{assets/image-packs/appendix/test_recon_main_zones.pdf} & \includegraphics[width=\figcw,page=50]{assets/image-packs/appendix/test_recon_main_zones.pdf} & \includegraphics[width=\figcw,page=49]{assets/image-packs/appendix/test_recon_main_zones.pdf} & \includegraphics[width=\figcw,page=52]{assets/image-packs/appendix/test_recon_main_zones.pdf} & \includegraphics[width=\figcw,page=51]{assets/image-packs/appendix/test_recon_main_zones.pdf} & \includegraphics[width=\figcw,page=58]{assets/image-packs/appendix/test_recon_main_zones.pdf} & \includegraphics[width=\figcw,page=57]{assets/image-packs/appendix/test_recon_main_zones.pdf} & \includegraphics[width=\figcw,page=61]{assets/image-packs/appendix/test_recon_main_zones.pdf} & \includegraphics[width=\figcw,page=60]{assets/image-packs/appendix/test_recon_main_zones.pdf} & \includegraphics[width=\figcw,page=62]{assets/image-packs/appendix/test_recon_main_zones.pdf} & \includegraphics[width=\figcw,page=59]{assets/image-packs/appendix/test_recon_main_zones.pdf} & \includegraphics[width=\figcw,page=56]{assets/image-packs/appendix/test_recon_main_zones.pdf} \\
\raisebox{0.540625\figcw}{\rotatebox[origin=c]{90}{\tiny\shortstack{17422-8\\back}}} & \includegraphics[width=\figcw,page=37]{assets/image-packs/appendix/test_recon_main_zones.pdf} & \includegraphics[width=\figcw,page=39]{assets/image-packs/appendix/test_recon_main_zones.pdf} & \includegraphics[width=\figcw,page=38]{assets/image-packs/appendix/test_recon_main_zones.pdf} & \includegraphics[width=\figcw,page=48]{assets/image-packs/appendix/test_recon_main_zones.pdf} & \includegraphics[width=\figcw,page=47]{assets/image-packs/appendix/test_recon_main_zones.pdf} & \includegraphics[width=\figcw,page=34]{assets/image-packs/appendix/test_recon_main_zones.pdf} & \includegraphics[width=\figcw,page=33]{assets/image-packs/appendix/test_recon_main_zones.pdf} & \includegraphics[width=\figcw,page=36]{assets/image-packs/appendix/test_recon_main_zones.pdf} & \includegraphics[width=\figcw,page=35]{assets/image-packs/appendix/test_recon_main_zones.pdf} & \includegraphics[width=\figcw,page=42]{assets/image-packs/appendix/test_recon_main_zones.pdf} & \includegraphics[width=\figcw,page=41]{assets/image-packs/appendix/test_recon_main_zones.pdf} & \includegraphics[width=\figcw,page=45]{assets/image-packs/appendix/test_recon_main_zones.pdf} & \includegraphics[width=\figcw,page=44]{assets/image-packs/appendix/test_recon_main_zones.pdf} & \includegraphics[width=\figcw,page=46]{assets/image-packs/appendix/test_recon_main_zones.pdf} & \includegraphics[width=\figcw,page=43]{assets/image-packs/appendix/test_recon_main_zones.pdf} & \includegraphics[width=\figcw,page=40]{assets/image-packs/appendix/test_recon_main_zones.pdf} \\
\raisebox{0.540625\figcw}{\rotatebox[origin=c]{90}{\tiny\shortstack{17453\\front}}} & \includegraphics[width=\figcw,page=117]{assets/image-packs/appendix/test_recon_main_zones.pdf} & \includegraphics[width=\figcw,page=119]{assets/image-packs/appendix/test_recon_main_zones.pdf} & \includegraphics[width=\figcw,page=118]{assets/image-packs/appendix/test_recon_main_zones.pdf} & \includegraphics[width=\figcw,page=128]{assets/image-packs/appendix/test_recon_main_zones.pdf} & \includegraphics[width=\figcw,page=127]{assets/image-packs/appendix/test_recon_main_zones.pdf} & \includegraphics[width=\figcw,page=114]{assets/image-packs/appendix/test_recon_main_zones.pdf} & \includegraphics[width=\figcw,page=113]{assets/image-packs/appendix/test_recon_main_zones.pdf} & \includegraphics[width=\figcw,page=116]{assets/image-packs/appendix/test_recon_main_zones.pdf} & \includegraphics[width=\figcw,page=115]{assets/image-packs/appendix/test_recon_main_zones.pdf} & \includegraphics[width=\figcw,page=122]{assets/image-packs/appendix/test_recon_main_zones.pdf} & \includegraphics[width=\figcw,page=121]{assets/image-packs/appendix/test_recon_main_zones.pdf} & \includegraphics[width=\figcw,page=125]{assets/image-packs/appendix/test_recon_main_zones.pdf} & \includegraphics[width=\figcw,page=124]{assets/image-packs/appendix/test_recon_main_zones.pdf} & \includegraphics[width=\figcw,page=126]{assets/image-packs/appendix/test_recon_main_zones.pdf} & \includegraphics[width=\figcw,page=123]{assets/image-packs/appendix/test_recon_main_zones.pdf} & \includegraphics[width=\figcw,page=120]{assets/image-packs/appendix/test_recon_main_zones.pdf} \\
\raisebox{0.540625\figcw}{\rotatebox[origin=c]{90}{\tiny\shortstack{17453\\back}}} & \includegraphics[width=\figcw,page=101]{assets/image-packs/appendix/test_recon_main_zones.pdf} & \includegraphics[width=\figcw,page=103]{assets/image-packs/appendix/test_recon_main_zones.pdf} & \includegraphics[width=\figcw,page=102]{assets/image-packs/appendix/test_recon_main_zones.pdf} & \includegraphics[width=\figcw,page=112]{assets/image-packs/appendix/test_recon_main_zones.pdf} & \includegraphics[width=\figcw,page=111]{assets/image-packs/appendix/test_recon_main_zones.pdf} & \includegraphics[width=\figcw,page=98]{assets/image-packs/appendix/test_recon_main_zones.pdf} & \includegraphics[width=\figcw,page=97]{assets/image-packs/appendix/test_recon_main_zones.pdf} & \includegraphics[width=\figcw,page=100]{assets/image-packs/appendix/test_recon_main_zones.pdf} & \includegraphics[width=\figcw,page=99]{assets/image-packs/appendix/test_recon_main_zones.pdf} & \includegraphics[width=\figcw,page=106]{assets/image-packs/appendix/test_recon_main_zones.pdf} & \includegraphics[width=\figcw,page=105]{assets/image-packs/appendix/test_recon_main_zones.pdf} & \includegraphics[width=\figcw,page=109]{assets/image-packs/appendix/test_recon_main_zones.pdf} & \includegraphics[width=\figcw,page=108]{assets/image-packs/appendix/test_recon_main_zones.pdf} & \includegraphics[width=\figcw,page=110]{assets/image-packs/appendix/test_recon_main_zones.pdf} & \includegraphics[width=\figcw,page=107]{assets/image-packs/appendix/test_recon_main_zones.pdf} & \includegraphics[width=\figcw,page=104]{assets/image-packs/appendix/test_recon_main_zones.pdf} \\
\end{tabular}
\caption{Surface by region}
\label{fig:test-recon-main-zones}
\end{subfigure}

\caption{\textbf{Pipeline comparison (Test split) -- Textured renders and surface by region.} (a) Front and back view of each result, one object per row pair; first columns: damaged input and GT. 3D completion results are grey (no color). (b) Shapes only, front and back view, one object per row pair; colors from the GT-defined evaluation regions at 1\% of the diagonal (not available to any method). \textcolor[HTML]{C8C8C8}{\rule{3mm}{1.3ex}}~intact region $\Oint$ kept (copy, R1); \textcolor[HTML]{0072B2}{\rule{3mm}{1.3ex}}~missing region $\Omiss$ filled (fill, R2); \textcolor[HTML]{E69F00}{\rule{3mm}{1.3ex}}~invented surface $\Oinv$, off the true shape (R3); \hatchswatch~missing region $\Omiss$ left open. Bars: share of the method surface in each color, and share of $\Omiss$ filled (solid) or left open (hatched).}
\label{fig:test-recon-pair}
\end{figure}

\begin{figure}[!htbp]
\centering
\setcounter{figure}{12}
\begin{subfigure}{0.84\linewidth}
\centering
\setlength{\tabcolsep}{0.5pt}
\renewcommand{\arraystretch}{0.4}
\setlength{\figcw}{\dimexpr(\linewidth-18pt)/8-1pt\relax}
\begin{adjustbox}{max width=\linewidth}
\begin{tabular}{ccccccccc}
 & \multicolumn{2}{c}{\scriptsize Input / target} & \multicolumn{1}{c}{\scriptsize Reference} & \multicolumn{1}{c}{\scriptsize NeuS2} & \multicolumn{1}{c}{\scriptsize DepthFusion} & \multicolumn{1}{c}{\scriptsize MonoSDF-NeuS2} & \multicolumn{2}{c}{\scriptsize \liftname{} (ours)} \\[-1pt]
\cmidrule(lr){2-3}\cmidrule(lr){4-4}\cmidrule(lr){5-5}\cmidrule(lr){6-6}\cmidrule(lr){7-7}\cmidrule(lr){8-9}
 & \parbox[b]{\figcw}{\centering\tiny Damaged\\input} & \parbox[b]{\figcw}{\centering\tiny GT\\complete} & \parbox[b]{\figcw}{\centering\tiny GT video\\+ \liftname{}} & \parbox[b]{\figcw}{\centering\tiny NeuS2} & \parbox[b]{\figcw}{\centering\tiny DepthFusion\\(anchored)} & \parbox[b]{\figcw}{\centering\tiny MonoSDF-NeuS2\\(anchored)} & \parbox[b]{\figcw}{\centering\tiny \liftname{} (Poisson)} & \parbox[b]{\figcw}{\centering\tiny \liftname{} (2DGS)} \\[1pt]
\raisebox{0.5\figcw}{\rotatebox[origin=c]{90}{\tiny\shortstack{17403-7\\front}}} & \includegraphics[width=\figcw,page=9]{assets/image-packs/appendix/test_lift_results.pdf} & \includegraphics[width=\figcw,page=10]{assets/image-packs/appendix/test_lift_results.pdf} & \includegraphics[width=\figcw,page=11]{assets/image-packs/appendix/test_lift_results.pdf} & \includegraphics[width=\figcw,page=12]{assets/image-packs/appendix/test_lift_results.pdf} & \includegraphics[width=\figcw,page=13]{assets/image-packs/appendix/test_lift_results.pdf} & \includegraphics[width=\figcw,page=14]{assets/image-packs/appendix/test_lift_results.pdf} & \includegraphics[width=\figcw,page=16]{assets/image-packs/appendix/test_lift_results.pdf} & \includegraphics[width=\figcw,page=15]{assets/image-packs/appendix/test_lift_results.pdf} \\
\raisebox{0.5\figcw}{\rotatebox[origin=c]{90}{\tiny\shortstack{17403-7\\back}}} & \includegraphics[width=\figcw,page=1]{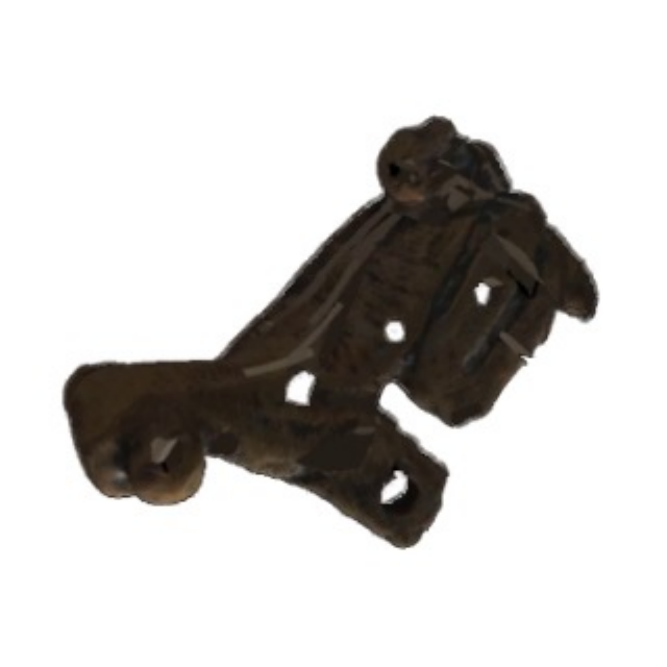} & \includegraphics[width=\figcw,page=2]{assets/image-packs/appendix/test_lift_results.pdf} & \includegraphics[width=\figcw,page=3]{assets/image-packs/appendix/test_lift_results.pdf} & \includegraphics[width=\figcw,page=4]{assets/image-packs/appendix/test_lift_results.pdf} & \includegraphics[width=\figcw,page=5]{assets/image-packs/appendix/test_lift_results.pdf} & \includegraphics[width=\figcw,page=6]{assets/image-packs/appendix/test_lift_results.pdf} & \includegraphics[width=\figcw,page=8]{assets/image-packs/appendix/test_lift_results.pdf} & \includegraphics[width=\figcw,page=7]{assets/image-packs/appendix/test_lift_results.pdf} \\
\raisebox{0.5\figcw}{\rotatebox[origin=c]{90}{\tiny\shortstack{17443\\front}}} & \includegraphics[width=\figcw,page=25]{assets/image-packs/appendix/test_lift_results.pdf} & \includegraphics[width=\figcw,page=26]{assets/image-packs/appendix/test_lift_results.pdf} & \includegraphics[width=\figcw,page=27]{assets/image-packs/appendix/test_lift_results.pdf} & \includegraphics[width=\figcw,page=28]{assets/image-packs/appendix/test_lift_results.pdf} & \includegraphics[width=\figcw,page=29]{assets/image-packs/appendix/test_lift_results.pdf} & \includegraphics[width=\figcw,page=30]{assets/image-packs/appendix/test_lift_results.pdf} & \includegraphics[width=\figcw,page=32]{assets/image-packs/appendix/test_lift_results.pdf} & \includegraphics[width=\figcw,page=31]{assets/image-packs/appendix/test_lift_results.pdf} \\
\raisebox{0.5\figcw}{\rotatebox[origin=c]{90}{\tiny\shortstack{17443\\back}}} & \includegraphics[width=\figcw,page=17]{assets/image-packs/appendix/test_lift_results.pdf} & \includegraphics[width=\figcw,page=18]{assets/image-packs/appendix/test_lift_results.pdf} & \includegraphics[width=\figcw,page=19]{assets/image-packs/appendix/test_lift_results.pdf} & \includegraphics[width=\figcw,page=20]{assets/image-packs/appendix/test_lift_results.pdf} & \includegraphics[width=\figcw,page=21]{assets/image-packs/appendix/test_lift_results.pdf} & \includegraphics[width=\figcw,page=22]{assets/image-packs/appendix/test_lift_results.pdf} & \includegraphics[width=\figcw,page=24]{assets/image-packs/appendix/test_lift_results.pdf} & \includegraphics[width=\figcw,page=23]{assets/image-packs/appendix/test_lift_results.pdf} \\
\end{tabular}
\end{adjustbox}
\caption{Textured renders}
\label{fig:test-lift-results}
\end{subfigure}

\par\vspace{3pt}
\begin{subfigure}{0.84\linewidth}
\centering
\setlength{\tabcolsep}{0.5pt}
\renewcommand{\arraystretch}{0.4}
\setlength{\figcw}{\dimexpr(\linewidth-18pt)/7-1pt\relax}
\begin{tabular}{cccccccc}
 & \multicolumn{2}{c}{\scriptsize Input / target} & \multicolumn{1}{c}{\scriptsize NeuS2} & \multicolumn{1}{c}{\scriptsize DepthFusion} & \multicolumn{1}{c}{\scriptsize MonoSDF-NeuS2} & \multicolumn{2}{c}{\scriptsize \liftname{} (ours)} \\[-1pt]
\cmidrule(lr){2-3}\cmidrule(lr){4-4}\cmidrule(lr){5-5}\cmidrule(lr){6-6}\cmidrule(lr){7-8}
 & \parbox[b]{\figcw}{\centering\tiny Damaged\\input} & \parbox[b]{\figcw}{\centering\tiny GT\\complete} & \parbox[b]{\figcw}{\centering\tiny NeuS2} & \parbox[b]{\figcw}{\centering\tiny DepthFusion\\(anchored)} & \parbox[b]{\figcw}{\centering\tiny MonoSDF-NeuS2\\(anchored)} & \parbox[b]{\figcw}{\centering\tiny \liftname{} (Poisson)} & \parbox[b]{\figcw}{\centering\tiny \liftname{} (2DGS)} \\[1pt]
\raisebox{0.540625\figcw}{\rotatebox[origin=c]{90}{\tiny\shortstack{17403-7\\front}}} & \includegraphics[width=\figcw,page=8]{assets/image-packs/appendix/test_lift_zones.pdf} & \includegraphics[width=\figcw,page=9]{assets/image-packs/appendix/test_lift_zones.pdf} & \includegraphics[width=\figcw,page=10]{assets/image-packs/appendix/test_lift_zones.pdf} & \includegraphics[width=\figcw,page=11]{assets/image-packs/appendix/test_lift_zones.pdf} & \includegraphics[width=\figcw,page=12]{assets/image-packs/appendix/test_lift_zones.pdf} & \includegraphics[width=\figcw,page=14]{assets/image-packs/appendix/test_lift_zones.pdf} & \includegraphics[width=\figcw,page=13]{assets/image-packs/appendix/test_lift_zones.pdf} \\
\raisebox{0.540625\figcw}{\rotatebox[origin=c]{90}{\tiny\shortstack{17403-7\\back}}} & \includegraphics[width=\figcw,page=1]{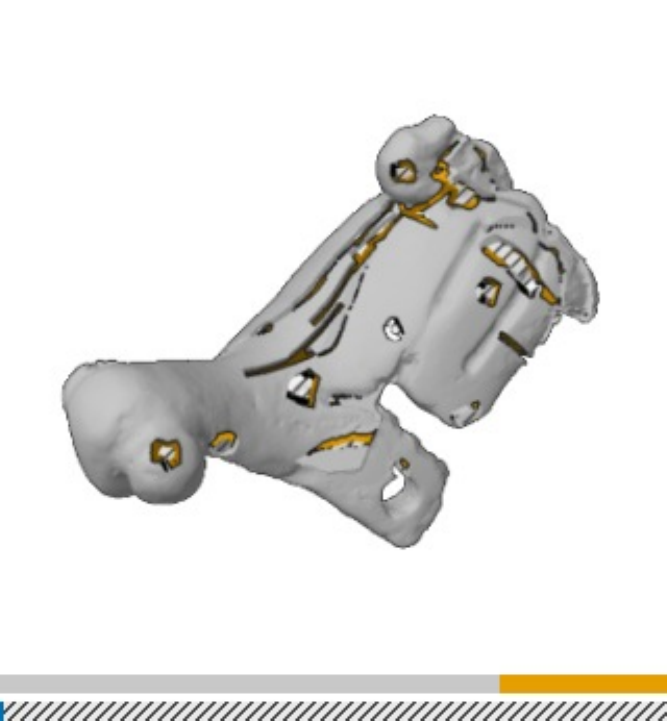} & \includegraphics[width=\figcw,page=2]{assets/image-packs/appendix/test_lift_zones.pdf} & \includegraphics[width=\figcw,page=3]{assets/image-packs/appendix/test_lift_zones.pdf} & \includegraphics[width=\figcw,page=4]{assets/image-packs/appendix/test_lift_zones.pdf} & \includegraphics[width=\figcw,page=5]{assets/image-packs/appendix/test_lift_zones.pdf} & \includegraphics[width=\figcw,page=7]{assets/image-packs/appendix/test_lift_zones.pdf} & \includegraphics[width=\figcw,page=6]{assets/image-packs/appendix/test_lift_zones.pdf} \\
\raisebox{0.540625\figcw}{\rotatebox[origin=c]{90}{\tiny\shortstack{17443\\front}}} & \includegraphics[width=\figcw,page=22]{assets/image-packs/appendix/test_lift_zones.pdf} & \includegraphics[width=\figcw,page=23]{assets/image-packs/appendix/test_lift_zones.pdf} & \includegraphics[width=\figcw,page=24]{assets/image-packs/appendix/test_lift_zones.pdf} & \includegraphics[width=\figcw,page=25]{assets/image-packs/appendix/test_lift_zones.pdf} & \includegraphics[width=\figcw,page=26]{assets/image-packs/appendix/test_lift_zones.pdf} & \includegraphics[width=\figcw,page=28]{assets/image-packs/appendix/test_lift_zones.pdf} & \includegraphics[width=\figcw,page=27]{assets/image-packs/appendix/test_lift_zones.pdf} \\
\raisebox{0.540625\figcw}{\rotatebox[origin=c]{90}{\tiny\shortstack{17443\\back}}} & \includegraphics[width=\figcw,page=15]{assets/image-packs/appendix/test_lift_zones.pdf} & \includegraphics[width=\figcw,page=16]{assets/image-packs/appendix/test_lift_zones.pdf} & \includegraphics[width=\figcw,page=17]{assets/image-packs/appendix/test_lift_zones.pdf} & \includegraphics[width=\figcw,page=18]{assets/image-packs/appendix/test_lift_zones.pdf} & \includegraphics[width=\figcw,page=19]{assets/image-packs/appendix/test_lift_zones.pdf} & \includegraphics[width=\figcw,page=21]{assets/image-packs/appendix/test_lift_zones.pdf} & \includegraphics[width=\figcw,page=20]{assets/image-packs/appendix/test_lift_zones.pdf} \\
\end{tabular}
\caption{Surface by region}
\label{fig:test-lift-zones}
\end{subfigure}

\caption{\textbf{Lifting comparison (Test split) -- Textured renders and surface by region.} (a) Front and back view; one column per lifting method. (b) Shapes only, front and back view; colours from the GT-defined evaluation regions at 1\% of the diagonal (not available to any method). \textcolor[HTML]{C8C8C8}{\rule{3mm}{1.3ex}}~intact region $\Oint$ kept (copy, R1); \textcolor[HTML]{0072B2}{\rule{3mm}{1.3ex}}~missing region $\Omiss$ filled (fill, R2); \textcolor[HTML]{E69F00}{\rule{3mm}{1.3ex}}~invented surface $\Oinv$, off the true shape (R3); \hatchswatch~missing region $\Omiss$ left open. Bars: share of the method surface in each color, and share of $\Omiss$ filled (solid) or left open (hatched).}
\label{fig:test-lift-pair}
\end{figure}

\end{document}